\PassOptionsToPackage{table}{xcolor}
\documentclass{nexus-preprint}

\usepackage{graphicx}
\usepackage{booktabs}
\usepackage{algorithm}
\usepackage{algorithmic}

\usepackage{colortbl}
\definecolor{oursBg}{HTML}{EAF2EC}

\usepackage{amsmath}
\usepackage{amssymb}
\usepackage{mathtools}
\usepackage{amsthm}
\usepackage{float}
\usepackage{xurl}
\usepackage{enumitem}

\makeatletter\setboolean{ALC@noend}{true}\makeatother

\newcommand{\AprioriUniEta}{11.56}

\newcommand{\ArmsMaxRelPct}{3.7}

\newcommand{\BalFiftyWorstPct}{6.3}

\newcommand{\BalMedianPct}{2.6}

\newcommand{\BalPlusWorstPct}{4.9}

\newcommand{\BalTwelveWorstPct}{5.3}

\newcommand{\BalWorstPct}{6.8}

\newcommand{\BestFixedWorstPct}{31}
\newcommand{\BoundAttackN}{40,000}
\newcommand{\BoundAttackOld}{3,151}
\newcommand{\BoundFactorMedHi}{8.4}
\newcommand{\BoundFactorMedLo}{3.5}
\newcommand{\BoundInflHi}{4.2}
\newcommand{\BoundInflLo}{1.8}
\newcommand{\BoundRatioMax}{3.49}
\newcommand{\BoundRatioMedHi}{1.24}
\newcommand{\BoundRatioMedLo}{1.00}
\newcommand{\BoundRecheckN}{20,164}
\newcommand{\BoundSessions}{3,076}
\newcommand{\BoundTightPct}{99.8}

\newcommand{\CadocAtAnthHiPct}{6.1}

\newcommand{\CadocAtAnthLoPct}{0.4}
\newcommand{\CadocBetterCells}{13}

\newcommand{\CadocMarksVsBalMaxPts}{78.6}

\newcommand{\CadocRollWorstPct}{13.0}
\newcommand{\CadocSessCadocCheaperPct}{23.7}
\newcommand{\CadocSessLazyCheaperPct}{25.2}
\newcommand{\CadocSessLongGeoPct}{$-$0.2}
\newcommand{\CadocSessShortGeoPct}{+0.7}
\newcommand{\CadocSizeWorstPct}{80.2}

\newcommand{\CadocVsBalBestPts}{0.3}
\newcommand{\CadocVsBalMaxPts}{6.7}

\newcommand{\CadocWorseCells}{21}

\newcommand{\CadocWorstPct}{11.0}

\newcommand{\CalibAlphaTwoOldPct}{13}

\newcommand{\CalibGammaOldPct}{45}
\newcommand{\CalibMaxK}{164}
\newcommand{\CalibRequests}{168}

\newcommand{\ConcBalSavePct}{12}
\newcommand{\ConcBatches}{three}
\newcommand{\ConcC}{four}
\newcommand{\ConcCacheErrPct}{0.18}
\newcommand{\ConcEagerOverNever}{1.31}
\newcommand{\ConcEagerSlowPct}{50}

\newcommand{\ConcKVPeakPct}{74}
\newcommand{\ConcN}{12}

\newcommand{\ConcOrderBatches}{every batch}
\newcommand{\ConcSlowBal}{2.3}
\newcommand{\ConcSlowEager}{2.6}
\newcommand{\ConcSlowNever}{2.5}

\newcommand{\DeathN}{5,000}
\newcommand{\DecompCadocOverFullFiftyPct}{17.7}
\newcommand{\DecompCadocOverFullTwelvePct}{6.0}
\newcommand{\DecompFullOverLsFiftyPct}{1.4}
\newcommand{\DecompFullOverLsTwelvePct}{1.3}

\newcommand{\DecompRpCadocTwelve}{2.67}

\newcommand{\DecompRpFullTwelve}{1.67}

\newcommand{\DecompRpLsTwelve}{1.45}

\newcommand{\DedupCadocCheaperTwelvePct}{2.1}
\newcommand{\DedupCadocWorstHiPct}{29.3}
\newcommand{\DedupCadocWorstLoPct}{13.1}
\newcommand{\DedupFixedWorstHiPct}{10.1}

\newcommand{\DedupLsCheaperTwelvePct}{47.8}
\newcommand{\DedupLsWorstHiPct}{5.7}

\newcommand{\DedupNSessions}{2,609}
\newcommand{\DedupNSets}{5}

\newcommand{\DedupPoolFiftyHiPct}{20.5}
\newcommand{\DedupPoolFiftyLoPct}{18.2}
\newcommand{\DedupPoolFiftyPct}{19.4}
\newcommand{\DedupPoolTwelveHiPct}{7.8}
\newcommand{\DedupPoolTwelveLoPct}{6.9}
\newcommand{\DedupPoolTwelvePct}{7.4}
\newcommand{\DupMaxChangePts}{0.4}
\newcommand{\DupRunsWord}{three}
\newcommand{\EagerAtAnthHi}{3.05}
\newcommand{\EagerAtAnthLo}{1.74}
\newcommand{\EagerWorst}{5.15}
\newcommand{\EngAlpha}{0.058}
\newcommand{\EngAlphaTwo}{4.5}

\newcommand{\EngBalAnthLossPct}{3.0}

\newcommand{\EngBalFiftyLossPct}{7.1}

\newcommand{\EngBalWorstPct}{1.4}
\newcommand{\EngBeta}{14.0}
\newcommand{\EngDecodeDouble}{161}
\newcommand{\EngEagerHi}{1.57}
\newcommand{\EngEagerLo}{1.06}
\newcommand{\EngFitTPOT}{0.2}
\newcommand{\EngFitTPOTNinety}{0.6}
\newcommand{\EngFitTTFT}{2.9}
\newcommand{\EngFitTTFTNinety}{7.7}
\newcommand{\EngGamma}{87}
\newcommand{\EngLemmaN}{20,000}
\newcommand{\EngLookup}{0.45}
\newcommand{\EngLstar}{13}

\newcommand{\EvictN}{20,000}
\newcommand{\FullVsSuffixPts}{0.2}
\newcommand{\FullVsSuffixSizePts}{10.8}
\newcommand{\GateGainPts}{1.9}

\newcommand{\HitGemMask}{53.7}
\newcommand{\HitGemRaw}{98.2}
\newcommand{\HitGemSum}{93.0}
\newcommand{\HitQcMask}{48.0}
\newcommand{\HitQcRaw}{97.8}
\newcommand{\InflOnlyLossPts}{11.4}
\newcommand{\InflSizeAWorstPct}{11.9}
\newcommand{\InflSizeBWorstPct}{4.5}
\newcommand{\KapHwLong}{2.0}

\newcommand{\KapHwMedian}{12}
\newcommand{\KapHwShort}{23}

\newcommand{\KdCadocWorstHiPct}{28.6}
\newcommand{\KdCadocWorstLoPct}{14.1}
\newcommand{\KdFixedWorstHiPct}{36.6}

\newcommand{\KdLsWorstHiPct}{5.5}

\newcommand{\KdPoolFiftyPct}{15.8}

\newcommand{\KdPoolTwelvePct}{7.4}

\newcommand{\LiveN}{500}
\newcommand{\LiveSentence}{We also ran the loop live: Qwen3-8B on vLLM locating the file to fix for 500 SWE-bench Verified issues with read-only repository tools, under eager sweeping, \ours{} and sweeping only on overflow (keep-5 marking, 12.5\x{} sheet). Success is 61.0\%, 64.0\% and 60.0\% (\ours{} minus eager: +3.0 points, 95\% interval $-$0.6 to +6.6), while the engine reports a cache hit rate of 56.6\% for eager sweeping against 85.4\% for \ours{}, which sweeps in only 23.8\% of these short sessions; eager sweeping therefore pays 76\% more for input at 12.5\x{} without solving more tasks (Table~\ref{tab:live}). Counting generated tokens at five times the uncached input price, as on the same sheet, it still costs 62\% more per task, since the arms generate similar amounts (422, 431 and 443 tokens per task), and the summed model time per task is 12.7\,s, 10.6\,s and 12.5\,s (indicative only: this GPU was not reserved for timing). A separate run of the same arm (first variant of the rule, another seed) gives 63.6\% and disagrees with this one on 80 tasks, about equally in each direction, which sets the scale of run-to-run noise. Most tasks are too short for \ours{} to sweep. On the long ones the comparison is noisier but again shows no effect: on the 127 tasks whose overflow-only run took at least 20 calls, a proxy of difficulty that neither compared arm influences, \ours{} minus eager is +0.8 points (95\% interval $-$8.7 to +9.4), and \ours{} swept in 55\% of them. Conditioning instead on whether \ours{} swept selects its own long, failing runs ($-$11.8 points), just as conditioning on the length of the eager run selects eager's (+26.3).}
\newcommand{\LiveSessCadocSentence}{Run afterwards on the same sessions and configuration, CADOC's commit rule solved 56.0\% of the issues (CADOC minus \ours{}: +0.8 points, 95\% interval $-$4.8 to +6.5) at 1.00 and 1.03 times the input cost of \ours{} at 12.5\x{} and 50\x{}; it swept 4.4 times per session against 3.0 for \ours{}, 1.1\% of its sessions stopped early at the same request limit, and the engine reported a cache hit rate of 91.5\%.}
\newcommand{\LiveSessK}{5}
\newcommand{\LiveSessLimitSentence}{The harness ended a session once the request exceeded 38k tokens, counting the whole serialized request, which overstates the prompt. This ended 25 of the 95 sessions early under sweeping only on overflow; at the last call before each stop the engine's prompt held 15{,}044--30{,}569 tokens (median 27{,}976), and 18 of these sessions had never been forced to sweep. A stopped session counts its remaining issues as unsolved, so this can only lower that rule's solve rate, and its comparison with the other rules is biased against it.}
\newcommand{\LiveSessN}{95}
\newcommand{\LiveSessPairSentence}{Session by session, \ours{} solved more issues than eager sweeping in 26 sessions, fewer in 26 and as many in 43; it solved two or more issues fewer in 8 sessions, against 11 in which eager sweeping did, and its input cost was lower in 78 of the 95 sessions. The two runs of a session are not replicas: each prompt starts with a run-specific tag that keeps their caches apart, and in 50 of the 95 sessions the two runs already differed within the first five calls, before any sweep was possible, including 3 of the 8 sessions in which \ours{} solved two or more issues fewer and 9 of the 17 sessions in which it paid more for input.}
\newcommand{\LiveSessSentence}{To see whether the timing of sweeps changes behaviour once dead content accumulates, we chained five issues of the same repository into one session (95 sessions, 475 issues; the agent keeps its whole history across issues). Unlike on the short tasks, \ours{} swept in nearly every session (90 of 95, 3.0 times on average), so the comparison is about sessions in which sweeps happen. Issues solved: 54.1\% under eager sweeping, 55.2\% under \ours, 60.2\% under \oursp{} and 51.2\% when sweeping only on overflow (\ours{} minus eager: +1.1 points, 95\% interval $-$3.8 to +6.1; \oursp{} minus eager: +6.1 points, 95\% interval +1.9 to +10.5). We read the second difference as no sign of harm rather than as a gain: adjusted for the six pairwise comparisons its interval is +0.4 to +12.2, and \oursp{} did better in 31 sessions and worse in 19 (sign test $p=0.12$). Sweeping only on overflow stopped 26.3\% of the sessions early at a request limit that our harness over-counts, which can only lower its solve rate. Success falls with the position of the issue in the session under every rule, from 60--68\% for the first issue to 43--52\% for the last. Eager sweeping pays 88\% more for input than \ours{} at 12.5\x{} and 163\% more at 50\x, and 77\% more in total when generated tokens are billed at five times the uncached input price; the engine reports cache hit rates of 69.8\% and 92.4\% (Table~\ref{tab:livesess}).}
\newcommand{\LosoFixedFiftyPct}{13.5}
\newcommand{\LosoFixedHiPct}{13.5}

\newcommand{\LosoFixedTwelvePct}{10.0}
\newcommand{\LsqEngBalRepro}{0.998}
\newcommand{\LsqEngCalls}{527}

\newcommand{\LsqEngDiffMedTok}{31}

\newcommand{\LsqEngEagerHi}{1.000}
\newcommand{\LsqEngEagerLo}{0.999}

\newcommand{\LsqEngLsSweeps}{27}
\newcommand{\LsqEngQEighth}{0.94}
\newcommand{\LsqEngQHalfCalls}{four}
\newcommand{\LsqEngQQuarter}{0.90}
\newcommand{\LsqEngSameQuarter}{505}
\newcommand{\LsqEngSameWall}{1.005}
\newcommand{\LsqEngSameWork}{0.883}
\newcommand{\LsqEngSimHi}{0.879}
\newcommand{\LsqEngSimLo}{0.869}
\newcommand{\LsqEngSlowBalPct}{9}

\newcommand{\LsqEngSlowLsqPct}{27}
\newcommand{\LsqEngSweepsEighth}{347}
\newcommand{\LsqEngSweepsQuarter}{325}
\newcommand{\LsqEngWallNorm}{0.86}
\newcommand{\LsqEngWorkHi}{0.881}
\newcommand{\LsqEngWorkLo}{0.878}

\newcommand{\LsqSimCostHi}{0.93}
\newcommand{\LsqSimCostLo}{0.85}
\newcommand{\LsqSimCostRegretHiPct}{2.7}
\newcommand{\LsqSimTimeHi}{0.96}
\newcommand{\LsqSimTimeLo}{0.89}
\newcommand{\LsqSimTimeRegretHiPct}{0.9}

\newcommand{\MarksFixedWorstPct}{63}
\newcommand{\MarksPlusBetter}{218}
\newcommand{\MarksPlusWorse}{32}
\newcommand{\MarksPlusWorstPct}{6.0}

\newcommand{\MechPlainCalls}{5.5}

\newcommand{\MedianCallsHi}{61}
\newcommand{\MedianCallsLo}{14}

\newcommand{\MinPriceLossAllPts}{12.1}
\newcommand{\MinPriceLossPct}{5.8}
\newcommand{\NCalls}{311,690}

\newcommand{\NCells}{63}
\newcommand{\NMarkCells}{378}

\newcommand{\NSessions}{7,215}
\newcommand{\NSets}{9}

\newcommand{\NeverNearOptPct}{1.2}
\newcommand{\NeverWorst}{3.43}
\newcommand{\NoAntSizePts}{16.1}
\newcommand{\NoAntWorstPts}{1.0}
\newcommand{\OptFullRollPct}{0.6}
\newcommand{\OptFullSizePct}{8.0}

\newcommand{\OptSweepsHi}{2.4}
\newcommand{\OptSweepsLo}{0.0}
\newcommand{\OracleHGainPct}{2.6}

\newcommand{\PlusLossPts}{2.3}
\newcommand{\PresCadocHiPct}{2.4}
\newcommand{\PresCadocLoPct}{1.2}
\newcommand{\PresEagerHi}{0.86}
\newcommand{\PresEagerLo}{0.84}
\newcommand{\PresEighthCadocPct}{1.2}

\newcommand{\PresEighthFrac}{0.125}

\newcommand{\PresEighthNever}{1.66}
\newcommand{\PresEighthSimCadocPct}{1.0}

\newcommand{\PresEighthSimNever}{1.51}
\newcommand{\PresExtra}{4}
\newcommand{\PresNeverHi}{1.66}
\newcommand{\PresNeverLo}{1.64}
\newcommand{\PresPeakM}{1.1}
\newcommand{\PresQuarterCadocPct}{2.3}
\newcommand{\PresQuarterEager}{0.85}
\newcommand{\PresQuarterFrac}{0.25}

\newcommand{\PresQuarterLsHitPct}{4.6}

\newcommand{\PresQuarterSimCadocPct}{2.1}

\newcommand{\PresSessions}{16}
\newcommand{\PresWholeCadocPct}{2.4}

\newcommand{\PresWholeFrac}{0.365}

\newcommand{\PresWholeLsHitPct}{7.5}

\newcommand{\PresWholeSimCadocPct}{0.4}

\newcommand{\PresWorkEagerHi}{0.882}
\newcommand{\PresWorkEagerLo}{0.878}
\newcommand{\ProvGemAnth}{1.18}

\newcommand{\ProvQcAnth}{2.33}

\newcommand{\RepBalSavePct}{5}
\newcommand{\RepBalVsEveryPct}{3.1}

\newcommand{\RepCacheErrPct}{0.16}
\newcommand{\RepCalls}{435}
\newcommand{\RepCallsHi}{43}
\newcommand{\RepCallsLo}{30}

\newcommand{\RepEagerSlowPct}{32}

\newcommand{\RepOwnOutPct}{28}
\newcommand{\RepOwnOutTokPct}{0.12}
\newcommand{\RepPeakHi}{108}
\newcommand{\RepPeakLo}{71}
\newcommand{\RepPredErrPct}{1.1}

\newcommand{\RepSessions}{12}

\newcommand{\RepTTFTEagerOverNever}{3.66}

\newcommand{\RevGemAnth}{1.17}
\newcommand{\RevGemFifty}{2.88}

\newcommand{\RevGemTen}{1.00}

\newcommand{\RevQcAnth}{2.32}
\newcommand{\RevQcFifty}{4.89}

\newcommand{\RevQcOne}{0.50}
\newcommand{\RevQcTen}{2.00}

\newcommand{\RobBestFixedHiPct}{11.7}
\newcommand{\RobBestFixedLoPct}{3.8}
\newcommand{\RobCells}{378}

\newcommand{\RobHalfMedPct}{2.1}
\newcommand{\RobHalfWorstPct}{8.0}

\newcommand{\RollBalWorstPct}{8.3}

\newcommand{\SaveVsEagerHi}{66}
\newcommand{\SaveVsEagerLo}{42}
\newcommand{\SaveVsNeverBestPct}{50}

\newcommand{\SelfGcAllMarksHiPct}{49.4}
\newcommand{\SelfGcThrWorstHiPct}{18.8}

\newcommand{\SelfGcTrueWorstHiPct}{38.6}

\newcommand{\SelfGcWorstHiPct}{49.4}
\newcommand{\SelfGcWorstLoPct}{1.5}

\newcommand{\SessDistPlusTotalMaxAllKappaPct}{27.5}
\newcommand{\SessDistRpMax}{3.48}
\newcommand{\SessDistRpPNinetyNineHi}{2.33}
\newcommand{\SessDistRpPNinetyNineLo}{1.31}
\newcommand{\SessDistTotalMaxAllKappaPct}{35.8}
\newcommand{\SessDistTotalMaxPct}{24.9}
\newcommand{\SessDistTotalPNinetyNineHiPct}{18.5}
\newcommand{\SessDistTotalPNinetyNineLoPct}{0.0}

\newcommand{\SessFigCalls}{30}
\newcommand{\SessFigEagerRatio}{2.35}
\newcommand{\SessFigEagerSweeps}{18}
\newcommand{\SessFigFirstDeath}{12}
\newcommand{\SessFigLazyRatio}{1.01}
\newcommand{\SessFigLazySweepCall}{19}

\newcommand{\SessFigNeverRatio}{1.11}
\newcommand{\SessFigOptSweepCall}{18}

\newcommand{\ShareCells}{27}
\newcommand{\ShareHalfCadocLessPct}{5.9}

\newcommand{\ShareHalfCapLessPct}{13.1}

\newcommand{\ShareHalfChanged}{12}

\newcommand{\ShareHalfLsWins}{11}
\newcommand{\ShareHalfNever}{1.50}
\newcommand{\ShareHitDiffPts}{0.13}

\newcommand{\ShareOneCadocLessPct}{2.9}

\newcommand{\ShareOneCapLessPct}{6.6}

\newcommand{\ShareOneChanged}{6}

\newcommand{\ShareOneLsWins}{17}
\newcommand{\ShareOneNever}{1.49}
\newcommand{\ShareQuarterCadocLessPct}{5.3}

\newcommand{\ShareQuarterCapLessPct}{11.2}

\newcommand{\ShareQuarterChanged}{18}

\newcommand{\ShareQuarterLsWins}{9}
\newcommand{\ShareQuarterNever}{1.40}
\newcommand{\ShareSessions}{32}

\newcommand{\ShareTwoLsWins}{21}

\newcommand{\SizeABalWorstPct}{8.9}
\newcommand{\SizeBalWorstPct}{13.6}
\newcommand{\SizeGateWorstPct}{13.1}
\newcommand{\SizePlusWorstPct}{6.0}
\newcommand{\SteadyCells}{980}
\newcommand{\SteadyExLsPct}{5.7}
\newcommand{\SteadyGenN}{54}
\newcommand{\SteadyGenT}{60}
\newcommand{\SteadyLsMax}{1.94}
\newcommand{\SteadyLsMed}{1.02}
\newcommand{\SteadySimN}{162}
\newcommand{\SteadyTailMax}{1.20}
\newcommand{\SteadyTailMed}{1.00}
\newcommand{\StrataAllFiftyPct}{2.3}
\newcommand{\StrataAllTwelvePct}{0.5}
\newcommand{\StrataKeptFiftyPct}{3.5}
\newcommand{\StrataKeptTwelvePct}{2.3}
\newcommand{\StrataLongTwelveLessPct}{0.4}
\newcommand{\StrataMidFiftyPct}{4.0}
\newcommand{\StrataMidTwelvePct}{1.4}

\newcommand{\SurplusVsDeepestPts}{0.1}
\newcommand{\SweAllCadoc}{$-$0.8}
\newcommand{\SweAllCadocHi}{+0.1}
\newcommand{\SweAllCadocLo}{$-$1.7}
\newcommand{\SweAllEager}{+0.2}
\newcommand{\SweAllEagerCostHi}{2.3}
\newcommand{\SweAllEagerCostLo}{1.6}
\newcommand{\SweAllEagerHi}{+1.2}
\newcommand{\SweAllEagerLo}{$-$0.9}
\newcommand{\SweAllOvf}{$-$0.8}
\newcommand{\SweAllOvfHi}{+0.2}
\newcommand{\SweAllOvfLo}{$-$1.8}
\newcommand{\SweAllPairsEager}{5,100}
\newcommand{\SweAllPairsOvf}{4,500}

\newcommand{\SweAllRunsWord}{five}
\newcommand{\SweArgTokens}{61}

\newcommand{\SweCheckBreaks}{2}
\newcommand{\SweCheckDiffering}{55}
\newcommand{\SweCheckEmpty}{11}
\newcommand{\SweCheckFailsTests}{30}
\newcommand{\SweCheckNoSource}{12}
\newcommand{\SweCheckSawFlaw}{3}
\newcommand{\SweCheckSessions}{12}
\newcommand{\SweCheckedTranscripts}{300}
\newcommand{\SweConfCheckBreaks}{1}
\newcommand{\SweConfCheckDiffering}{40}
\newcommand{\SweConfCheckEmpty}{15}
\newcommand{\SweConfCheckFailsTests}{21}
\newcommand{\SweConfCheckLazyLost}{18}
\newcommand{\SweConfCheckNoArgs}{6}
\newcommand{\SweConfCheckNoChange}{9}
\newcommand{\SweConfCheckNoSource}{3}
\newcommand{\SweConfCheckOtherLost}{22}
\newcommand{\SweConfCheckSessions}{12}
\newcommand{\SweConfEager}{+2.6}
\newcommand{\SweConfEagerCostFifty}{2.47}
\newcommand{\SweConfEagerCostTwelve}{1.67}
\newcommand{\SweConfEagerHi}{+5.7}
\newcommand{\SweConfEagerLo}{$-$0.6}
\newcommand{\SweConfEagerRatio}{1.07}

\newcommand{\SweConfEagerRatioLo}{0.99}
\newcommand{\SweConfEagerSolvedCost}{1.60}

\newcommand{\SweConfFirstN}{180}

\newcommand{\SweConfFlawEager}{+1.8}

\newcommand{\SweConfFlawOvf}{$-$0.03}

\newcommand{\SweConfOvf}{+0.7}
\newcommand{\SweConfOvfHi}{+2.7}
\newcommand{\SweConfOvfLo}{$-$1.5}
\newcommand{\SweConfOvfRatio}{1.02}

\newcommand{\SweConfOvfRatioLo}{0.96}

\newcommand{\SweConfRateBudget}{36.8}
\newcommand{\SweConfRateCadoc}{38.2}
\newcommand{\SweConfRateEager}{34.9}
\newcommand{\SweConfRateLazy}{37.4}
\newcommand{\SweConfRatePlus}{37.9}
\newcommand{\SweConfRecommended}{\ours{}}
\newcommand{\SweConfRounds}{3}

\newcommand{\SweConfVerdict}{the shortfall did not replicate, and a gap as large as in the first run is excluded}
\newcommand{\SweCostAccounting}{the engine's reported cache hits}

\newcommand{\SweEagerCostTwelve}{1.63}

\newcommand{\SweEagerHitPct}{85.4}

\newcommand{\SweEagerSolvedCost}{1.39}

\newcommand{\SweEvictedMaxPct}{0.11}

\newcommand{\SweFlawEagerPct}{6.5}
\newcommand{\SweFlawHOne}{$-$1.1}
\newcommand{\SweFlawHOneHi}{+1.1}
\newcommand{\SweFlawHOneLo}{$-$3.4}

\newcommand{\SweFlawHTwo}{$-$2.5}
\newcommand{\SweFlawHTwoHi}{+0.2}
\newcommand{\SweFlawHTwoLo}{$-$5.3}

\newcommand{\SweFlawIssues}{44}
\newcommand{\SweFlawLazyPct}{6.5}
\newcommand{\SweFlawOtherHi}{6.1}
\newcommand{\SweFlawOtherLo}{5.0}
\newcommand{\SweHOne}{$-$1.4}

\newcommand{\SweHOneFewer}{29}
\newcommand{\SweHOneHi}{+0.6}
\newcommand{\SweHOneLo}{$-$3.4}
\newcommand{\SweHOneMore}{18}

\newcommand{\SweHOneSame}{13}

\newcommand{\SweHTwo}{$-$2.8}

\newcommand{\SweHTwoHi}{$-$0.2}
\newcommand{\SweHTwoLo}{$-$5.5}

\newcommand{\SweIssues}{300}
\newcommand{\SweIssuesPerSession}{5}

\newcommand{\SweLazyHitPct}{96.0}

\newcommand{\SweLeakHits}{209}
\newcommand{\SweMechCadocCurrentPct}{62.4}
\newcommand{\SweMechCadocPerSweep}{11.6}
\newcommand{\SweMechCadocRepeatCurPct}{36.8}
\newcommand{\SweMechCadocRepeatSess}{35.5}
\newcommand{\SweMechEagerCurrentPct}{83.0}

\newcommand{\SweMechEagerRepeatCurPct}{40.8}
\newcommand{\SweMechEagerRepeatSess}{49.0}
\newcommand{\SweMechLazyCurrentPct}{48.6}
\newcommand{\SweMechLazyPerSweep}{17.1}
\newcommand{\SweMechLazyRepeatCurPct}{36.2}
\newcommand{\SweMechLazyRepeatSess}{26.5}
\newcommand{\SweMechNotSweptIssues}{119}
\newcommand{\SweMechPlusCurrentPct}{56.5}
\newcommand{\SweMechPlusPerSweep}{10.5}
\newcommand{\SweMechPlusRepeatCurPct}{36.4}
\newcommand{\SweMechPlusRepeatSess}{29.9}
\newcommand{\SweMechVsEagerNotSwept}{$-$5.9}
\newcommand{\SweMechVsEagerSwept}{$-$1.8}
\newcommand{\SweMechVsOvfNotSwept}{$-$1.7}
\newcommand{\SweMechVsOvfSwept}{$-$2.9}

\newcommand{\SweMisuseHits}{209}
\newcommand{\SweNoArgConfHi}{5.5}
\newcommand{\SweNoArgConfLo}{4.6}
\newcommand{\SweNoArgOrigHi}{3.7}
\newcommand{\SweNoArgOrigLo}{3.0}
\newcommand{\SweNoArgResetHi}{6.5}
\newcommand{\SweNoArgResetLo}{5.7}
\newcommand{\SweNoArgTenHi}{5.4}
\newcommand{\SweNoArgTenLo}{4.4}
\newcommand{\SweNoArgTokens}{13}
\newcommand{\SweOssArmCalls}{132{,}881}
\newcommand{\SweOssCheckBreaks}{3}
\newcommand{\SweOssCheckDiffering}{44}
\newcommand{\SweOssCheckEmpty}{14}
\newcommand{\SweOssCheckFailsTests}{25}
\newcommand{\SweOssCheckLazyLost}{24}
\newcommand{\SweOssCheckNoChange}{6}
\newcommand{\SweOssCheckNoSource}{2}
\newcommand{\SweOssCheckOtherLost}{20}
\newcommand{\SweOssCheckSessions}{12}
\newcommand{\SweOssEager}{+0.2}
\newcommand{\SweOssEagerCostFifty}{2.55}

\newcommand{\SweOssEagerCostTwelve}{1.78}
\newcommand{\SweOssEagerCostTwelveHi}{1.87}
\newcommand{\SweOssEagerCostTwelveLo}{1.69}
\newcommand{\SweOssEagerHi}{+2.7}
\newcommand{\SweOssEagerLo}{$-$2.4}

\newcommand{\SweOssEagerSolvedCost}{1.53}

\newcommand{\SweOssLenientHi}{8.4}
\newcommand{\SweOssLenientLo}{6.6}

\newcommand{\SweOssOvf}{+0.2}

\newcommand{\SweOssOvfHi}{+2.7}
\newcommand{\SweOssOvfLo}{$-$2.4}

\newcommand{\SweOssRateBudget}{24.6}
\newcommand{\SweOssRateCadoc}{24.3}
\newcommand{\SweOssRateEager}{24.6}
\newcommand{\SweOssRateLazy}{24.8}
\newcommand{\SweOssRatePlus}{25.3}

\newcommand{\SweOssRounds}{3}
\newcommand{\SweOssStepBudget}{35.6}
\newcommand{\SweOssStepCadoc}{52.0}
\newcommand{\SweOssStepEager}{58.8}
\newcommand{\SweOssStepLazy}{45.6}
\newcommand{\SweOssStepPlus}{52.1}

\newcommand{\SweOssSubmittedEager}{+3.4}
\newcommand{\SweOssSubmittedEagerHi}{+6.3}
\newcommand{\SweOssSubmittedEagerLo}{+0.4}

\newcommand{\SweOssUnknownHi}{8.0}
\newcommand{\SweOssUnknownLo}{7.3}
\newcommand{\SweOssVerdict}{the shortfall did not replicate, and a gap as large as in the first run is excluded}
\newcommand{\SwePatchNotApplied}{0}
\newcommand{\SwePkgChanged}{0}
\newcommand{\SwePkgPatches}{19}
\newcommand{\SwePkgResolved}{13}

\newcommand{\SwePoolCadocSolved}{0.97}
\newcommand{\SwePoolCadocSolvedHi}{1.02}
\newcommand{\SwePoolCadocSolvedLo}{0.92}

\newcommand{\SwePoolEagerSolvedCost}{1.47}
\newcommand{\SwePoolEagerSolvedHi}{1.54}
\newcommand{\SwePoolEagerSolvedLo}{1.40}

\newcommand{\SwePoolOvfLo}{$-$3.0}

\newcommand{\SwePoolOvfSolved}{1.21}
\newcommand{\SwePoolOvfSolvedHi}{1.29}
\newcommand{\SwePoolOvfSolvedLo}{1.14}

\newcommand{\SwePoolPlusSolved}{0.97}
\newcommand{\SwePoolPlusSolvedHi}{1.03}
\newcommand{\SwePoolPlusSolvedLo}{0.93}
\newcommand{\SweRateEarlyBudget}{39.3}
\newcommand{\SweRateEarlyCadoc}{38.3}
\newcommand{\SweRateEarlyEager}{38.9}
\newcommand{\SweRateEarlyLazy}{36.6}
\newcommand{\SweRateEarlyPlus}{38.1}

\newcommand{\SweResetCheckBreaks}{1}
\newcommand{\SweResetCheckDiffering}{16}
\newcommand{\SweResetCheckEmpty}{1}
\newcommand{\SweResetCheckFailsTests}{11}
\newcommand{\SweResetCheckLazyLost}{9}

\newcommand{\SweResetCheckNoSource}{3}
\newcommand{\SweResetCheckOtherLost}{7}
\newcommand{\SweResetCheckSessions}{12}
\newcommand{\SweResetEager}{+2.8}
\newcommand{\SweResetEagerCostFifty}{2.97}

\newcommand{\SweResetEagerCostTwelve}{2.15}
\newcommand{\SweResetEagerCostTwelveHi}{2.20}
\newcommand{\SweResetEagerCostTwelveLo}{2.10}
\newcommand{\SweResetEagerEngineCostTwelve}{0.79}

\newcommand{\SweResetEagerEngineSolvedCost}{0.87}

\newcommand{\SweResetEagerHi}{+5.1}

\newcommand{\SweResetEagerLo}{+0.4}

\newcommand{\SweResetEagerSolvedCost}{1.78}

\newcommand{\SweResetEvictedMaxPct}{65.1}
\newcommand{\SweResetEvictedMinPct}{43.2}
\newcommand{\SweResetFlawEager}{+2.0}

\newcommand{\SweResetFlawIssues}{30}

\newcommand{\SweResetFlawOvf}{$-$1.8}
\newcommand{\SweResetFlawOvfHi}{$-$0.1}
\newcommand{\SweResetFlawOvfLo}{$-$3.7}
\newcommand{\SweResetFlawOvfTier}{a detectable degradation, smaller than 5 points}
\newcommand{\SweResetGoldEager}{+2.8}

\newcommand{\SweResetGoldN}{3}
\newcommand{\SweResetGoldOvf}{$-$1.6}

\newcommand{\SweResetOvf}{$-$1.5}
\newcommand{\SweResetOvfCostFifty}{0.93}

\newcommand{\SweResetOvfCostTwelve}{1.10}

\newcommand{\SweResetOvfHi}{+0.1}
\newcommand{\SweResetOvfLo}{$-$3.2}

\newcommand{\SweResetOvfTier}{no detectable degradation; a degradation of more than 5 points is excluded}

\newcommand{\SweResetRateBudget}{37.9}
\newcommand{\SweResetRateCadoc}{36.9}
\newcommand{\SweResetRateEager}{33.6}
\newcommand{\SweResetRateLazy}{36.3}
\newcommand{\SweResetRatePlus}{36.8}
\newcommand{\SweResetRounds}{3}
\newcommand{\SweResetSessions}{302}
\newcommand{\SweResetStepBudget}{43.2}

\newcommand{\SweResetStepEager}{53.6}
\newcommand{\SweResetStepLazy}{45.9}

\newcommand{\SweResetSubmittedEager}{+2.4}

\newcommand{\SweResetSubmittedOvf}{$-$0.7}

\newcommand{\SweResetSweepsCadoc}{1.9}
\newcommand{\SweResetSweepsEager}{27.0}
\newcommand{\SweResetSweepsLazy}{1.2}
\newcommand{\SweResetSweepsPlus}{1.8}
\newcommand{\SweRounds}{5}
\newcommand{\SweRoundsAll}{3}

\newcommand{\SweSentenceRelative}{The ratio of the solve rates of \ours{} and eager sweeping is 0.96 (95\% interval 0.92 to 1.02), so the secondary criterion (a lower bound of at least 0.9) holds.}
\newcommand{\SweSessions}{60}

\newcommand{\SweShadowFlips}{0}
\newcommand{\SweShadowIssues}{0}
\newcommand{\SweSplitMedianK}{6}

\newcommand{\SweSplitQOne}{6}
\newcommand{\SweSplitQThree}{6}
\newcommand{\SweTenCheckBreaks}{2}
\newcommand{\SweTenCheckDiffering}{37}
\newcommand{\SweTenCheckEmpty}{7}
\newcommand{\SweTenCheckFailsTests}{27}
\newcommand{\SweTenCheckLazyLost}{18}
\newcommand{\SweTenCheckNoArgs}{2}
\newcommand{\SweTenCheckNoChange}{4}
\newcommand{\SweTenCheckNoSource}{1}
\newcommand{\SweTenCheckOtherLost}{19}
\newcommand{\SweTenCheckSessions}{12}
\newcommand{\SweTenEager}{$-$2.2}
\newcommand{\SweTenEagerCostFifty}{3.87}

\newcommand{\SweTenEagerCostTwelve}{2.28}

\newcommand{\SweTenEagerHi}{+0.4}
\newcommand{\SweTenEagerLo}{$-$4.9}
\newcommand{\SweTenEagerRatio}{0.94}
\newcommand{\SweTenEagerRatioHi}{1.01}
\newcommand{\SweTenEagerRatioLo}{0.87}
\newcommand{\SweTenEagerSolvedCost}{1.83}

\newcommand{\SweTenOvf}{$-$0.6}
\newcommand{\SweTenOvfCostFifty}{1.04}

\newcommand{\SweTenOvfCostTwelve}{1.24}

\newcommand{\SweTenOvfHi}{+1.3}
\newcommand{\SweTenOvfLo}{$-$2.5}

\newcommand{\SweTenOvfSolvedCost}{1.15}

\newcommand{\SweTenOvfTier}{no detectable degradation; a degradation of more than 5 points is excluded}
\newcommand{\SweTenRateBudget}{35.2}
\newcommand{\SweTenRateCadoc}{36.1}
\newcommand{\SweTenRateEager}{36.9}
\newcommand{\SweTenRateLazy}{34.7}
\newcommand{\SweTenRatePlus}{35.9}
\newcommand{\SweTenRounds}{3}

\newcommand{\ThAccHi}{100}
\newcommand{\ThAccLo}{68}
\newcommand{\ThCorrHi}{0.54}
\newcommand{\ThCorrLo}{0.24}

\newcommand{\ThNstarObsOH}{17.7}

\newcommand{\ThNstarPredOH}{17.9}

\newcommand{\ThOHOptFifty}{75}
\newcommand{\ThOHPredFifty}{9}
\newcommand{\ThSignLo}{95}
\newcommand{\UniCross}{355}
\newcommand{\UniEta}{1.16}
\newcommand{\UniEtaBound}{4.3}
\newcommand{\UniEtaL}{27}
\newcommand{\UniNstar}{18}
\newcommand{\UniTzero}{43}

\newcommand{\WorseThanNeverPct}{1.6}

\newcommand{\XpriorRestVsPlainPts}{0.9}
\newcommand{\XpriorRestWorstPct}{7.7}
\newcommand{\XpriorScaleRatio}{3.1}

\newcommand{\XpriorVsPlainPts}{8.4}

\newcommand{\XpriorWorstPct}{9.5}


\graphicspath{{./}}

\newtheorem{theorem}{Theorem}
\newtheorem{lemma}{Lemma}
\newtheorem{proposition}{Proposition}
\newtheorem{corollary}{Corollary}
\theoremstyle{remark}

\newcommand{\ours}{\textsc{LazySweep}}
\newcommand{\oursp}{\textsc{LazySweep}\textsuperscript{+}}
\newcommand{\oursq}{\textsc{LazySweep}\textsubscript{$q$}}
\newcommand{\x}{$\times$}

\title{Mark Now, Sweep Later: Scheduling Context Edits under Prefix Caching in LLM Agents}

\author{\person{Haoxuan Jia}{1,*},
\person{Yingguang Yang}{2,*},
\person{Yang Liu}{2},
\person{Shang Luo}{2},
\person{Chenhao Wu}{3},
\person{Yangming Li}{4},
\\
\person{Yancheng Chen}{3},
\person{Kefu Xu}{2},
\person{Congjing Ran}{5},
\person{Hao Peng}{6},
\person{Philip S. Yu}{7},
\person{Bin Chong}{2,\textdagger}}
\affiliations{\institution{1}{Nanyang Technological University}\quad \institution{2}{Peking University}\quad \institution{3}{University of Chinese Academy of Sciences}\\
\institution{4}{Tsinghua University}\quad \institution{5}{Wuhan University}\quad \institution{6}{Beihang University}\quad \institution{7}{University of Illinois Chicago}}
\authornotes{\textsuperscript{*}Equal contribution. \quad \textsuperscript{\textdagger}Corresponding author.}
\correspondence{Bin Chong (\href{mailto:chongbin@pku.edu.cn}{chongbin@pku.edu.cn})}
\hypersetup{pdftitle={Mark Now, Sweep Later: Scheduling Context Edits under Prefix Caching in LLM Agents},pdfauthor={Haoxuan Jia, Yingguang Yang, Yang Liu, Shang Luo, Chenhao Wu, Yangming Li, Yancheng Chen, Kefu Xu, Congjing Ran, Hao Peng, Philip S. Yu, Bin Chong}}

\AddToHookNext{shipout/foreground}{%
  \put(\dimexpr1in+\oddsidemargin\relax,-66bp){\makebox[0pt][l]{%
    \includegraphics[height=25bp]{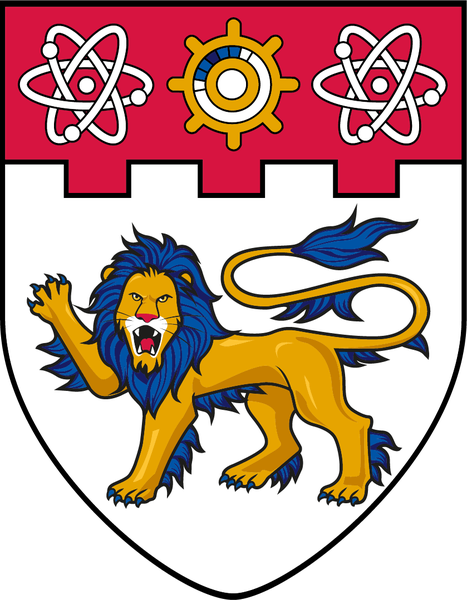}\hspace{6bp}%
    \includegraphics[height=25bp]{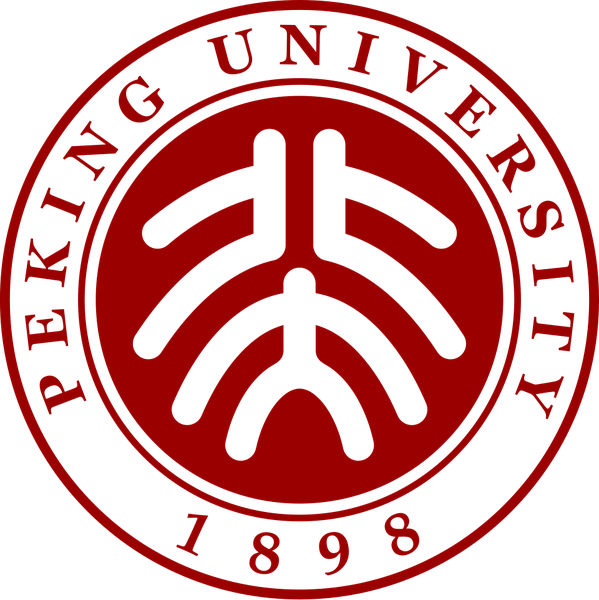}\hspace{6bp}%
    \includegraphics[height=25bp]{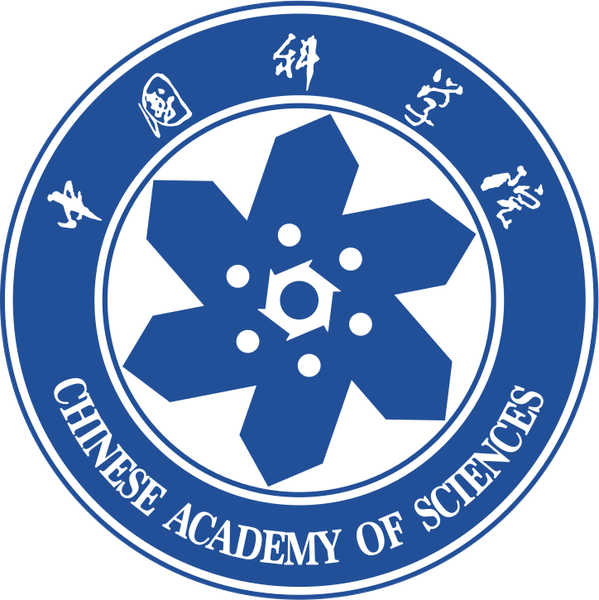}\hspace{6bp}%
    \includegraphics[height=25bp]{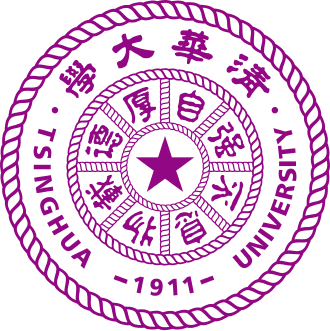}\hspace{6bp}%
    \includegraphics[height=25bp]{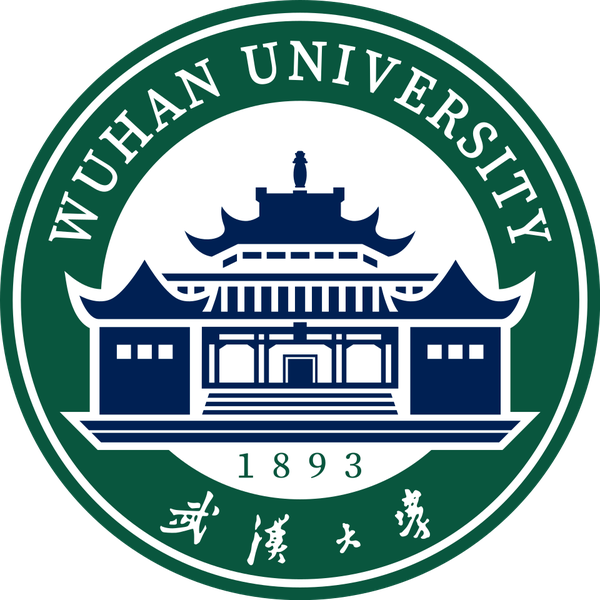}\hspace{6bp}%
    \includegraphics[height=25bp]{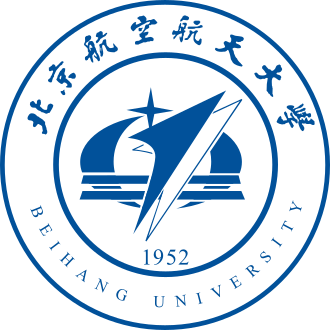}\hspace{6bp}%
    \includegraphics[height=25bp]{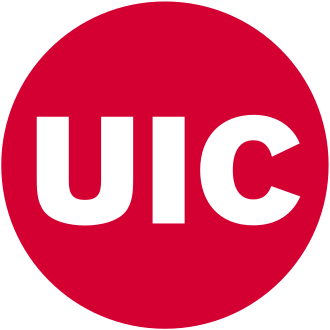}}}}

\begin{document}

\maketitle

\begin{abstract}
LLM agents process their full context on each call, and prefix caching makes this affordable: a token behind an unchanged prefix costs 10--50\x{} less than a recomputed one.
Agent harnesses still replace old tool results with stubs, but every edit forces the context after it to be recomputed.
How often to edit is a hand-set constant, and the evidence conflicts: masking halves a coding agent's cost in one study and raises it in others.
No timing rule has yet been compared with the optimal schedule in hindsight on real sessions.
Separating \emph{marking} (what is dead) from \emph{sweeping} (deciding when to remove them), as CADOC does, makes sweeping a rent-or-buy problem with a changing price. A dead token incurs a cache-read rent at every call, and a sweep pays to recompute everything it retains.
We compute the exact optimal schedule in hindsight and propose \ours{}, which sweeps once the rent paid reaches the current price.
For full sweeps it is $2(1+\eta)$-competitive, with $\eta$ the price's rise within a cycle, and in steady state it loses only to second order.
Across \NSessions{} sessions and seven price ratios, \ours{} always stays within \BalWorstPct\% of the optimum, whereas a fixed schedule tuned to each ratio is up to \LosoFixedHiPct\% off, and CADOC's rule costs up to \DedupPoolFiftyPct\% more when results die out of order.
In \SweAllRunsWord{} preregistered live runs on SWE-bench Verified, \ours{} solves as many issues as eager masking and overflow-only sweeping to within 2 points, while eager masking pays \SweAllEagerCostLo--\SweAllEagerCostHi\x{} as much for input.
\end{abstract}

\section{Introduction}
\begin{figure*}[t]
\centering
\includegraphics[width=\textwidth]{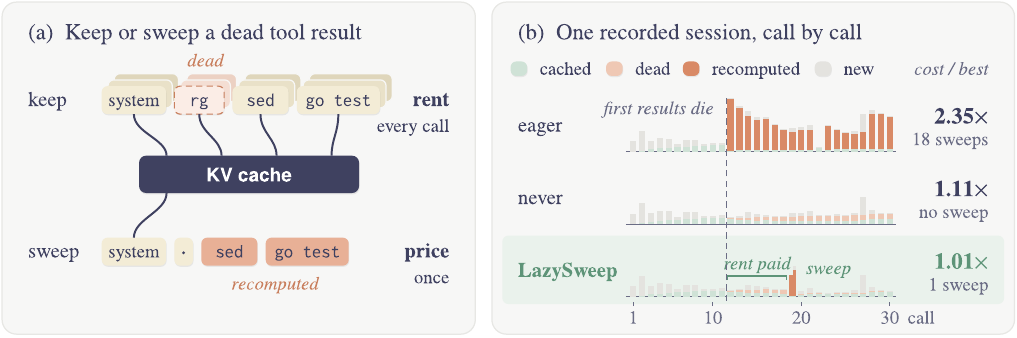}
\caption{\textbf{Sweeping is a rent-or-buy problem.} (a)~A dead tool result that stays in the prompt is read from the KV cache at every later call: a rent. Replacing it by a stub changes the prefix, so everything after the stub is recomputed once, at $w$ instead of $r$: a price. (b)~A recorded Codex session of median length (\SessFigCalls{} calls, $M{=}10$, 12.5\x{} prices; the commands in (a) come from it), with the input cost of each call as bar height. Once results die (call \SessFigFirstDeath), eager masking sweeps at almost every call and never sweeping pays rent to the end. \ours{} lets the rent add up to the price and sweeps once, at call \SessFigLazySweepCall; the best schedule in hindsight sweeps at call \SessFigOptSweepCall.}
\label{fig:teaser}
\end{figure*}

An LLM agent works in a loop: the model reads the task and everything that has happened so far, emits a tool call, and the result is appended to its context. Because the whole history is re-read at every step, input dwarfs output. Codex sessions on SWE-bench Pro send 131 input tokens per output token~\citep{vllm2026mooncake}, and the median call in a week of GitHub Copilot traffic has a 275:1 ratio~\citep{liu2026copilotv2}. \emph{Prefix caching} makes this affordable. The attention keys and values of a prompt prefix are kept and reused by any later prompt that starts with the same tokens~\citep{kwon2023vllm,zheng2024sglang,gim2024promptcachev2}, and providers charge a tenth of the uncached price for a cached input token, or a fortieth on the newest models~\citep{anthropic2026docs}. Practitioners treat the cache hit rate as the first metric of a production agent~\citep{manus2025context,vllm2026agentx}.

Contexts still grow, so harnesses edit them. The most common edit replaces tool results older than a few steps by a short stub, either at every step~\citep{lindenbauer2025complexity,mason2026pichay} or in batches~\citep{xu2026tokenpilot,nguyen2026cliff,anthropic2026docs}, and heavier edits summarize whole spans~\citep{kang2025acon,li2026selfcompact}. An edit shortens every later prompt, but it also changes the prefix, so the cache must recompute everything retained behind it (Figure~\ref{fig:teaser}a). In production, the first call after a compaction loses a median of 66\% of its cache hit rate~\citep{liu2026copilotv2}.

When to edit is mostly a hand-set constant: at every step, every three steps, once 5{,}000 tokens can be cleared, or once the context passes 100{,}000 tokens. Such constants do not move with the price of a cache miss, and the evidence behind them conflicts. A widely cited study finds that masking old observations halves the cost of a coding agent~\citep{lindenbauer2025complexity}, while later work finds sliding windows and trimming more expensive than not editing at all~\citep{nguyen2026cliff,fu2026akv}.

Two recent systems take the timing from the cache instead. Self-GC commits a planner's edits once the forecast saving exceeds the cost of invalidating the cache~\citep{hao2026selfgc}, while CADOC commits batched replacements once their waiting cost reaches the cost of rebuilding the cached tail~\citep{yao2026cadoc}. Both have been compared only against fixed heuristics. How far any timing rule is from the best schedule, and when it fails, is still unknown.

We show that the conflicting reports are one phenomenon seen at different cache prices, and we measure timing rules against the best schedule in hindsight. Dead content that remains in the prompt incurs a cache read at every call, a rent. Removing it costs the recompute premium on everything retained behind it, a price. Deciding when to remove it is therefore a rent-or-buy problem, with two complications. The price moves: it rises as live content arrives behind the dead and falls as later content dies. And because a session ends, the price must cover everything a sweep retains, not only the cached tail following the newest dead segment that CADOC prices for its endless stream. Following CADOC, we separate \emph{marking} (what is dead) from \emph{sweeping} (when it is removed) and focus on the sweeping rule. On a recorded Codex session (Figure~\ref{fig:teaser}b), eager masking sweeps \SessFigEagerSweeps{} times and pays \SessFigEagerRatio\x{} the optimal input cost, never sweeping pays \SessFigNeverRatio\x, and \ours, our rule, sweeps once and pays \SessFigLazyRatio\x. Our contributions are:
\begin{itemize}[leftmargin=*,itemsep=1pt,topsep=2pt,parsep=0pt]
\item \textbf{The reversal.} Re-pricing the publicly released runs from the masking study shows that its cost advantage reverses once a cache miss costs about ten times a hit (Section~\ref{sec:released}).
\item \textbf{A yardstick and its theory.} We split the cost of any sweep schedule into rent and price, exactly also for engine time, and compute the best schedule in hindsight. The break-even rule \ours{} is $2(1+\eta)$-competitive for full sweeps, where $\eta$ measures how far the price moves within a cycle, a dependence no deterministic rule avoids. In steady state its loss is only second order, while CADOC's tail price is near optimal there but has no worst-case guarantee (Section~\ref{sec:model}).
\item \textbf{Timing rules against the optimum.} On \NSessions{} recorded sessions from \NSets{} trace sets and seven price ratios, every fixed schedule fails at some ratio, while \ours{} stays within \BalWorstPct\% of the optimum and, with a session-length prior, within \MarksPlusWorstPct\% under all six marking rules we tested. When rerun commands kill results out of order, as in harnesses that drop superseded file reads, CADOC's rule costs \DedupPoolTwelvePct--\DedupPoolFiftyPct\% more. On vLLM, \ours{} shortens sessions while the cache holds them, and counting evicted tokens as rent recovers the decisions of eager masking when it does not (Sections~\ref{sec:engine} and~\ref{sec:exp}).
\item \textbf{Live behaviour.} In \SweAllRunsWord{} preregistered runs on real issues with agents from two model families, \ours{} solves as many issues as eager masking and as sweeping only on overflow within 2 points when pooled, while eager masking pays \SweAllEagerCostLo--\SweAllEagerCostHi\x{} as much for input (Section~\ref{sec:behaviour}).
\end{itemize}

\section{Released Runs, Re-Priced}
\label{sec:released}

\citet{lindenbauer2025complexity} ran SWE-agent on the 500 SWE-bench Verified instances with no context management, with observation masking (results older than $M{=}10$ turns replaced by a placeholder at every step) and with LLM summarization, and released every trajectory with its prompts and the provider's cached and uncached token counts. We bill each run as it was executed. A prompt token costs $r$ if it lies in the longest common prefix with the previous prompt of the same session and $w$ otherwise. We vary $\kappa=w/r$ over the price sheets in use since 2024, from no discount ($\kappa{=}1$) through the 10\x{} of most current APIs to the 12.5\x, 25\x{} and 50\x{} of one provider's successive model generations~\citep{anthropic2026docs}. Both arms are real runs, so differences in agent behaviour are included.

\begin{figure}[t]
\centering
\includegraphics[width=0.5\textwidth]{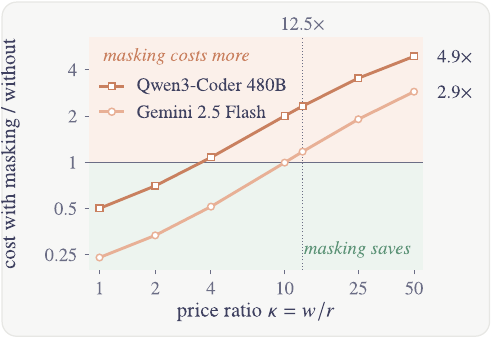}
\caption{Input cost of the masked arm relative to the unedited arm of the same released runs, as a function of the price ratio between an uncached and a cached token. Masking pays off without a cache discount and costs more from about $w/r=10$ on.}
\label{fig:reversal}
\end{figure}

Figure~\ref{fig:reversal} shows the result (every arm in Table~\ref{tab:released}, Appendix~\ref{app:released}). Without a cache discount, masking cuts input cost to \RevQcOne\x{} for Qwen3-Coder, in line with the original paper's 52.7\% saving. But masking also lowers the cache hit rate, from \HitGemRaw\% to \HitGemMask\% for Gemini and from \HitQcRaw\% to \HitQcMask\% for Qwen3-Coder. At $\kappa{=}10$ it no longer saves anything for Gemini (\RevGemTen\x) and doubles the bill for Qwen3-Coder (\RevQcTen\x). At 12.5\x{} it costs \RevGemAnth--\RevQcAnth\x{} as much as not editing (\ProvGemAnth--\ProvQcAnth\x{} with the token split the provider reported), and at 50\x{} \RevGemFifty--\RevQcFifty\x, at similar solve rates. The summarization arm, which edits in batches of 21 turns, keeps a \HitGemSum\% hit rate and stays cheaper than not editing up to $\kappa{=}50$. The study was right for its prices. What an edit costs depends on \emph{when} it is made, and the right timing moves with $\kappa$.

\section{Sweep Scheduling}
\label{sec:model}

\begin{figure*}[t]
\centering
\includegraphics[width=\textwidth]{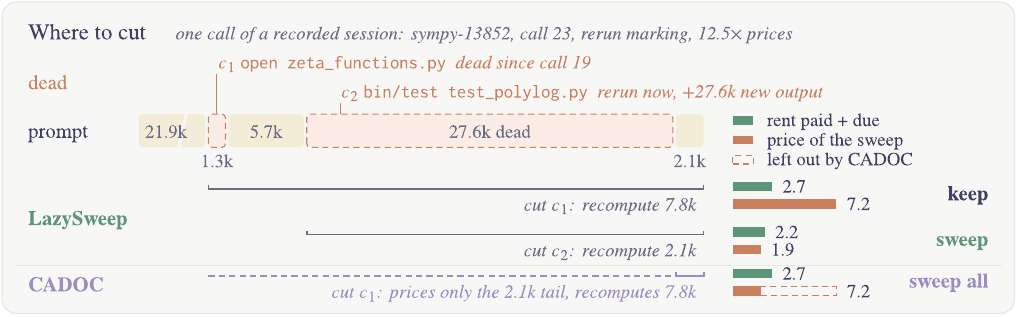}
\caption{\textbf{Where to cut.} One call of a recorded session (SWE-agent with Gemini~2.5 Flash on sympy-13852, rerun marking, 12.5\x{} prices; thousands of uncached tokens). An old file view $c_1$ is dead, and a large test output $c_2$ dies now because the test is rerun. \ours{} tries the deepest cut first. Sweeping from $c_1$ would also recompute the turns between the two, far more than the rent paid, so it keeps $c_1$. Sweeping from $c_2$ recomputes only a short tail, which the rent due already exceeds, so it sweeps there, as the best schedule in hindsight does. CADOC prices a sweep by the tail behind the newest dead result, so it sweeps both and pays for the turns in between.}
\label{fig:method}
\end{figure*}

\subsection{Model}

A session has calls $t=1,\dots,T$. Its context is an ordered list of \emph{segments}: the system prompt, each assistant message and each tool result. Segment $i$ has $s_i$ tokens and first appears in the prompt of call $a_i$, and segments are indexed in order of arrival. A \emph{marking rule} gives every segment a death time $d_i\in\{a_i{+}1,\dots,T\}\cup\{\infty\}$ and a stub length $e_i<s_i$. From call $d_i$ on, the segment may be replaced by its stub, which reclaims $g_i=s_i-e_i$ tokens. Rolling-window masking marks a tool result dead $M$ calls after it arrives; others mark results that are superseded, large or judged stale.

A dead segment is \emph{unswept} while it is still stored in full. A \emph{sweep} $(t,c)$ replaces, before the prompt of call $t$ is built, every unswept dead segment with index at least $c$ by its stub (Figure~\ref{fig:method}). We call $c$ the \emph{cut} and assume without loss of generality that segment $c$ is itself rewritten. A schedule $\sigma$ is a set of sweeps with at most one per call. Eager masking sweeps at every death, and an append-only harness never sweeps. Prompts are billed as in Section~\ref{sec:released}, with $w>r$ and $\kappa=w/r$, as API prompt caches and the automatic prefix caches of open engines do within a turn, when calls are seconds apart. Section~\ref{sec:engine} replaces prices by measured time.

\subsection{Rent and Price}

Let $n_t$ be the tokens of the segments appended at call $t$, let $I_t=\sum_{i:\,a_i<t}(e_i\text{ if }d_i\le t\text{ else }s_i)$ be the length the old context would have if dead segments vanished for free, and let
\[
A_t(c)=\sum_{i\ge c,\ a_i<t}\bigl(e_i\text{ if }d_i\le t\text{ else }s_i\bigr)
\]
be the tokens retained from the cut onwards after a sweep $(t,c)$. Write $G_t(\sigma)$ for the reclaimable tokens of segments dead but unswept after the sweep (if any) of call $t$.

\begin{lemma}[Decomposition]\label{lem:decomp}
The cost of a schedule $\sigma$ is
\[
\underbrace{\sum_t \bigl(r I_t+w\,n_t\bigr)}_{\text{base}}
+\underbrace{r\sum_t G_t(\sigma)}_{\text{rent}}
+\underbrace{(w-r)\!\!\sum_{(t,c)\in\sigma}\!\!A_t(c)}_{\text{price}} .
\]
\end{lemma}

The base cost is the same for every schedule, and CADOC uses the same split. A dead token that stays pays $r$ at every call, and a sweep pays $w-r$ on every token it retains after the cut, regardless of how few tokens it removes (Figure~\ref{fig:method}; proofs in Appendix~\ref{app:proofs}). A sweep that reclaims $g$ tokens therefore pays off only if the session lasts at least $(\kappa-1)A_t(c)/g$ more calls. Eager masking pays no rent and the highest price, and an append-only harness the reverse. When $w=r$ the price vanishes and eager masking is optimal, which is the regime in which it was first evaluated.

\subsection{Offline Optimum}

In hindsight, the best schedule can be computed exactly. Let $x_1<\dots<x_G$ be the segments that die within the session.

\begin{theorem}[Offline optimum]\label{thm:dp}
The schedule that minimizes rent plus price can be computed in $O(G\,T^3)$ time.
\end{theorem}

The price $A_t(c)$ of a sweep depends only on $(t,c)$ and not on earlier sweeps, so a dynamic program over time windows and dead segments finds the optimum (Appendix~\ref{app:proofs}). The optimum over \emph{full} sweeps, which always cut at the earliest unswept dead segment, takes $O(T^2)$ time and is the comparator for position-blind rules and for engine time.

\subsection{A Break-Even Rule}
\label{sec:online}

A harness does not know how long a session will last or what will die next. Like CADOC's commit rule, \ours{} (Algorithm~\ref{alg:ls}) keeps, for every unswept dead segment $i$, the rent $p_i$ it has paid so far. Before call $t$ it compares, for each unswept dead segment $c$, the rent that the suffix from $c$ has paid and owes at this call with the price of sweeping it,
\begin{equation}\label{eq:test}
R_t(c)=\sum_{i\ge c}\bigl(p_i+r\,g_i\bigr),\qquad K_t(c)=(w-r)\,A_t(c),
\end{equation}
the sum running over unswept dead segments, and it sweeps the deepest suffix with $R_t(c)\ge K_t(c)$ (Figure~\ref{fig:method}). Counting the rent due makes the rule sweep at once a large result that dies near the end of the context. The rule has no parameter beyond the price sheet. With $w=r$ it sweeps at every death, like eager masking; as $\kappa$ grows it waits longer, and if the rent never reaches the price it never sweeps.

\begin{algorithm}[t]
\caption{\ours{} (one call)}\label{alg:ls}
\begin{algorithmic}[1]
\REQUIRE unswept dead segments $c_1<\dots<c_k$ with rent paid $p_{c_1},\dots,p_{c_k}$
\FOR[deepest suffix first]{$j=1,\dots,k$}
  \IF[Eq.~\eqref{eq:test}]{$R_t(c_j)\ge K_t(c_j)$}
     \STATE replace $c_j,\dots,c_k$ by their stubs;\ \textbf{break}
  \ENDIF
\ENDFOR
\STATE send the prompt
\STATE $p_c\gets p_c+r\,g_c$ for every dead segment $c$ still unswept
\end{algorithmic}
\end{algorithm}

\subsection{Guarantees}
\label{sec:guarantees}

The rule applies the ski-rental principle~\citep{karlin1988competitive} to a suffix, and for full sweeps it inherits a guarantee in the style of the TCP acknowledgment problem~\citep{dooly2001tcpjacm}. Unlike in the classical setting, the price is not constant. It grows while the rule waits, as live tokens arrive after the dead ones, and it drops when later segments die. We define a cycle as the sequence of calls between two consecutive sweeps performed by the rule. The calls after its last sweep form a final cycle.

\begin{theorem}[Competitive bound]\label{thm:comp}
Let \ours{} be restricted to full sweeps, and let $1+\eta$ be the largest ratio between the highest and the lowest price that the rule faces within one of its cycles, the final one included. Then its rent plus price is at most $2(1+\eta)$ times that of the best full-sweep schedule in hindsight. No deterministic online rule has a ratio below $2$.
\end{theorem}

With a constant price this is the classical factor $2$. The dependence on $\eta$ cannot be avoided: if a dead segment pays rent at rate $\rho$ while its price grows at rate $\mu$, every deterministic rule has ratio at least $2+\mu/\rho$, and comparing the rent with the current price, as \ours{} does, gives $2/(1-\mu/\rho)$ (Proposition~\ref{prop:inflation}). Because $\eta$ is measured on the rule's own cycles, the theorem certifies a run after the fact; with rolling windows and bounded call sizes, $\eta$ can also be bounded in advance (Corollary~\ref{cor:apriori}). On real sessions the certified factor has a median of \BoundFactorMedLo--\BoundFactorMedHi{} across trace sets, yet the ratio actually attained has a median of only \BoundRatioMedLo--\BoundRatioMedHi. A steady-state analysis explains the gap.

\paragraph{Steady state.} The factor $2$ needs an adversary that ends the session right after a sweep, and a large $\eta$ needs a price that climbs within a cycle. Neither is typical of a long session with regular arrivals. In the \emph{uniform session}, every call appends $D$ tokens: $b$ permanent ones and a tool result that dies $M$ calls later, leaving a stub of $e$. Let $g=D-b-e$, $\nu=b+e$ and $A_0=(M-1)D-b$. A full sweep after $n$ deaths retains $A_0+n\nu$ tokens, so sweeping every $n$ calls costs, per call, the amortized price plus the rent of the garbage that piles up in a cycle,
\begin{equation}\label{eq:phi}
\phi(n)=r\Bigl[\frac{(\kappa-1)A_0}{n}+\frac{g\,(n-1)}{2}+(\kappa-1)\nu\Bigr].
\end{equation}

\begin{theorem}[Steady state]\label{thm:steady}
In the uniform session, as $T\to\infty$, the rent plus price per call of the best full-sweep schedule tends to $\Phi^\star=\min_{n\ge1}\phi(n)$. \ours{} makes only full sweeps, one every $L$ calls, $L$ the least integer with $gL(L+1)/2\ge(\kappa-1)(A_0+L\nu)$. If $(\kappa-1)\nu\ge g/2$, then with $S=\sqrt{2(\kappa-1)A_0\,g}$ and $\delta=((\kappa-1)\nu-g/2)/S$,
\begin{equation}\label{eq:steady}
\frac{\phi(L)}{\Phi^\star}\le\frac{\delta+\sqrt{1+\delta^2}}{1+\delta}+\frac{g}{2S}\le1+\frac{\delta^2}{2}+\frac{g}{2S}.
\end{equation}
The rule that prices only the tail behind the newest dead segment sweeps every $L_C$ calls, $L_C$ the least integer with $gL_C(L_C+1)/2\ge(\kappa-1)(M-1)D$, and $\phi(L_C)/\Phi^\star\le1+b/(2A_0)+g/S$.
\end{theorem}

Test~\eqref{eq:test} is the classical balance of holding and ordering costs~\citep{harris1913many}, except that it prices the sweep at the end of the cycle, $A_0+L\nu$. \ours{} therefore waits about $\delta+\sqrt{1+\delta^2}$ times the optimal period. The extra wait costs only to second order, because a period $x$ times the optimal one costs $(x+1/x)/2$ times the optimum on the part of Eq.~\eqref{eq:phi} that depends on $n$. For $M{=}10$, 40\% permanent tokens and $\kappa{=}12.5$, \ours{} is within \SteadyExLsPct\% of the optimum in steady state, while Theorem~\ref{thm:comp} certifies only $\UniEtaBound$ for the same session. Over \SteadyCells{} uniform sessions with $M\le20$ and $\kappa\le50$ its median ratio is \SteadyLsMed; the worst, \SteadyLsMax, comes with short windows and mostly permanent calls.

\paragraph{Relation to CADOC.} For full sweeps, test~\eqref{eq:test} takes the same form as CADOC's commit rule~\citep{yao2026cadoc} but uses a different price. CADOC counts only the cached tokens following the newest dead segment (Figure~\ref{fig:method}). Theorem~\ref{thm:steady} shows when this is the right choice. In steady state the tokens retained between dead segments cost $(\kappa-1)\nu$ per call whatever the period, so leaving them out picks nearly the optimal period (median ratio \SteadyTailMed, worst \SteadyTailMax{} over the same sessions), whereas including them makes \ours{} wait longer. A session ends, however, and a schedule that never sweeps never incurs that cost. Leaving it out then removes any guarantee, even at a constant price. With $B$ retained tokens between two small dead segments and a cached tail of $H$, the tail rule pays about $1+B/H$ times the cost of not sweeping if the session ends right after it sweeps (Proposition~\ref{prop:cadoc}). CADOC's bound, $2Q_{\max}/Q_{\min}$ over its tail prices, covers that cost only when every schedule pays it alike, whereas Theorem~\ref{thm:comp} includes it. The two prices thus trade a second-order loss in steady state for a worst-case guarantee, and they differ most where sessions are short, ratios high or marks out of order (Section~\ref{sec:exp}).

\subsection{Extensions}
\label{sec:extensions}

\paragraph{A session-length prior.} Not knowing how long a session will last costs in two ways. A sweep made shortly before the end is wasted, and a large result that dies soon after it arrives, cheapest to sweep at its death, is kept for the rest of the session if its price then rises faster than its rent ($\mu\ge\rho$). Given past sessions, \oursp{} uses only the mean residual life $m(t)=\mathbb{E}[T-t\mid T>t]$ and sweeps the deepest suffix with
\[
\rho_t(c)\,m(t)\ge K_t(c)\quad\text{and}\quad R_t(c)+(w-r)\,n_t\ge K_t(c),
\]
where $\rho_t(c)=r\sum_{i\ge c}g_i$ is the rent of the suffix per call. The first condition, a gate, skips suffixes whose rent over the expected rest of the session cannot repay the price. The second anticipates the rise in price that one call of waiting brings. A result that dies at the end of the context is then swept at once whenever waiting a call would cost more than the sweep, which is the worst-case optimal decision for a single segment (Proposition~\ref{prop:death}).

\paragraph{When the cache evicts.} The model takes a cached token to stay cached. On a shared engine under memory pressure, or after a provider's cache expires, part of the prefix that a call expects to hit is recomputed.

\begin{corollary}[Eviction]\label{cor:evict}
If at every call a share $q$ of the tokens that would be read from the cache is recomputed, every schedule costs what Lemma~\ref{lem:decomp} gives with $r$ replaced by $r_q=r+(w-r)q$. A dead token then pays a rent of $r_q$ and a sweep $(w-r)(1-q)$ per retained token, and Theorem~\ref{thm:comp} holds for \ours{} at the ratio $w/r_q$, which falls to 1, where eager masking is optimal, as $q\to1$.
\end{corollary}

A harness measures $q$ as the share of the tokens it expected to hit that the provider reports as uncached. \oursq{} uses this share over the session's earlier calls, so it makes the same decisions as \ours{} when no tokens are evicted.

\section{Engine-Level Cost}
\label{sec:engine}

Prices summarize what a token costs a provider to serve. An operator who runs the engine pays in time instead, and time is not linear in token counts. We measured vLLM~0.11 serving Qwen3-8B (FP8 weights) with automatic prefix caching on one NVIDIA H20, using \CalibRequests{} requests with cached prefixes of up to \CalibMaxK{}k tokens (Appendix~\ref{app:engine}). The time of a call with $c$ cached, $u$ uncached and $o$ generated tokens is
\begin{equation}\label{eq:engine}
\tau(c,u,o)=\lambda c+\alpha u+\alpha_2\,u\bigl(c+\tfrac{u}{2}\bigr)+\bigl(\beta+\gamma(c+u)\bigr)\,o,
\end{equation}
with $\alpha=\EngAlpha$\,ms, $\alpha_2=\EngAlphaTwo$\,ns, $\beta=\EngBeta$\,ms, $\gamma=\EngGamma$\,ns and $\lambda=\EngLookup\,\mu$s (median relative error \EngFitTTFT\% on time to first token and \EngFitTPOT\% on decode time per token; Figure~\ref{fig:engine}).

Rent and price carry over exactly.

\begin{lemma}[Engine decomposition]\label{lem:engine}
Under Eq.~\eqref{eq:engine} the time of a schedule $\sigma$ is a base that does not depend on $\sigma$ plus $\sum_t\bar r_t\,G_t+\sum_{(t,c)\in\sigma}\bar K_t(c)$, where
\[
\bar r_t=\lambda+\alpha_2u_t+\gamma o_t,\quad \bar K_t(c)=(\alpha-\lambda)A+\alpha_2A\bigl(P+\tfrac{A}{2}\bigr),
\]
$u_t$ and $o_t$ are the uncached and generated tokens of call $t$, $A=A_t(c)$, and $P=I_t-A$ is the retained context in front of the cut.
\end{lemma}

A dead token's rent thus increases with the prefill and output lengths of the call, and a sweep's price with the depth of the cut. Their exchange rate, which a price sheet fixes at one number, is
\[
\kappa_{\mathrm{hw}}=\frac{\alpha-\lambda+\alpha_2(P+A/2)}{\lambda+\alpha_2u+\gamma o}.
\]
At a 70k-token context it ranges from \KapHwShort{} for a 50-token tool call to \KapHwLong{} for a 2{,}000-token answer (\KapHwMedian{} for the median Codex output), around the 10--12.5\x{} of common price sheets. \ours{} needs no change. It uses the rent and price of Lemma~\ref{lem:engine}, with the mean output length of the session's earlier calls standing in for that of the coming call, and the full-sweep optimum takes $\tau$ as the cost of a call.

\section{Experiments}
\label{sec:exp}

\subsection{Setup}

\paragraph{Traces.} We use \NSets{} sets of recorded agent sessions, with \NSessions{} sessions and \NCalls{} LLM calls in total (Table~\ref{tab:data}, Appendix~\ref{app:tables}). Seven are coding agents: Codex CLI with GPT-5.4 on SWE-bench Pro~\citep[CX;][]{vllm2026mooncake}; the unedited and masked arms of SWE-agent with Gemini 2.5 Flash (SG, SG-m) and Qwen3-Coder 480B (SQ, SQ-m) on SWE-bench Verified~\citep{lindenbauer2025complexity}, which show different real behaviour on the same tasks; and OpenHands (OH) and SWE-agent (NS) sessions sampled from two public releases~\citep{nebius2024trajectories}. The other two are deep-research runs on BrowseComp-Plus~\citep[BR;][]{bcp2026trajectories} and a Claude Sonnet 4.6 assistant on GAIA~\citep[GA;][]{gaia2026traces}.

\paragraph{Marking and sweeping.} Unless stated otherwise, a tool result dies $M{=}10$ calls after it arrives, as in the released study, and leaves a 10-token stub. We compare sweep rules on the same marks: \emph{Eager} masking at every death; \emph{Never}; \emph{Every-$n$} calls for $n\in\{3,5,10,20,40\}$; \emph{Clear-$X$}, which sweeps everything once $X\in\{5\text{k},20\text{k},50\text{k},100\text{k}\}$ tokens can be reclaimed; \emph{Budget-$Y$}, which does so once the context exceeds $Y\in\{100\text{k},150\text{k}\}$ tokens; \ours{}; and \oursp{}, with a mean residual life estimated leave-one-out per trace set. Every-3 and Clear-5k are the published settings of two systems~\citep{xu2026tokenpilot,anthropic2026docs}. We report input cost relative to the offline optimum of Theorem~\ref{thm:dp} for the same marks.

\subsection{Price Ratios and Marking Rules}

\begin{table}[t]
\caption{Worst input cost relative to the offline optimum over seven price ratios ($M{=}10$). Best: the fixed rule with the best worst case per trace set, chosen in hindsight among eleven. LS, LS\textsuperscript{+}: \ours, \oursp. All ratios in Appendix~\ref{app:tables}.}
\label{tab:main}
\centering\small
\setlength{\tabcolsep}{2pt}
\begin{tabular}{@{}lrrrrrrr>{\columncolor{oursBg}}r>{\columncolor{oursBg}}r@{}}
\toprule
 & & & \multicolumn{4}{c}{fixed schedule} & & \multicolumn{2}{c}{ours} \\
\cmidrule(lr){4-7}\cmidrule(l){9-10}
 & Eager & Never & Ev-5 & Ev-20 & Cl-5k & Cl-50k & Best & LS & LS\textsuperscript{+} \\
\midrule
CX & 3.52 & 1.74 & 1.43 & 1.22 & 1.81 & 1.41 & 1.18 & 1.05 & \textbf{1.04} \\
SG & 4.19 & 3.40 & 1.58 & 1.29 & 1.33 & 1.89 & 1.24 & 1.04 & \textbf{1.03} \\
SG-m & 4.18 & 3.43 & 1.57 & 1.30 & 1.34 & 1.91 & 1.24 & 1.03 & \textbf{1.03} \\
SQ & 5.15 & 2.43 & 1.77 & 1.30 & 1.39 & 2.00 & 1.30 & 1.05 & \textbf{1.05} \\
SQ-m & 5.14 & 2.53 & 1.76 & 1.31 & 1.37 & 2.05 & 1.31 & 1.05 & \textbf{1.05} \\
OH & 4.84 & 1.81 & 1.79 & 1.24 & 1.33 & 1.80 & 1.24 & 1.07 & \textbf{1.04} \\
NS & 4.24 & 1.46 & 1.59 & 1.17 & 1.19 & 1.46 & 1.17 & 1.03 & \textbf{1.03} \\
BR & 4.99 & 1.37 & 1.80 & 1.28 & 1.29 & 1.37 & 1.28 & 1.03 & \textbf{1.02} \\
GA & 2.05 & 1.05 & 1.18 & 1.04 & 1.04 & 1.05 & 1.04 & 1.01 & \textbf{1.01} \\ 
\bottomrule
\end{tabular}
\end{table}

\begin{figure}[t]
\centering
\includegraphics[width=0.5\textwidth]{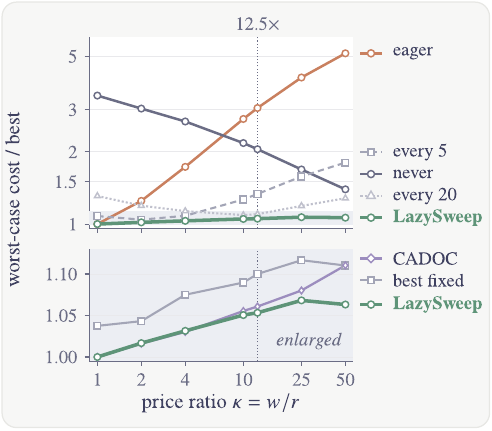}
\caption{\textbf{Worst case over the \NSets{} trace sets at every price ratio} ($M{=}10$ marking), relative to the best schedule in hindsight; the bottom panel enlarges the shaded band. \ours{} stays within \BalWorstPct\% at every ratio and CADOC's commit rule within \CadocWorstPct\%, while the best fixed rule per ratio, chosen in hindsight, is \RobBestFixedLoPct--\RobBestFixedHiPct\% off.}
\label{fig:robust}
\end{figure}

Table~\ref{tab:main} and Figure~\ref{fig:robust} give the main result. Without a cache discount, eager masking is optimal and \ours{} reproduces it exactly. As the ratio grows, eager masking drifts away from the optimum, to \EagerAtAnthLo--\EagerAtAnthHi\x{} at 12.5\x{} and up to \EagerWorst\x{} at 50\x, while never sweeping approaches it from as far as \NeverWorst\x. Every fixed rule is good only at some ratios. A harness knows its ratio, so the fair baseline is a fixed rule chosen for each ratio. Picked on the other eight trace sets, it is up to \LosoFixedTwelvePct\% off at 12.5\x{} and \LosoFixedFiftyPct\% at 50\x, against \BalTwelveWorstPct\% and \BalFiftyWorstPct\% for \ours. \ours{} is within \BalWorstPct\% of the optimum in all \NCells{} settings (median \BalMedianPct\%), no single session is more than \SessDistTotalMaxPct\% above it at 12.5\x{} (Table~\ref{tab:sessdist}), and at that ratio it costs \SaveVsEagerLo--\SaveVsEagerHi\% less than eager masking. Against not editing, the gain depends on session length. It reaches \SaveVsNeverBestPct\% on long coding sessions; on short research sessions, where not editing is within \NeverNearOptPct\% of the optimum, \ours{} costs \WorseThanNeverPct\% more. Under a hard 64k-token window \ours{} remains the cheapest rule (Table~\ref{tab:window}).

\paragraph{Other marking rules.} Table~\ref{tab:marks} in Appendix~\ref{app:tables} covers rolling windows of 5 and 20 calls, an age-and-size rule in the style of demand paging~\citep{mason2026pichay}, and two size-aware rules that kill large results early. Under the windows and the age rule, \ours{} stays within \RollBalWorstPct\% of the optimum. Under size-aware marking it is up to \SizeBalWorstPct\% off on the Codex traces, whose tool results are the largest. There the price of sweeping a large result that has just died rises faster than the rent accrues ($\mu\ge\rho$), so a rule that waits for the rent to reach the current price never sweeps it. The session-length prior repairs this: \oursp{} is within \MarksPlusWorstPct\% of the optimum in all \NMarkCells{} settings of the six marking rules, where every fixed rule is at least \MarksFixedWorstPct\% off somewhere.
\paragraph{A cache-aware commit rule.} As Theorem~\ref{thm:steady} suggests for marks that die in order, CADOC's commit rule~\citep{yao2026cadoc}, run on the same marks, is close to \ours{} at 12.5\x{} (\CadocAtAnthLoPct--\CadocAtAnthHiPct\% above the optimum). Over the seven ratios it is up to \CadocWorstPct\% off, against \BalWorstPct\% for \ours. It is better than \ours{} in \CadocBetterCells{} of \NCells{} settings, by at most \CadocVsBalBestPts{} points, and worse in \CadocWorseCells, by up to \CadocVsBalMaxPts{} points. The largest gap is on the short research sessions, where the part of the price that CADOC leaves out is what tells a rule to wait (Table~\ref{tab:cadoc}). When a rerun command kills a result, deaths come out of order and the gap grows. On the \DedupNSets{} sets that record commands, CADOC costs \DedupPoolTwelvePct\% more than \ours{} at 12.5\x{} and \DedupPoolFiftyPct\% more at 50\x, and it is up to \DedupCadocWorstHiPct\% off the optimum against \DedupLsWorstHiPct\% (Table~\ref{tab:dedup}). Shipping harnesses mark this way; Cline, for instance, drops earlier reads of a file once it is read again~\citep{cline2025context}. Most of the gap comes from the price, not from the cut: CADOC costs \DecompCadocOverFullTwelvePct\% more than \ours{} restricted to full sweeps, which costs \DecompFullOverLsTwelvePct\% more than \ours{} (Table~\ref{tab:dedupdecomp}).

\subsection{Engine Time}

We evaluate every rule on all traces under Eq.~\eqref{eq:engine} (Table~\ref{tab:engine}). Ratios are smaller than those for prices because session time includes decoding, which no rule changes. Eager masking makes sessions \EngEagerLo--\EngEagerHi\x{} as long as the optimum and is slower than never sweeping on every trace set, while \ours{} deciding with the engine model is within \EngBalWorstPct\% of the optimum. Deciding with a price sheet instead costs up to \EngBalAnthLossPct\% at 12.5\x{} and \EngBalFiftyLossPct\% at 50\x, because this engine's exchange rate is nearer 10 and moves with the output length.

We then replay \RepSessions{} recorded Codex sessions of \RepCallsLo--\RepCallsHi{} calls, \RepPeakLo k--\RepPeakHi k tokens at their longest, on the engine itself. Every prompt is rebuilt under each policy and sent with the recorded output length and a salt of its own, and plans use only what is known before each call (Appendix~\ref{app:engine}). The engine's cache hit rates agree with the simulator within \RepCacheErrPct\%, so the accounting of Section~\ref{sec:model} is what the engine does, and measured session time agrees with Eq.~\eqref{eq:engine} within \RepPredErrPct\% for every policy (Table~\ref{tab:replay}, Appendix~\ref{app:engine}). As predicted, eager masking is \RepEagerSlowPct\% slower than \ours, which is \RepBalSavePct\% faster than never sweeping, and eager masking makes the time to first token, the latency a user feels at every step, \RepTTFTEagerOverNever\x{} that of the unedited run. On this workload a well-chosen fixed period comes close to \ours{} (Every-5 differs from it by \RepBalVsEveryPct\%), as Table~\ref{tab:engine} predicts for Codex.

\paragraph{Several sessions at once.} Replayed \ConcC{} at a time (Table~\ref{tab:conc}), the rules keep their order in \ConcOrderBatches{} and both gaps widen: eager masking takes \ConcEagerSlowPct\% longer than \ours, which finishes \ConcBalSavePct\% sooner than never sweeping. Memory pressure changes the picture. With \PresSessions{} sessions on one A100 whose cache holds at most \PresWholeFrac{} of their peak context, prefixes are evicted before they are reused, and eager masking finishes first, in \PresEagerLo--\PresEagerHi\x{} the time of \ours{} (Appendix~\ref{app:engine}). Counting the misses as rent recovers this. On shared GPUs with a quarter and an eighth of that peak, \oursq{} sent the prompts of eager masking in \LsqEngSameQuarter{} and all \LsqEngCalls{} of \LsqEngCalls{} calls and, by Eq.~\eqref{eq:engine} under the reported hits, took \LsqEngWorkLo--\LsqEngWorkHi\x{} the time of \ours, as simulated.

\subsection{Behaviour}
\label{sec:behaviour}

The replays above hold each session fixed. For cost this matters little: the cost ratios of Table~\ref{tab:main} differ by at most \ArmsMaxRelPct\% between the trajectories of the two extremes, which the released study ran live (Table~\ref{tab:released}). Whether a rule changes what agents solve needs live runs.

\paragraph{Live, with edits and tests.} We ran Qwen3-Coder-30B-A3B on \SweIssues{} Django and SymPy issues of SWE-bench Verified, \SweIssuesPerSession{} issues of one repository per session, with results dead $M{=}5$ calls after they arrive; every patch is graded by the issue's own tests (Appendix~\ref{app:swe-native}). All rules see identical prompts and share one trajectory until their sweep decisions first differ, each using its own cache salt (Appendix~\ref{app:liveswe}). The analysis was fixed before grading: \ours{} against eager masking over \SweRounds{} rounds and, only if that comparison meets the criterion, against sweeping only on overflow over \SweRoundsAll{} rounds, each with a margin of 5 points.

\ours{} minus eager masking was \SweHOne{} points of solve rate (95\% interval \SweHOneLo{} to \SweHOneHi), which excludes a loss of 5 points, and eager masking paid \SweEagerCostTwelve\x{} as much for input at 12.5\x{} and \SweEagerSolvedCost\x{} as much per solved issue. Against sweeping only on overflow the difference was \SweHTwo{} points (\SweHTwoLo{} to \SweHTwoHi), so a loss of 5 points could not be excluded. We found no mechanism for this shortfall (Appendix~\ref{app:liveswe}) and preregistered a confirmation with new seeds and all five rules, which did not reproduce it (\SweConfOvf{} points, \SweConfOvfLo{} to \SweConfOvfHi). Three further preregistered runs, with $M{=}10$ marking, with gpt-oss-20b from a second model family and with one issue per session, all exclude a loss of 5 points against both rules. Pooled over all \SweAllRunsWord{} runs, an analysis we did not plan, \ours{} minus sweeping only on overflow is \SweAllOvf{} points (\SweAllOvfLo{} to \SweAllOvfHi), minus eager masking \SweAllEager{} (\SweAllEagerLo{} to \SweAllEagerHi) and minus CADOC \SweAllCadoc{} (\SweAllCadocLo{} to \SweAllCadocHi), so a loss of more than 2 points is excluded against each.

\section{Related Work}

\paragraph{Prefix caching and agent serving.} Prefix caches~\citep{gim2024promptcachev2,zheng2024sglang,kwon2023vllm} are managed for agents: retention across tool calls~\citep{li2025continuum}, eviction~\citep{liu2026eviction}, prediction of the next agent~\citep{zhang2026cachescout}, reordering of shared context blocks~\citep{jiang2026contextpilot} and distributed pools~\citep{vllm2026mooncake}; production studies measure the workload~\citep{liu2026copilotv2,park2026ariesv2,vllm2026agentx}. This line assumes append-only contexts; \citet{liu2026copilotv2} name prefix-preserving compaction as an open problem.

\paragraph{Context editing.} Masking~\citep{lindenbauer2025complexity}, pruning~\citep{lodha2026lesscontext}, learned compression~\citep{kang2025acon} and editing~\citep{pan2026contextpilotrl}, demand paging~\citep{mason2026pichay}, compaction~\citep{li2026selfcompact}, structured eviction~\citep{semenov2026cwl} and memory systems~\citep{packer2023memgpt,chhikara2025mem0} decide \emph{what} to drop. Some edit less often to preserve the cache: TokenPilot every three turns~\citep{xu2026tokenpilot}, CliffCompaction when a budget is exhausted~\citep{nguyen2026cliff} and Anthropic's context editing once a minimum can be cleared~\citep{anthropic2026docs}; others prepare the edited cache in the background~\citep{pan2026smoothagent,chen2026slipstream} or edit only after the cache expires~\citep{yang2026recap}. Their timing is fixed and can be replaced by a sweeping rule.

\paragraph{Editing the cache itself.} Engines can drop KV entries without recomputing what is retained, or repair part of the retained suffix~\citep{fu2026akv,ma2026leyline,kariyappa2026sidequest,liu2026onlinekv,li2026intentkv,wang2026actkv,matam2026memdecay,li2026kveraser,yang2026patchkv}, which removes or lowers the price of a sweep but needs engine support and leaves states matching no prompt. Our model covers them as a lower price and applies unchanged to APIs and stock engines.

\paragraph{Cost models and cache-aware timing.} \citet{lumer2026dontbreak} measure API caching for agents without editing; \citet{song2026capcv2} prices query-aware prompt compression against the cache. The gate of \oursp{} is Self-GC's break-even test~\citep{hao2026selfgc} with a session-length prior; used alone it is up to \SelfGcWorstHiPct\% from the optimum (Appendix~\ref{app:tables}). An unpublished draft times whole-history summarization by ski rental~\citep{contextpilot2026}. We add the exact optimum on real sessions, failure modes and engine costs. The offline problem is dynamic lot sizing~\citep{wagner1958dynamic} with a cut-dependent setup cost, and online joint replenishment~\citep{buchbinder2013online} batches orders at fixed setup costs. \oursp{} resembles ski rental with predictions~\citep{purohit2018improving}, but unlike for one segment its robust variant is not consistent (Proposition~\ref{prop:robust}). Classical variants~\citep{meyerson2005parking,fleischer2001bahncard,karlin1994randomized} keep the price fixed; here it moves.

\section{Limitations}
\label{sec:limits}

Most results replay recorded trajectories, and live evidence on behaviour covers two open models on two Python repositories, not frontier models or other languages. Seven of the \NSets{} trace sets are coding agents, and four share one study's tasks. The price model assumes a cache that lasts the session and bills per token; idle gaps between user turns, where the cache is lost and a sweep is free, are outside our traces. The engine model is calibrated for one GPU and one stream. Under memory pressure, reloads add to the rent and sweeping sooner pays: CADOC is then cheaper on average in simulation, eager masking finishes first on the engine, and live on shared GPUs eager masking paid less by the engine's count (Appendices~\ref{app:engine}, \ref{app:liveswe}). \oursq{} was only replayed, and its running share $q$ adapts slowly to changing pressure. Marks are taken as given. We run CADOC's commit rule without its retrieval cards, capacity guards and eligibility rule. The worst-case bound covers full sweeps, the steady-state analysis uniform sessions, and \oursp{} has no worst-case guarantee (Proposition~\ref{prop:robust}).

\section{Conclusion}

Under prefix caching, the cost of a context edit depends on when it is made. Treating removal as rent-or-buy explains why masking looked cheap before caches were priced but looks costly now, and it yields the best schedule in hindsight as a yardstick. Measured against it, every fixed schedule performs well only at some prices, while a break-even rule that prices everything a sweep retains stays within a few percent of the optimum at every ratio, with a worst-case guarantee and only a second-order loss in steady state. In practice, at a 10\x{} cache discount or more, do not edit at every step, and leave sessions of a few dozen calls unedited. Otherwise let the rent already paid decide when to edit, add a session-length prior if large results die early, count evicted tokens as rent when the cache is shared, and check solve rates live. Two questions remain open: a guarantee for rules that choose where to cut, and their behaviour in live settings when many sessions share one cache.\label{endofmain}

\section*{AI Use Statement}
This study made partial use of generative artificial intelligence tools. Under the guidance of the authors, Claude (Anthropic) and Codex (OpenAI) were used for literature research, manuscript polishing, and writing.

The authors reviewed the AI-assisted outputs and bear final responsibility for the entire content of the paper and its main innovative contributions. The large language models studied in the live experiments (Qwen3-8B and Qwen3-Coder-30B-A3B) are part of the research methodology, and the relevant descriptions are provided together with the corresponding experiments.

\section*{Impact Statement}
This paper studies when an LLM agent should remove dead content from its context when the serving system caches prompt prefixes. The results lower the cost and latency of running agents, which reduces the compute and energy spent per task; in our live runs its solve rate stayed within the preregistered 5-point margin of editing only on overflow, though a smaller loss is not excluded. Cheaper agents are cheaper for every use, including harmful ones; we see no consequence specific to this work beyond those of making LLM inference more efficient. All traces we use are public releases of agent runs, and we collected no data from people.

\bibliography{refs}

\begin{thebibliography}{55}
\providecommand{\natexlab}[1]{#1}
\providecommand{\url}[1]{\texttt{#1}}
\expandafter\ifx\csname urlstyle\endcsname\relax
  \providecommand{\doi}[1]{doi: #1}\else
  \providecommand{\doi}{doi: \begingroup \urlstyle{rm}\Url}\fi

\bibitem[{Anthropic}(2026)]{anthropic2026docs}
{Anthropic}.
\newblock Prompt caching, context editing, and compaction.
\newblock Claude API documentation,
  \url{https://platform.claude.com/docs/en/build-with-claude/prompt-caching},
  2026.

\bibitem[{anuhtole}(2026)]{contextpilot2026}
{anuhtole}.
\newblock {ContextPilot}: Compaction timing for coding agents as an {EOQ}
  problem under prompt-cache pricing.
\newblock GitHub repository (unpublished draft),
  \url{https://github.com/anuhtole/contextpilot}, 2026.

\bibitem[Bienkowski et~al.(2020)Bienkowski, B{\"o}hm, Byrka, Chrobak, D{\"u}rr,
  Folwarczn{\'y}, Je{\.z}, Sgall, Thang, and Vesel{\'y}]{bienkowski2020mlap}
Bienkowski, M., B{\"o}hm, M., Byrka, J., Chrobak, M., D{\"u}rr, C.,
  Folwarczn{\'y}, L., Je{\.z}, {\L}., Sgall, J., Thang, N.~K., and Vesel{\'y},
  P.
\newblock Online algorithms for multilevel aggregation.
\newblock \emph{Operations Research}, 68\penalty0 (1):\penalty0 214--232, 2020.

\bibitem[Buchbinder et~al.(2013)Buchbinder, Kimbrel, Levi, Makarychev, and
  Sviridenko]{buchbinder2013online}
Buchbinder, N., Kimbrel, T., Levi, R., Makarychev, K., and Sviridenko, M.
\newblock Online make-to-order joint replenishment model: Primal-dual
  competitive algorithms.
\newblock \emph{Operations Research}, 61\penalty0 (4):\penalty0 1014--1029,
  2013.

\bibitem[Chen(2026)]{bcp2026trajectories}
Chen, T.
\newblock {BrowseComp-Plus} agent trajectories.
\newblock Hugging Face dataset \path{timchen0618/browsecomp-plus-trajectories},
  2026.

\bibitem[Chen et~al.(2026)Chen, Pan, Dai, and Netravali]{chen2026slipstream}
Chen, Z., Pan, R., Dai, Y., and Netravali, R.
\newblock Slipstream: Trajectory-grounded compaction validation for
  long-horizon agents.
\newblock \emph{arXiv preprint arXiv:2605.08580}, 2026.

\bibitem[Chhikara et~al.(2025)Chhikara, Khant, Aryan, Singh, and
  Yadav]{chhikara2025mem0}
Chhikara, P., Khant, D., Aryan, S., Singh, T., and Yadav, D.
\newblock Mem0: Building production-ready {AI} agents with scalable long-term
  memory.
\newblock \emph{arXiv preprint arXiv:2504.19413}, 2025.

\bibitem[{Cline}(2025)]{cline2025context}
{Cline}.
\newblock Inside {Cline}'s framework for optimizing context, maintaining
  narrative integrity, and enabling smarter {AI}.
\newblock Cline blog,
  \url{https://cline.bot/blog/inside-clines-framework-for-optimizing-context-maintaining-narrative-integrity-and-enabling-smarter-ai},
  2025.

\bibitem[Dooly et~al.(2001)Dooly, Goldman, and Scott]{dooly2001tcpjacm}
Dooly, D.~R., Goldman, S.~A., and Scott, S.~D.
\newblock On-line analysis of the {TCP} acknowledgment delay problem.
\newblock \emph{Journal of the ACM}, 48\penalty0 (2):\penalty0 243--273, 2001.

\bibitem[Fleischer(2001)]{fleischer2001bahncard}
Fleischer, R.
\newblock On the {B}ahncard problem.
\newblock \emph{Theoretical Computer Science}, 268\penalty0 (1), 2001.

\bibitem[Fu et~al.(2026)Fu, Wang, Min, Ren, Li, Liu, Mu, Zhang, and
  Wang]{fu2026akv}
Fu, T., Wang, R., Min, Z., Ren, Z., Li, Z., Liu, T., Mu, S., Zhang, H., and
  Wang, Y.
\newblock Cache engineering for agents.
\newblock \emph{arXiv preprint arXiv:2610.28577}, 2026.

\bibitem[Gim et~al.(2024)Gim, Chen, Lee, Sarda, Khandelwal, and
  Zhong]{gim2024promptcachev2}
Gim, I., Chen, G., Lee, S.-s., Sarda, N., Khandelwal, A., and Zhong, L.
\newblock Prompt cache: Modular attention reuse for low-latency inference.
\newblock In \emph{Proceedings of Machine Learning and Systems}, volume~6,
  2024.

\bibitem[Hao et~al.(2026)Hao, Meng, Yin, Zhu, and Cao]{hao2026selfgc}
Hao, X., Meng, H., Yin, X., Zhu, J., and Cao, C.
\newblock {Self-GC}: Self-governing context for long-horizon {LLM} agents.
\newblock \emph{arXiv preprint arXiv:2607.00692}, 2026.

\bibitem[Harris(1913)]{harris1913many}
Harris, F.~W.
\newblock How many parts to make at once.
\newblock \emph{Factory, The Magazine of Management}, 10\penalty0 (2):\penalty0
  135--136, 1913.

\bibitem[Ji(2025)]{manus2025context}
Ji, Y.
\newblock Context engineering for {AI} agents: Lessons from building {Manus}.
\newblock Manus blog,
  \url{https://manus.im/blog/Context-Engineering-for-AI-Agents-Lessons-from-Building-Manus},
  2025.

\bibitem[Jiang et~al.(2026)Jiang, Huang, Cheng, Deng, Sun, and
  Mai]{jiang2026contextpilot}
Jiang, Y., Huang, Y., Cheng, L., Deng, C., Sun, X., and Mai, L.
\newblock {ContextPilot}: Fast long-context inference via context reuse.
\newblock In \emph{Proceedings of the 9th MLSys Conference}, 2026.

\bibitem[Kang et~al.(2025)Kang, Chen, Han, Inan, Wutschitz, Chen, Sim, and
  Rajmohan]{kang2025acon}
Kang, M., Chen, W.-N., Han, D., Inan, H.~A., Wutschitz, L., Chen, Y., Sim, R.,
  and Rajmohan, S.
\newblock {ACON}: Optimizing context compression for long-horizon {LLM} agents.
\newblock \emph{arXiv preprint arXiv:2510.00615}, 2025.

\bibitem[Kariyappa \& Suh(2026)Kariyappa and Suh]{kariyappa2026sidequest}
Kariyappa, S. and Suh, G.~E.
\newblock {SideQuest}: Model-driven {KV} cache management for long-horizon
  agentic reasoning.
\newblock \emph{arXiv preprint arXiv:2602.22603}, 2026.

\bibitem[Karlin et~al.(1988)Karlin, Manasse, Rudolph, and
  Sleator]{karlin1988competitive}
Karlin, A.~R., Manasse, M.~S., Rudolph, L., and Sleator, D.~D.
\newblock Competitive snoopy caching.
\newblock \emph{Algorithmica}, 3:\penalty0 79--119, 1988.

\bibitem[Karlin et~al.(1994)Karlin, Manasse, McGeoch, and
  Owicki]{karlin1994randomized}
Karlin, A.~R., Manasse, M.~S., McGeoch, L.~A., and Owicki, S.
\newblock Competitive randomized algorithms for nonuniform problems.
\newblock \emph{Algorithmica}, 11\penalty0 (6):\penalty0 542--571, 1994.

\bibitem[Kwon et~al.(2023)Kwon, Li, Zhuang, Sheng, Zheng, Yu, Gonzalez, Zhang,
  and Stoica]{kwon2023vllm}
Kwon, W., Li, Z., Zhuang, S., Sheng, Y., Zheng, L., Yu, C.~H., Gonzalez, J.~E.,
  Zhang, H., and Stoica, I.
\newblock Efficient memory management for large language model serving with
  {PagedAttention}.
\newblock In \emph{Proceedings of the 29th Symposium on Operating Systems
  Principles}, pp.\  611--626, 2023.

\bibitem[Li et~al.(2025)Li, He, Mang, Zhang, Mao, Chen, Zhou, Zhang, Cheung,
  Gonzalez, and Stoica]{li2025continuum}
Li, H., He, R., Mang, Q., Zhang, Q., Mao, H., Chen, X., Zhou, H., Zhang, H.,
  Cheung, A., Gonzalez, J., and Stoica, I.
\newblock Continuum: Efficient and robust multi-turn {LLM} agent scheduling
  with {KV} cache time-to-live.
\newblock \emph{arXiv preprint arXiv:2511.02230}, 2025.

\bibitem[Li et~al.(2026{\natexlab{a}})Li, Lou, and Li]{li2026intentkv}
Li, J., Lou, J., and Li, J.
\newblock {IntentKV}: Cross-turn intent-aware {KV} cache pruning for agent
  inference.
\newblock \emph{arXiv preprint arXiv:2606.09916}, 2026{\natexlab{a}}.

\bibitem[Li et~al.(2026{\natexlab{b}})Li, Liu, Fu, Wang, Xia, Li, Yan, and
  Li]{li2026kveraser}
Li, M., Liu, S., Fu, D., Wang, H., Xia, Y., Li, H., Yan, H., and Li, P.
\newblock {KVEraser}: Learning to steer {KV} cache for efficient localized
  context erasing.
\newblock \emph{arXiv preprint arXiv:2606.17034}, 2026{\natexlab{b}}.

\bibitem[Li et~al.(2026{\natexlab{c}})Li, Zhang, Jurayj, Wang, Jin, Farajtabar,
  Nalisnick, and Khashabi]{li2026selfcompact}
Li, T., Zhang, J., Jurayj, W., Wang, X., Jin, C., Farajtabar, M., Nalisnick,
  E., and Khashabi, D.
\newblock Self-compacting language model agents.
\newblock \emph{arXiv preprint arXiv:2606.23525}, 2026{\natexlab{c}}.

\bibitem[Lindenbauer et~al.(2025)Lindenbauer, Slinko, Felder, Bogomolov, and
  Zharov]{lindenbauer2025complexity}
Lindenbauer, T., Slinko, I., Felder, L., Bogomolov, E., and Zharov, Y.
\newblock The complexity trap: Simple observation masking is as efficient as
  {LLM} summarization for agent context management.
\newblock \emph{arXiv preprint arXiv:2508.21433}, 2025.

\bibitem[Liu et~al.(2026{\natexlab{a}})Liu, Qiu, Goiri, Fonseca, Bianchini, and
  Choukse]{liu2026copilotv2}
Liu, B., Qiu, H., Goiri, {\'I}., Fonseca, R., Bianchini, R., and Choukse, E.
\newblock Agentic coding in the wild: Characterizing {GitHub Copilot} traces at
  production scale.
\newblock \emph{arXiv preprint arXiv:2608.00101}, 2026{\natexlab{a}}.

\bibitem[Liu et~al.(2026{\natexlab{b}})Liu, Ji, An, Jain, Polatkan, Zhu, and
  Chang]{liu2026onlinekv}
Liu, Y., Ji, J., An, L., Jain, R., Polatkan, G., Zhu, S., and Chang, S.
\newblock Practical online {KV} cache compaction for {LLM} agents: An empirical
  study.
\newblock \emph{arXiv preprint arXiv:2608.00902}, 2026{\natexlab{b}}.

\bibitem[Liu et~al.(2026{\natexlab{c}})Liu, Yu, and Yang]{liu2026eviction}
Liu, Y., Yu, M., and Yang, J.
\newblock When fancy eviction fails: Rethinking cache replacement for {LLM}
  prefix reuse.
\newblock \emph{arXiv preprint arXiv:2609.28870}, 2026{\natexlab{c}}.

\bibitem[Lodha et~al.(2026)Lodha, Pahlavikhah~Varnosfaderani, Chakraborty, and
  Mithal]{lodha2026lesscontext}
Lodha, A., Pahlavikhah~Varnosfaderani, M., Chakraborty, A., and Mithal, A.
\newblock Less context, better agents: Efficient context engineering for
  long-horizon tool-using {LLM} agents.
\newblock \emph{arXiv preprint arXiv:2606.10209}, 2026.

\bibitem[Lumer et~al.(2026)Lumer, Nizar, Jangiti, Frank, Gulati, Phadate, and
  Subbiah]{lumer2026dontbreak}
Lumer, E., Nizar, F., Jangiti, A., Frank, K., Gulati, A., Phadate, M., and
  Subbiah, V.~K.
\newblock Don't break the cache: An evaluation of prompt caching for
  long-horizon agentic tasks.
\newblock \emph{arXiv preprint arXiv:2601.06007}, 2026.

\bibitem[Ma et~al.(2026)Ma, Eitzinger, and Koestler]{ma2026leyline}
Ma, B., Eitzinger, J., and Koestler, H.
\newblock Leyline: {KV} cache directives for agentic inference.
\newblock \emph{arXiv preprint arXiv:2606.01065}, 2026.

\bibitem[Mason(2026)]{mason2026pichay}
Mason, T.
\newblock The missing memory hierarchy: Demand paging for {LLM} context
  windows.
\newblock \emph{arXiv preprint arXiv:2603.09023}, 2026.

\bibitem[Matam \& Kim(2026)Matam and Kim]{matam2026memdecay}
Matam, V. and Kim, K.
\newblock {MemDecay}: Region-aware {KV} cache eviction for efficient {LLM}
  agent inference.
\newblock \emph{arXiv preprint arXiv:2607.10582}, 2026.

\bibitem[Meyerson(2005)]{meyerson2005parking}
Meyerson, A.
\newblock The parking permit problem.
\newblock In \emph{Proceedings of the 46th Annual IEEE Symposium on Foundations
  of Computer Science (FOCS)}, 2005.

\bibitem[{Nebius}(2025)]{nebius2024trajectories}
{Nebius}.
\newblock {SWE-agent} trajectories and {SWE-rebench} {OpenHands} trajectories.
\newblock Hugging Face datasets \path{nebius/SWE-agent-trajectories} and
  \path{nebius/SWE-rebench-openhands-trajectories}, 2025.

\bibitem[Nguyen et~al.(2026)Nguyen, Cho, Chen, and Dettmers]{nguyen2026cliff}
Nguyen, T., Cho, E., Chen, B., and Dettmers, T.
\newblock {CliffCompaction}: Cost-efficient compaction for long-horizon coding
  agents.
\newblock \emph{arXiv preprint arXiv:2609.26779}, 2026.

\bibitem[Packer et~al.(2023)Packer, Wooders, Lin, Fang, Patil, Stoica, and
  Gonzalez]{packer2023memgpt}
Packer, C., Wooders, S., Lin, K., Fang, V., Patil, S.~G., Stoica, I., and
  Gonzalez, J.~E.
\newblock {MemGPT}: Towards {LLMs} as operating systems.
\newblock \emph{arXiv preprint arXiv:2310.08560}, 2023.

\bibitem[Pan et~al.(2026{\natexlab{a}})Pan, Pei, Lu, Lin, Zhao, Yin, and
  Sun]{pan2026contextpilotrl}
Pan, Z., Pei, Q., Lu, J., Lin, H., Zhao, H.~V., Yin, D., and Sun, X.
\newblock {ContextPilot}: Teaching agents for proactive context management via
  fine-grained {RL}.
\newblock \emph{arXiv preprint arXiv:2608.28476}, 2026{\natexlab{a}}.

\bibitem[Pan et~al.(2026{\natexlab{b}})Pan, Wang, Hu, Chen, Guan, Zhou,
  Swanson, and Ding]{pan2026smoothagent}
Pan, Z., Wang, Q., Hu, Z., Chen, C., Guan, Y., Zhou, Y., Swanson, S., and Ding,
  Y.
\newblock {SmoothAgent}: Efficient long-horizon {LLM}-based agent serving with
  lookahead context engineering.
\newblock \emph{arXiv preprint arXiv:2607.00151}, 2026{\natexlab{b}}.

\bibitem[Park et~al.(2026)Park, Kondrashov, Zhou, Liu, Liu, Lu, Mancini,
  Choukse, Javaid, Sviridov, Peng, Zhao, Avdeeva, Gusev, Kogias, Mai, and
  Ustiugov]{park2026ariesv2}
Park, J., Kondrashov, L., Zhou, B., Liu, H., Liu, Z., Lu, C., Mancini, R.,
  Choukse, E., Javaid, H., Sviridov, G., Peng, T., Zhao, C., Avdeeva, A.,
  Gusev, A., Kogias, M., Mai, L., and Ustiugov, D.
\newblock Rethinking {AI} cloud infrastructure for agentic serving systems with
  the {Aries} experimentation framework.
\newblock \emph{arXiv preprint arXiv:2607.29069}, 2026.

\bibitem[Purohit et~al.(2018)Purohit, Svitkina, and
  Kumar]{purohit2018improving}
Purohit, M., Svitkina, Z., and Kumar, R.
\newblock Improving online algorithms via {ML} predictions.
\newblock In \emph{Advances in Neural Information Processing Systems},
  volume~31, 2018.

\bibitem[Qiao et~al.(2026)Qiao, Le, Shen, Li, and Wang]{vllm2026mooncake}
Qiao, Y., Le, T.~D., Shen, A., Li, Z., and Wang, B.
\newblock Serving agentic workloads at scale with {vLLM} x {Mooncake}.
\newblock vLLM blog, \url{https://vllm.ai/blog/2026-05-06-mooncake-store},
  2026.

\bibitem[Semenov \& Dorofeev(2026)Semenov and Dorofeev]{semenov2026cwl}
Semenov, A. and Dorofeev, S.
\newblock Beyond compaction: Structured context eviction for long-horizon
  agents.
\newblock \emph{arXiv preprint arXiv:2606.11213}, 2026.

\bibitem[Shen(2026)]{gaia2026traces}
Shen, S.
\newblock {GAIA} agent traces recorded through an instrumented proxy.
\newblock Hugging Face dataset \path{sammshen/gaia-sonnet-traces}, 2026.

\bibitem[Song(2026)]{song2026capcv2}
Song, Y.
\newblock Cache-aware prompt compression: A two-tier cost model for {LLM} {API}
  caching.
\newblock \emph{arXiv preprint arXiv:2607.15516}, 2026.

\bibitem[{vLLM Team and Inferact}(2026)]{vllm2026agentx}
{vLLM Team and Inferact}.
\newblock {vLLM} x {AgentX}: Optimizing for real-world agentic serving.
\newblock vLLM blog, \url{https://vllm.ai/blog/2026-09-08-vllm-agentx}, 2026.

\bibitem[Wagner \& Whitin(1958)Wagner and Whitin]{wagner1958dynamic}
Wagner, H.~M. and Whitin, T.~M.
\newblock Dynamic version of the economic lot size model.
\newblock \emph{Management Science}, 5\penalty0 (1):\penalty0 89--96, 1958.

\bibitem[Wang et~al.(2026)Wang, Tang, Gong, Wang, Lou, Wang, and
  Zhou]{wang2026actkv}
Wang, Z., Tang, C., Gong, L., Wang, C., Lou, W., Wang, T., and Zhou, X.
\newblock {ActKV}: Efficient {LLM} agents through action-guided {KV} cache
  management.
\newblock \emph{arXiv preprint arXiv:2609.31395}, 2026.

\bibitem[Xu et~al.(2026)Xu, Xue, Chen, Fu, Wu, Huang, Jiang, Fang, Deng, Chen,
  Yao, Wang, Shang, Yu, and Zhang]{xu2026tokenpilot}
Xu, B., Xue, Z., Chen, D., Fu, C., Wu, C., Huang, C., Jiang, C., Fang, J.,
  Deng, X., Chen, Y., Yao, Y., Wang, X., Shang, J., Yu, G., and Zhang, N.
\newblock {TokenPilot}: Cache-efficient context management for {LLM} agents.
\newblock \emph{arXiv preprint arXiv:2606.17016}, 2026.

\bibitem[Yang et~al.(2026{\natexlab{a}})Yang, Guo, He, Chen, Hu, and
  Li]{yang2026patchkv}
Yang, G., Guo, R., He, S., Chen, S., Hu, Y., and Li, K.
\newblock {PatchKV}: Efficient {KV} cache recovery for dynamically edited {LLM}
  contexts.
\newblock \emph{arXiv preprint arXiv:2609.26219}, 2026{\natexlab{a}}.

\bibitem[Yang et~al.(2026{\natexlab{b}})Yang, Lai, Wang, Tan, Zhou, Wan,
  Harari, Gabrilovich, and Chang]{yang2026recap}
Yang, J., Lai, K.-H., Wang, X., Tan, Z., Zhou, P., Wan, M., Harari, Y.,
  Gabrilovich, E., and Chang, S.
\newblock Persistent context graphs for efficient memory compaction in {LLM}
  agents.
\newblock \emph{arXiv preprint arXiv:2609.40118}, 2026{\natexlab{b}}.

\bibitem[Yao et~al.(2026)Yao, Zhou, and Xu]{yao2026cadoc}
Yao, J., Zhou, Z., and Xu, Z.-Q.~J.
\newblock {CADOC}: Cache-aware dynamic object context for long-horizon agents.
\newblock \emph{arXiv preprint arXiv:2609.37012}, 2026.

\bibitem[Zhang et~al.(2026)Zhang, Kim, Feng, Du, Liu, Zhong, Ching, Jiang, and
  Hu]{zhang2026cachescout}
Zhang, R., Kim, C., Feng, S., Du, K., Liu, Y., Zhong, Y., Ching, C.-W., Jiang,
  J., and Hu, L.
\newblock Learning agent execution for {KV}-cache management in agentic
  serving.
\newblock \emph{arXiv preprint arXiv:2608.14624}, 2026.

\bibitem[Zheng et~al.(2024)Zheng, Yin, Xie, Sun, Huang, Yu, Cao, Kozyrakis,
  Stoica, Gonzalez, Barrett, and Sheng]{zheng2024sglang}
Zheng, L., Yin, L., Xie, Z., Sun, C., Huang, J., Yu, C.~H., Cao, S., Kozyrakis,
  C., Stoica, I., Gonzalez, J.~E., Barrett, C., and Sheng, Y.
\newblock {SGLang}: Efficient execution of structured language model programs.
\newblock In \emph{Advances in Neural Information Processing Systems},
  volume~37, 2024.

\end{thebibliography}
\bibliographystyle{icml2027}

\newpage
\appendix
\onecolumn
\raggedbottom

\section{Theoretical Analysis}
\label{app:theory}\label{app:proofs}

This appendix states and proves the results of Sections~\ref{sec:model} and~\ref{sec:engine}: the cost decomposition and its variants for engine time and eviction (\ref{app:decomp}), the offline optimum (\ref{app:offline}), the worst case (\ref{app:worst}), the steady state (\ref{app:steady}) and the use of predictions (\ref{app:predict}). Table~\ref{tab:results} lists the results with the numerical checks run against each; a check that finds a counterexample would have been reported, and none did.

\begin{table}[H]
\caption{The results of the analysis and the numerical checks run against them, on random and adversarial instances unless stated otherwise.}
\label{tab:results}
\centering\small
\setlength{\tabcolsep}{4pt}
\begin{tabular}{@{}lll@{}}
\toprule
Result & Statement & Numerical check \\
\midrule
Lemma~\ref{lem:decomp} & rent and price & replay on the engine (Section~\ref{sec:engine}) \\
Lemma~\ref{lem:engine} & the same for engine time & token-level replay, \EngLemmaN{} sessions \\
Corollary~\ref{cor:evict} & eviction share $q$ & token-level replay, \EvictN{} sessions \\
Theorem~\ref{thm:dp} & offline optimum & exhaustive search, 259 instances \\
Lemma~\ref{lem:deaths} & sweeps at deaths & exhaustive search, \DeathN{} instances \\
Theorem~\ref{thm:comp} & worst case, $2(1+\eta)$ & \BoundAttackN{} and \BoundRecheckN{} instances \\
Proposition~\ref{prop:inflation} & inflation lower bound & closed form \\
Corollary~\ref{cor:apriori} & $\eta$ in advance & 1{,}000 synthetic sessions \\
Proposition~\ref{prop:cadoc} & tail price, no guarantee & explicit session \\
Proposition~\ref{prop:uniform} & uniform session & 9 trace sets (Table~\ref{tab:theory}) \\
Theorem~\ref{thm:steady} & steady state & \SteadyCells{} closed forms, \SteadySimN{} simulations \\
Propositions~\ref{prop:robust},~\ref{prop:death} & predictions & random and adversarial \\
\bottomrule
\end{tabular}
\end{table}

\subsection{Cost Decomposition}
\label{app:decomp}

\paragraph{Proof of Lemma~\ref{lem:decomp}.}
Consider call $t$. If no sweep happens, the previous prompt is a prefix of the new one. The cached part consists of every segment with $a_i<t$ in its current state: $I_t$ tokens if all dead segments were stubs, plus $g_i$ for every dead segment still stored in full, that is $I_t+G_t$; the uncached part is $n_t$. The call costs $r(I_t+G_t)+w\,n_t$. If a sweep $(t,c)$ happens, the tokens in front of segment $c$ are unchanged since the previous call, and the token sequence differs from the previous prompt at the first token of segment $c$, because $c$ is rewritten and its stub differs from its content. The longest common prefix is therefore exactly what lies in front of $c$: the tokens counted in $I_t-A_t(c)$ plus the garbage in front of $c$. All garbage behind $c$ is removed by the sweep, so the garbage in front of $c$ equals $G_t$. Everything from $c$ on, $A_t(c)+n_t$ tokens, is uncached. The call costs $r(I_t-A_t(c)+G_t)+w(A_t(c)+n_t)=r(I_t+G_t)+w\,n_t+(w-r)A_t(c)$. Summing over calls gives the claim. \qed

\paragraph{Proof of Lemma~\ref{lem:engine}.}
Consider call $t$ and write $I=I_t$, $n=n_t$, $o=o_t$ and $G=G_t$. Let $B=\lambda I+\alpha n+\alpha_2n(I+n/2)+(\beta+\gamma(I+n))o$, the time of the call if no dead segment were stored in full and no sweep made; it does not depend on the schedule. Without a sweep the cached prefix is the old context with its unswept garbage, $I+G$ tokens, and $u=n$; Eq.~\eqref{eq:engine} gives $\tau=B+G(\lambda+\alpha_2n+\gamma o)=B+\bar r_tG$. With a sweep $(t,c)$, as in the proof of Lemma~\ref{lem:decomp}, the cached prefix is the retained context in front of the cut and the garbage there, $P+G$ tokens with $A=A_t(c)$ and $P=I-A$, and $u=A+n$; the prompt again has $I+G+n$ tokens. Then
\[
\tau-B=\lambda(G-A)+\alpha A+\alpha_2\Bigl[(A+n)\bigl(P+G+\tfrac{A+n}{2}\bigr)-n\bigl(P+A+\tfrac n2\bigr)\Bigr]+\gamma Go,
\]
and the bracket equals $A(P+A/2)+G(A+n)$. Hence $\tau=B+\bar r_tG+(\alpha-\lambda)A+\alpha_2A(P+A/2)=B+\bar r_tG+\bar K_t(c)$ with $u_t=A+n$, and summing over calls proves the lemma. \qed

\paragraph{Proof of Corollary~\ref{cor:evict}.}
A call with $c$ tokens that it would read from the cache and $u$ others costs $r(1-q)c+w(u+qc)=r_qc+wu$. Every call of every schedule is therefore priced as under the sheet $(r_q,w)$, and Lemma~\ref{lem:decomp} for that sheet gives a rent of $r_q$ per dead token and call and a price of $w-r_q=(w-r)(1-q)$ per retained token. \ours{} at the ratio $w/r_q$ is \ours{} on that sheet, so Theorem~\ref{thm:comp} applies. As $q\to1$ the price vanishes, and sweeping at every death is optimal (Section~\ref{sec:model}). \qed

\subsection{The Offline Optimum}
\label{app:offline}

\paragraph{Proof of Theorem~\ref{thm:dp}.}
Let $x_1<\dots<x_G$ be the segments with $d_i\le T$, with death times $\delta_j$ and reclaimable sizes $\gamma_j$. By Lemma~\ref{lem:decomp} a schedule is described by the cut $c_t\in\{x_1,\dots,x_G,\varnothing\}$ chosen at each call; item $j$ pays rent $r\gamma_j$ at every call from $\delta_j$ until the first call $t\ge\delta_j$ with $c_t\le x_j$, and a sweep $(t,x_j)$ costs $K_t(j)=(w-r)A_t(x_j)$, a quantity that does not depend on other sweeps. We set $K_t(j)=\infty$ for $t<\delta_j$; a sweep whose cut is already swept is dominated by the sweep that cuts at the next unswept dead segment, which has the same effect and a lower price, so restricting cuts to dead segments and charging $K_t(j)$ loses nothing.
For $-1\le t_0<t_1\le T$ (with call indices $0,\dots,T-1$) let $\mathrm{C}_j(t_0,t_1)$ be the least rent plus price incurred at calls strictly between $t_0$ and $t_1$ by items $j,\dots,G$, when sweeps with cut at most $x_j$ occur at $t_0$ and at $t_1$ and all sweeps in between have cuts at least $x_j$. Let $W_j(t_0,t_1)=r\gamma_j(t_1-\delta_j)$ if $t_0<\delta_j\le t_1$ and $0$ otherwise be the rent of item $j$ when its next covering sweep after $t_0$ is at $t_1$. Either no sweep in the window cuts exactly at $x_j$, and then item $j$ waits until $t_1$ and the other items form the subproblem $\mathrm{C}_{j+1}(t_0,t_1)$; or there is a first such sweep at $t'$, before which all cuts are at least $x_{j+1}$ and after which the window $(t',t_1)$ is again of the same form. Hence
\[
\mathrm{C}_j(t_0,t_1)=\min\Bigl\{W_j(t_0,t_1)+\mathrm{C}_{j+1}(t_0,t_1),\ \min_{t_0<t'<t_1}\bigl[\mathrm{C}_{j+1}(t_0,t')+W_j(t_0,t')+K_{t'}(j)+\mathrm{C}_j(t',t_1)\bigr]\Bigr\},
\]
with $\mathrm{C}_{G+1}\equiv0$. The value until the end of the session after a covering sweep at $t_0$, $\mathrm{O}_j(t_0)$, satisfies the same recurrence with $W_j(t_0,T)$ in the first branch and $\mathrm{O}_j(t')$ in place of $\mathrm{C}_j(t',t_1)$; the optimum is $\mathrm{O}_1(-1)$. There are $O(GT^2)$ states with $O(T)$ transitions each. We verified the implementation against exhaustive search on 259 random instances and by replaying every optimal plan in the simulator. \qed

\begin{lemma}[Sweeps at deaths]\label{lem:deaths}
Some optimal schedule sweeps only at calls at which at least one segment dies.
\end{lemma}
\begin{proof}
Let a schedule sweep $(t,c)$ at a call $t$ at which no segment dies, with $c$ a dead segment as in the proof of Theorem~\ref{thm:dp}. Every segment dead at $t$ was dead at $t-1$, so the sweep $(t-1,c)$ removes the same segments one call earlier and saves their rent at call $t-1$. Its price is no higher: from call $t-1$ to $t$ the retained suffix behind $c$ only gains the segments appended at call $t-1$, since none dies at $t$, so $A_{t-1}(c)\le A_t(c)$. If the schedule already sweeps $(t-1,c')$, the single sweep $(t-1,\min(c,c'))$ replaces both, at a price $(w-r)\max(A_{t-1}(c),A_{t-1}(c'))$ no higher than theirs together. The price of a later sweep depends only on its call and cut, and no segment is removed later than before, so the cost does not increase. A sweep removes only segments that died at or before its call, so repeating the step moves every sweep to a call with a death. \qed
\end{proof}

The dynamic program of Theorem~\ref{thm:dp} may therefore consider sweeps only at the calls with deaths.

\subsection{Worst Case}
\label{app:worst}

\paragraph{Proof of Theorem~\ref{thm:comp}.}
\emph{Lower bound.} Take one dead segment with reclaimable size $g$ behind which a suffix of $A$ tokens is retained, and let later calls append a negligible number of tokens, so that the price $K=(w-r)A$ stays constant. This is ski rental with rent $rg$ per call and purchase price $K$; an adversary that ends the session right after the rule sweeps forces a ratio arbitrarily close to $2$ as $rg/K\to0$~\citep{karlin1988competitive}.

\emph{Upper bound.} Before call $u$ let $U_u$ be the garbage the rule holds (the segments that died after its last sweep), $\rho_u=r\sum_{i\in U_u}g_i$ the rent it would pay at call $u$, $K_u$ the price of sweeping $U_u$ at call $u$, and $R_u$ the rent it has paid since its last sweep. The rule sweeps at $u$ iff $U_u\neq\varnothing$ and $R_u+\rho_u\ge K_u$. We assume prices are positive (a sweep retains at least one token). Let the rule sweep at $\tau_1<\tau_2<\dots$; cycle $k$ consists of the calls in $(\tau_{k-1},\tau_k]$, and the calls after the last sweep form the final cycle. Within a cycle let $K^{\max}$ and $K^{\min}$ be the highest and lowest price over its calls with $U_u\neq\varnothing$.

\emph{Cost of the rule.} In a cycle that ends with a sweep at $\tau$, let $u^-$ be the last earlier call of the cycle with garbage. The rule did not sweep at $u^-$, so $R_{u^-}+\rho_{u^-}<K_{u^-}$, and the left-hand side is exactly the rent paid in the cycle, $R_\tau$ (if there is no such $u^-$, $R_\tau=0$). The cycle therefore costs $R_\tau+K_\tau<K_{u^-}+K_\tau\le2K^{\max}$. In the final cycle the rule never sweeps, so after its last call the rent paid is again below the price at that call, at most $K^{\max}$.

\emph{Cost of the optimum.} Fix a full-sweep schedule OPT and a cycle. Suppose first that OPT, at some call of the cycle, sweeps garbage that died in this cycle, and let $u$ be the first such call. Before $u$ OPT has removed none of the cycle's garbage, so its unswept garbage at $u$ contains $U_u$; a full sweep cuts at the earliest unswept dead segment, so OPT's cut is at or before the rule's, and since $A_u(c)$ is non-increasing in $c$, OPT pays at least $K_u\ge K^{\min}$. Otherwise OPT holds all of the cycle's garbage at every call of the cycle. If the cycle ends with a sweep at $\tau$, OPT's rent on this garbage, including call $\tau$, is at least $R_\tau+\rho_\tau\ge K_\tau\ge K^{\min}$ by the sweep condition. In the final cycle it is at least the rent the rule paid. These charges concern sweeps made at calls of the cycle and rent paid at calls of the cycle on garbage that died in it, so they are disjoint across cycles.

\emph{Ratio.} A cycle with a sweep costs the rule less than $2K^{\max}$ and OPT at least $K^{\min}$. The final cycle costs the rule $R<K^{\max}$ and OPT at least $\min(R,K^{\min})$. In both cases the ratio is below $2K^{\max}/K^{\min}\le2(1+\eta)$; summing over cycles proves the bound. We attacked the statement numerically with \BoundAttackN{} random and adversarial instances (heavy-tailed sizes, six price pairs): no violation, and the largest attained fraction of the bound is \BoundTightPct\%. An independently written check on \BoundRecheckN{} further instances, with the optimum of small instances found by exhaustive search, found none either. \qed

\paragraph{How tight the bound is.} The bound is tight in the worst case: the numerical attack above attains \BoundTightPct\% of it, and the same instances produce \BoundAttackOld{} violations for our first rule, which did not count the rent that is due (Appendix~\ref{app:failed}). It is loose on real sessions: over \BoundSessions{} session--price pairs the certified factor has a median of \BoundFactorMedLo--\BoundFactorMedHi{} across trace sets, because the highest price in a cycle is typically \BoundInflLo--\BoundInflHi{} times the lowest, while the ratio actually attained on rent plus price has a median of \BoundRatioMedLo--\BoundRatioMedHi{} and never exceeds \BoundRatioMax{}; in total cost this is the few percent reported in Section~\ref{sec:exp}.

\begin{proposition}[Ski rental with inflation]\label{prop:inflation}
In continuous time, a single dead segment pays rent at rate $\rho$, and sweeping it a time $t$ after its death costs $K+\mu t$. The rule that sweeps at $t=K/\rho$, when the rent paid equals the price at death, is $(2+\mu/\rho)$-competitive, and no deterministic online rule has a smaller ratio. The rule that sweeps when the rent paid equals the current price has ratio $2/(1-\mu/\rho)$ if $\mu<\rho$ and is not competitive otherwise.
\end{proposition}
\begin{proof}
A deterministic rule is a time $t$ at which it sweeps if the session is still running. If the session ends at $h<t$ the rule pays $\rho h$ and so does the optimum whenever $\rho h\le K$; the ratio is at most $\max(1,\rho t/K)$. If the session ends at $h\ge t$ the rule pays $(\rho+\mu)t+K$ and the optimum $\min(K,\rho h)$; the adversary chooses $h=t$. For $\rho t\le K$ the ratio is $1+\mu/\rho+K/(\rho t)$, decreasing in $t$; for $\rho t\ge K$ it is $((\rho+\mu)t+K)/K$, increasing in $t$. Both branches meet at $t=K/\rho$, where the ratio is $2+\mu/\rho$. Waiting for the current price means $\rho t=K+\mu t$, that is $t=K/(\rho-\mu)$ if $\mu<\rho$; this lies in the second branch, with ratio $2\rho/(\rho-\mu)$, which is also what Theorem~\ref{thm:comp} gives, since there $1+\eta=(K+\mu t)/K=\rho/(\rho-\mu)$. If $\mu\ge\rho$ the rent never reaches the price, the rule never sweeps, and its cost $\rho h$ is unbounded against the optimum $K$.
\end{proof}

\begin{corollary}[An a priori bound]\label{cor:apriori}
Under rolling-window marking, suppose that from the first death on every call appends at most $\bar n$ tokens, the segments that die at a call reclaim at most $\hat s$ tokens together and at least one of them reclaims $g>0$, and every full sweep retains at least $a>0$ tokens. Let $L(A)$ be the least $L$ with $gL(L+1)/2\ge(\kappa-1)(A+(L-1)\bar n)$. Then the $\eta$ of Theorem~\ref{thm:comp} satisfies
\[
1+\eta\le\sup_{A\ge a}\frac{A+(L(A)-1)\bar n}{\max\bigl(a,\,A-(L(A)-1)\hat s\bigr)}<\infty .
\]
\end{corollary}
\begin{proof}
Fix a cycle, let $u_0$ be its first call with garbage and $A\ge a$ the tokens that a full sweep at $u_0$ retains. Deaths follow arrivals, so later deaths lie behind the cut and the cut, the earliest segment that died in the cycle, does not move within it; from one call to the next the retained suffix gains at most $\bar n$ appended tokens and loses at most $\hat s$ to deaths behind the cut. At the $j$-th call of the cycle the price therefore lies between $(w-r)\max(a,A-(j-1)\hat s)$ and $(w-r)(A+(j-1)\bar n)$, while the rule holds at least $j$ dead segments that reclaim $g$ or more, whose rent paid and due is at least $rgj(j+1)/2$. The rule thus sweeps by the $L(A)$-th call, and $K^{\max}/K^{\min}$ within the cycle is at most the ratio above at $A$; a final cycle is shorter. Since $L(A)=O(\sqrt A)$, the ratio tends to $1$ as $A\to\infty$, and on any bounded range it is at most $(A+(L(A)-1)\bar n)/a$. \qed
\end{proof}

The bound is loose. In the uniform session of Theorem~\ref{thm:steady} with the parameters of Section~\ref{sec:online} it gives $\eta\le\AprioriUniEta$, against the exact $\eta=\UniEta$; on real sessions a single large result sets $\bar n$ and $\hat s$, and the bound lies far above the certified factor, which is why Section~\ref{sec:online} reports the latter.

\begin{proposition}[A price that counts only the tail]\label{prop:cadoc}
Consider the rule that sweeps all unswept dead segments, cutting at the earliest, once their rent paid and due reaches $(w-r)$ times the retained tokens behind the newest of them. For every $C$ there is a session, with prices that stay constant once its segments have died, in which its rent plus price exceeds $C$ times that of never sweeping, and hence of the best schedule.
\end{proposition}
\begin{proof}
Number the calls from $0$, as in the proof of Theorem~\ref{thm:dp}. At call $0$ the prompt receives a segment of $g$ tokens, then $B$ retained tokens, then a second segment of $g$ tokens, then $H$ retained tokens; both segments die at call $1$, their stubs are empty, and later calls append nothing, so no price changes after call $1$. At call $t\ge1$ the two segments have paid and owe $2rgt$ in rent, and the tokens behind the newest of them cost $(w-r)H$ to rewrite, so the rule sweeps at the first $t^\ast\ge1$ with $2rgt^\ast\ge(w-r)H$. Its sweep cuts at the first segment and rewrites $B+H$ tokens. Let the session end with call $t^\ast$. The rule pays at least $(w-r)(B+H)$. Never sweeping pays the rent $2rgt^\ast\le(w-r)H+2rg$, since $2rg(t^\ast-1)<(w-r)H$ whenever $t^\ast>1$. The ratio is therefore at least $(B+H)/(H+2g/(\kappa-1))$, which grows without bound with $B$. On this session \ours{} restricted to full sweeps compares the rent paid and due with $(w-r)(B+H)$ and, for $B$ large enough, never sweeps, which is the best full-sweep schedule here.
\end{proof}

\subsection{Steady State}
\label{app:steady}\label{app:closedforms}

To see how the optimum scales, consider a uniform session under rolling-window marking: every call appends $D$ tokens, of which $b$ stay forever and a tool result of $s=D-b$ tokens dies $M$ calls later, leaving a stub of $e$ tokens; $g=s-e$, $\nu=b+e$ and $A_0=(M-1)D-b$.

\begin{proposition}[Uniform session]\label{prop:uniform}
(i) In a session with at least one death ($T\ge M+2$), eager masking costs more than never sweeping iff
$T-M<2(\kappa-1)\bigl((M-1)D+e\bigr)/g$.
(ii) Some single sweep beats never sweeping iff
$T>T_0=M+(\kappa-1)\nu/g+2\sqrt{(\kappa-1)A_0/g}$.
(iii) Among periodic schedules of an unbounded session, the cost-optimal period is $n^\star=\sqrt{2(\kappa-1)A_0/g}$ calls.
\end{proposition}

With $M=10$, $e\approx0$, 40\% of each call's tokens permanent and $\kappa=12.5$, (i) puts the crossover at \UniCross{} calls, (ii) gives $T_0\approx\UniTzero$ calls and (iii) $n^\star\approx\UniNstar$. Part (iii) is the economic order quantity~\citep{harris1913many}, which CADOC derives for a steady stream~\citep{yao2026cadoc}; part (ii) exists only because sessions end. Median sessions (\MedianCallsLo--\MedianCallsHi{} calls) end before a periodic schedule reaches steady state, and on real sessions predicted and optimal intervals correlate only at \ThCorrLo--\ThCorrHi{} (Table~\ref{tab:theory}). The forms give the scale, not a schedule, so \ours{} measures the rent it pays. The proof is given below.

\begin{table}[H]
\caption{Proposition~\ref{prop:uniform} with each session's own mean parameters, against the exact optimum. ``sweeps at all'': share of sessions in which the optimum sweeps, share predicted by $T>T_0$, and per-session agreement. (i): agreement on whether eager is dearer than never. Interval: predicted $n^\star$ and the optimum's mean interval between sweeps (medians over sessions with at least two sweeps) and their log-correlation.}
\label{tab:theory}
\centering\small
\setlength{\tabcolsep}{3pt}
\begin{tabular}{@{}lrrrrrrrr@{}}
\toprule
 & & \multicolumn{3}{c}{sweeps at all (\%)} & (i) & \multicolumn{3}{c}{interval (calls)} \\
\cmidrule(lr){3-5}\cmidrule(l){7-9}
 & $\kappa$ & opt. & $T_0$ & agree & agree & $n^\star$ & opt. & corr. \\
\midrule
CX & 4 & 88 & 70 & 83 & 74 & 8.5 & 7.3 & 0.39 \\
CX & 12.5 & 67 & 35 & 68 & 100 & 16.7 & 12.2 & 0.41 \\
CX & 50 & 27 & 3 & 76 & 100 & 34.0 & 22.3 & -- \\
\midrule
SG & 4 & 74 & 72 & 93 & 86 & 7.6 & 7.7 & 0.46 \\
SG & 12.5 & 64 & 53 & 89 & 95 & 15.0 & 14.2 & 0.46 \\
SG & 50 & 49 & 35 & 86 & 100 & 31.0 & 25.8 & 0.42 \\
\midrule
SQ & 4 & 98 & 97 & 99 & 96 & 8.2 & 8.3 & 0.24 \\
SQ & 12.5 & 87 & 80 & 92 & 100 & 16.0 & 15.0 & 0.28 \\
SQ & 50 & 45 & 22 & 77 & 100 & 32.9 & 27.7 & 0.37 \\
\midrule
OH & 4 & 100 & 100 & 100 & 84 & 9.1 & 9.8 & 0.38 \\
OH & 12.5 & 99 & 92 & 93 & 100 & 17.9 & 17.7 & 0.50 \\
OH & 50 & 75 & 9 & 34 & 100 & 36.2 & 29.0 & 0.51 \\ 
\bottomrule
\end{tabular}
\end{table}

Table~\ref{tab:theory} tests Proposition~\ref{prop:uniform} session by session. The sign of eager against never is predicted correctly for at least \ThSignLo\% of sessions at $\kappa\ge12.5$. The no-edit horizon agrees with the optimum on \ThAccLo--\ThAccHi\% of sessions for $\kappa\le12.5$, and the predicted batch size is within a few calls of the optimum's median interval (\ThNstarPredOH{} vs.\ \ThNstarObsOH{} on OpenHands at 12.5\x). Two things go wrong. The horizon is too conservative at high ratios: on OpenHands at 50\x{} it predicts that \ThOHPredFifty\% of sessions should sweep, and the optimum sweeps in \ThOHOptFifty\%. Tool results are heavy-tailed, so dead tokens are concentrated in a few large results that are worth clearing long before a session of average results would be. And across sessions the predicted and optimal intervals correlate only at \ThCorrLo--\ThCorrHi{} over $\kappa\in\{4,10,12.5,25\}$ (Table~\ref{tab:theory} shows 4 and 12.5): the forms give the scale, not a schedule. This is why \ours{} measures the rent actually paid instead of estimating parameters.

\paragraph{Proof of Proposition~\ref{prop:uniform}.}
Calls $t\ge2$ append $b$ permanent tokens followed by a tool result of $s$ tokens; the result of call $t$ dies at call $t+M$.
(i) Eager masking sweeps at calls $M+2,\dots,T$. At the death of the result of call $t$ the retained suffix is its stub and the $M-1$ later calls, $(M-1)D+e$ tokens, so the total price is $(w-r)(T-M-1)((M-1)D+e)$ and the rent is zero. Never sweeping pays rent on the result of call $t$ for $T-t-M+1$ calls, in total $r g(T-M-1)(T-M)/2$. Comparing the two gives the condition.
(ii) A single sweep made when the $n$-th result dies clears $n$ results. The retained suffix consists of their $n$ stubs, the $n-1$ permanent blocks between them and the $M-1$ live calls, $A_0+n\nu$ tokens. Each cleared result is spared $T-M-n$ calls of rent. The gain over never sweeping is $r g\,n(T-M-n)-(w-r)(A_0+n\nu)$, maximal at $\hat n=(T-M-(\kappa-1)\nu/g)/2$ with value $r g\hat n^2-(w-r)A_0$, which is positive iff $T>T_0$.
(iii) A period of $n$ calls pays the price $(w-r)(A_0+n\nu)$ and the rent $r g\,n(n-1)/2$ per cycle, that is $(w-r)A_0/n+(w-r)\nu+r g(n-1)/2$ per call, minimal at $n^\star$. \qed

\paragraph{Proof of Theorem~\ref{thm:steady}.}
Take $r=1$, since all costs scale with it, and number the calls so that the first death is at call $1$; from then on exactly one result dies per call. Let $a=(\kappa-1)A_0$ and $\Delta=(\kappa-1)\nu-g/2$, so that $S=\sqrt{2ag}$ and $\delta=\Delta/S$.

\emph{Cycles.} Consider a full-sweep schedule and a cycle of $n$ calls that starts after a sweep, or at call $1$, and ends with a sweep. The $n$ results that die in it are swept at its last call; the one that dies at its $i$-th call pays rent at calls $i,\dots,n-1$, in total $gn(n-1)/2$, and the sweep cuts at the first of them and retains $A_0+n\nu$ tokens: their stubs, the $n-1$ permanent blocks between them and the $M-1$ live calls. The cycle costs $h(n)=(\kappa-1)(A_0+n\nu)+gn(n-1)/2=n\,\phi(n)$. A final cycle of $n_f$ calls without a sweep pays rent $gn_f(n_f+1)/2$.

\emph{The optimum.} Over $H$ calls with deaths, a full-sweep schedule with complete cycles of $n_1,\dots,n_k$ calls and a final cycle of $n_f$ costs $\sum_in_i\phi(n_i)+gn_f(n_f+1)/2\ge(H-n_f)\Phi^\star+gn_f^2/2\ge H\Phi^\star-(\Phi^\star)^2/(2g)$, while sweeping every $n^\star=\arg\min_n\phi(n)$ calls costs at most $H\Phi^\star+gn^\star(n^\star+1)/2$. The optimum per call therefore tends to $\Phi^\star$.

\emph{\ours.} After a sweep the rule holds no garbage. At the $j$-th call of a cycle it holds the $j$ results that died in it; the $m$ newest have paid and owe $gm(m+1)/2$, and sweeping them cuts at the oldest of the $m$ and retains $A_0+m\nu$. Each test~\eqref{eq:test} at that call thus checks $f(m)\ge0$ for some $m\le j$, where $f(m)=gm(m+1)/2-(\kappa-1)(A_0+m\nu)$ is a convex quadratic with $f(0)<0$. With $\ell$ its positive root, $f(m)<0$ for $0\le m<\ell$ and $f(m)\ge0$ for $m\ge\ell$, so no test passes while $j<\ell$, and at $j=L=\lceil\ell\rceil$ the deepest suffix, $m=j$, passes. The rule makes a full sweep every $L$ calls, and its cost per call tends to $\phi(L)$.

\emph{The ratio.} On real $x>0$, $\phi(x)=a/x+gx/2+\Delta$ is convex with minimum $S+\Delta$ at $x=\sqrt{2a/g}$, so $\Phi^\star\ge S+\Delta$. Dividing $f(\ell)=0$ by $\ell$ gives $a/\ell=g(\ell+1)/2-(\kappa-1)\nu$, hence $\phi(\ell)=g\ell$, and $f(\ell)=0$ reads $(g\ell)^2-2\Delta\,g\ell-S^2=0$, so $g\ell=\Delta+\sqrt{\Delta^2+S^2}$. Since $\phi'\le g/2$ and $0\le L-\ell<1$, $\phi(L)\le\phi(\ell)+g/2$. For $\Delta\ge0$,
\[
\frac{\phi(L)}{\Phi^\star}\le\frac{\Delta+\sqrt{\Delta^2+S^2}+g/2}{S+\Delta}\le\frac{\delta+\sqrt{1+\delta^2}}{1+\delta}+\frac{g}{2S},
\]
and $\sqrt{1+\delta^2}\le1+\delta^2/2$ gives the second bound in Eq.~\eqref{eq:steady}.

\emph{The tail price.} Behind the newest dead result lie the $M-1$ live calls, $(M-1)D=A_0+b$ tokens whatever the cycle, so the tail rule sweeps all garbage at the first $j$ with $gj(j+1)/2\ge(\kappa-1)(A_0+b)$, every $L_C=\lceil\ell_C\rceil$ calls, and pays the full price $(\kappa-1)(A_0+L_C\nu)$; its cost per call tends to $\phi(L_C)$. From $g\ell_C(\ell_C+1)/2=a+(\kappa-1)b$ follow $\phi(\ell_C)=g\ell_C+(\kappa-1)(\nu-b/\ell_C)\le g\ell_C+(\kappa-1)\nu$ and $g\ell_C\le\sqrt{2g(a+(\kappa-1)b)}=S\sqrt{1+b/A_0}\le S(1+b/(2A_0))$. With $\phi(L_C)\le\phi(\ell_C)+g/2$ and $\Phi^\star\ge S+\Delta\ge S$,
\[
\frac{\phi(L_C)}{\Phi^\star}\le\frac{S+Sb/(2A_0)+(\kappa-1)\nu+g/2}{S+(\kappa-1)\nu-g/2}\le1+\frac{b}{2A_0}+\frac{g}{S}. \qquad\qed
\]
On all \SteadyGenN{} uniform sessions of up to \SteadyGenT{} calls that we solved exactly, the general optimum, which may cut anywhere, equals the full-sweep optimum, so there Theorem~\ref{thm:steady} also compares the rules with the best schedule of any kind; we have no proof that this holds in general.

\paragraph{The bound in the uniform session.} In the setting of Proposition~\ref{prop:uniform}, $\eta$ needs no run of the rule. Within a cycle of \ours{} restricted to full sweeps the results die in order, so the cut stays at the first result that died in the cycle. At the $j$-th call of the cycle with garbage the rule holds $j$ dead results, has paid and owes $rg\,j(j+1)/2$ in rent, and the price is $(w-r)(A_0+j\nu)$, as in part (ii) of the proof above. The rule therefore sweeps at the first $L$ with $g\,L(L+1)/2\ge(\kappa-1)(A_0+L\nu)$. Every complete cycle has this length, so $1+\eta=(A_0+L\nu)/(A_0+\nu)$ once the session completes one; a shorter final cycle, or a session too short to complete one, can only lower $\eta$. With $M=10$, $e=0$, $b=0.4D$ and $\kappa=12.5$, $L=\UniEtaL$, $\eta\approx\UniEta$ and the bound of Theorem~\ref{thm:comp} is $\UniEtaBound$. Simulating the rule on uniform sessions over a grid of $\kappa$, $M$, $b/D$ and $e/D$ reproduces $L$ and $\eta$ exactly.

\subsection{Predictions}
\label{app:predict}

\begin{proposition}[Sweeping at death]\label{prop:death}
Let one dead segment pay rent $\rho$ at every call, and let sweeping it after $j$ calls of rent cost $K+j\mu$. If $K\le\rho+\mu$, sweeping at death ($j=0$) has the smallest worst-case ratio among deterministic online rules, namely $\max(1,K/\rho)$.
\end{proposition}
\begin{proof}
A rule is the number $j$ of calls of rent it pays before sweeping. If the session has $h\le j$ further calls the rule pays $h\rho$, otherwise $C(j)=K+j(\rho+\mu)$. The optimum pays $\min(h\rho,K)$, since a sweep is cheapest at death. The adversary's best reply is $h=j+1$, and the worst-case ratio is $C(j)/\min((j+1)\rho,K)$. For $(j+1)\rho\le K$ this is $(\rho+\mu)/\rho+(K-\rho-\mu)/((j+1)\rho)$, which does not decrease in $j$ when $K\le\rho+\mu$, so $j=0$ is best in this range, with ratio $K/\rho$. For $(j+1)\rho>K$ and $j\ge1$ it is $1+j(\rho+\mu)/K\ge1+j>K/\rho$. If $K<\rho$, $j=0$ has ratio $1$.
\end{proof}

\begin{proposition}[Trusting a prediction up to a factor]\label{prop:robust}
Let $\lambda\in(0,1]$ and let $\hat y_u$ be any prediction of the number of calls left at call $u$, this one included. Restricted to full sweeps, consider the rule that sweeps at a call $u$ with garbage iff $R_u+\rho_u\ge\lambda K_u$ when $\rho_u\hat y_u\ge K_u$, and iff $R_u+\rho_u\ge K_u/\lambda$ otherwise. Its rent plus price is at most $(1+1/\lambda)(1+\eta)$ times that of the best full-sweep schedule in hindsight, with $\eta$ measured on its own cycles as in Theorem~\ref{thm:comp}.
\end{proposition}
\begin{proof}
Let $\theta_u\in\{\lambda,1/\lambda\}$ be the threshold used at call $u$, so that $\lambda\le\theta_u\le1/\lambda$. We use the cycles and the charges to OPT of the proof of Theorem~\ref{thm:comp}. In a cycle that ends with a sweep at $\tau$, the rule did not sweep at $u^-$, so its rent in the cycle is $R_\tau=R_{u^-}+\rho_{u^-}<\theta_{u^-}K_{u^-}\le K^{\max}/\lambda$, and the cycle costs it less than $(1+1/\lambda)K^{\max}$. If OPT sweeps garbage of the cycle within the cycle, it pays at least $K^{\min}$, and the ratio is below $(1+1/\lambda)(1+\eta)$. Otherwise OPT pays rent of at least $R_\tau+\rho_\tau\ge\theta_\tau K_\tau\ge\lambda K_\tau$ on the cycle's garbage, so the rule's cost $R_\tau+K_\tau$ is at most $1+1/\lambda$ times that rent. In the final cycle the rule pays only rent, less than $K^{\max}/\lambda$; OPT pays at least $K^{\min}$ if it sweeps the cycle's garbage and the same rent otherwise, so the ratio is below $(1+\eta)/\lambda$ or equal to $1$. The charges are disjoint across cycles, as before.
\end{proof}

With $\lambda=1$ the rule is \ours{} and the bound is that of Theorem~\ref{thm:comp}; \oursp{} corresponds to trusting its prior completely, which leaves no bound. An attack with random and adversarial instances, including predictions that switch within a cycle, found no violation. Accurate predictions do not give the analogue of the classical consistency bound for a single segment~\citep{purohit2018improving}, $(1+\lambda)(1+\eta)$: with $r=1$, $w=2$, $\lambda=1/4$ and a session of six calls whose first call appends segments of 32, 25 and 100 tokens, the first two dying at calls 1 and 2 and leaving no stub, the rule sweeps at both deaths and pays $125+100$, while sweeping once at call 2 pays $32+100$, and $\eta=0$. Knowing how long a session will last does not tell when its next segment dies. On real sessions, with the leave-one-out prior of \oursp{} and without its price anticipation, $\lambda=1/2$ comes within \RobHalfWorstPct\% of the optimum in the worst of \RobCells{} combinations of trace set, marking rule and price ratio (median \RobHalfMedPct\%), against \SizeBalWorstPct\% for \ours{} and \SizePlusWorstPct\% for \oursp.

\section{Engine Calibration and Replay}
\label{app:engine}

\begin{figure}[H]
\centering
\includegraphics[width=0.9\textwidth]{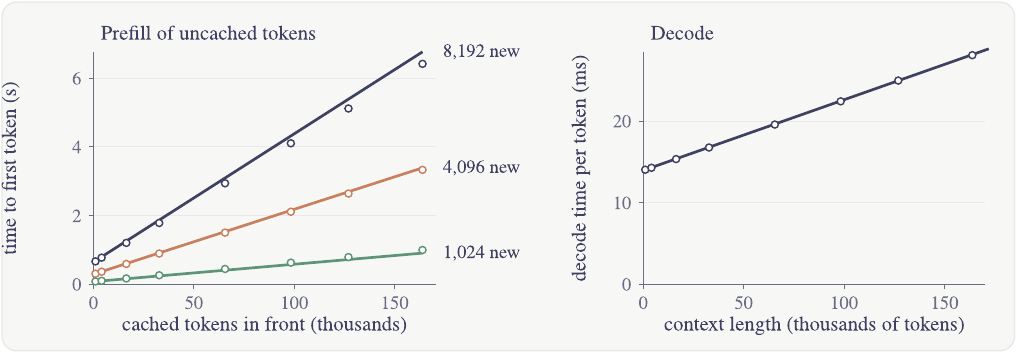}
\caption{Engine calibration on vLLM (Qwen3-8B, one H20). Points are measurements, lines the fit of Eq.~\eqref{eq:engine}. Left: time to first token for three sizes of uncached input as a function of the cached prefix in front of it. Right: decode time per generated token as a function of context length.}
\label{fig:engine}
\end{figure}

\paragraph{Calibration.} vLLM~0.11 with automatic prefix caching, chunked prefill of 8{,}192 tokens, Qwen3-8B with FP8 weights, one NVIDIA H20 (96\,GB) without other tenants, maximum sequence length raised to 200k tokens. For each cached prefix length $L$ we send the prefix once (cold), then requests that append $n\in\{16,256,1024,4096,8192\}$ fresh tokens and generate 48 tokens, plus one that generates 256, in three passes with shuffled order. Prompts are random token ids, so no request shares content with another beyond the intended prefix; the engine reports the cached token count of every request, which always equalled $L$ up to the 16-token block size. We fit Eq.~\eqref{eq:engine} by relative least squares on the per-configuration minimum over passes. A first calibration on a GPU shared with another job gave values of $\alpha_2$ and $\gamma$ that were \CalibAlphaTwoOldPct\% and \CalibGammaOldPct\% larger; all results use the uncontended fit. In all, the \CalibRequests{} requests have a cached prefix of 1k to \CalibMaxK{}k tokens, 16 to 8{,}192 uncached tokens and 48 or 256 generated tokens. The fit (Figure~\ref{fig:engine}) has a median relative error of \EngFitTTFT\% on time to first token and \EngFitTPOT\% on decode time per token, and a 90th percentile of \EngFitTTFTNinety\% and \EngFitTPOTNinety\%. An uncached token costs more the deeper it sits, because it attends to everything in front of it: at \EngLstar{}k tokens of prefix the attention term equals the base cost. And a cached token is not free: every generated token attends to the whole context, so decoding is twice as slow at \EngDecodeDouble{}k tokens as at zero.

\begin{table}[H]
\caption{Session time under the calibrated engine model, relative to the optimum over full sweeps ($M{=}10$). opt\,s: optimal seconds per session. Last three: \ours{} deciding with a 12.5\x{} sheet, a 50\x{} sheet, and the engine model, which estimates the coming output length as the mean of the session's earlier calls.}
\label{tab:engine}
\centering\small
\setlength{\tabcolsep}{1.85pt}
\begin{tabular}{@{}lrrrrrr>{\columncolor{oursBg}}r>{\columncolor{oursBg}}r>{\columncolor{oursBg}}r@{}}
\toprule
 & & & & \multicolumn{2}{c}{Every-} & & \multicolumn{3}{c}{LS deciding with} \\
\cmidrule(lr){5-6}\cmidrule(l){8-10}
 & opt\,s & Eager & Never & 5 & 20 & Cl-20k & 12.5\x & 50\x & engine \\
\midrule
CX & 290 & 1.20 & 1.10 & 1.03 & 1.03 & 1.02 & 1.03 & 1.07 & \textbf{1.01} \\
SG & 65 & 1.49 & 1.34 & 1.08 & 1.03 & 1.03 & 1.02 & 1.04 & \textbf{1.01} \\
SG-m & 47 & 1.57 & 1.31 & 1.09 & 1.03 & 1.04 & 1.02 & 1.04 & \textbf{1.01} \\
SQ & 147 & 1.20 & 1.11 & 1.03 & 1.02 & 1.04 & \textbf{1.01} & 1.05 & \textbf{1.01} \\
SQ-m & 145 & 1.21 & 1.13 & 1.03 & 1.02 & 1.03 & \textbf{1.01} & 1.04 & \textbf{1.01} \\
OH & 288 & 1.13 & 1.08 & 1.02 & 1.02 & 1.04 & 1.02 & 1.06 & \textbf{1.01} \\
NS & 41 & 1.13 & 1.01 & 1.02 & 1.01 & 1.01 & \textbf{1.00} & 1.01 & \textbf{1.00} \\
BR & 128 & 1.07 & 1.01 & 1.01 & \textbf{1.00} & 1.01 & \textbf{1.00} & 1.01 & \textbf{1.00} \\
GA & 38 & 1.06 & \textbf{1.00} & 1.01 & \textbf{1.00} & \textbf{1.00} & \textbf{1.00} & \textbf{1.00} & \textbf{1.00} \\ 
\bottomrule
\end{tabular}
\end{table}

\begin{table}[H]
\caption{Replay of \RepSessions{} Codex sessions (\RepCalls{} calls per policy) on vLLM. swp: sweeps per session. hit: cache hit rate reported by the engine and predicted by the simulator. TTFT and wall: measured seconds per session; pred.: Eq.~\eqref{eq:engine}. LS: \ours{}.}
\label{tab:replay}
\centering\small
\setlength{\tabcolsep}{2.4pt}
\renewcommand{\ours}{\rowcolor{oursBg}LS}\renewcommand{\oursp}{\rowcolor{oursBg}\textsc{LazySweep}\textsuperscript{+}}%
\begin{tabular}{@{}lrrrrrrrr@{}}
\toprule
 & & \multicolumn{2}{c}{hit \%} & \multicolumn{3}{c}{seconds / session} & \multicolumn{2}{c}{vs.\ Never} \\
\cmidrule(lr){3-4}\cmidrule(lr){5-7}\cmidrule(l){8-9}
 & swp & eng. & sim. & TTFT & wall & pred. & wall & pred. \\
\midrule
Never & 0.0 & 96.2 & 96.1 & 26 & 202 & 200 & 1.00 & 1.00 \\
Eager & 25.0 & 68.8 & 68.8 & 94 & 254 & 255 & 1.26 & 1.27 \\
Every-5 & 4.7 & 89.5 & 89.3 & 37 & 199 & 197 & 0.98 & 0.99 \\
\ours{} (12.5\x) & 1.0 & 94.0 & 93.9 & 27 & 194 & 192 & 0.96 & 0.96 \\
\ours{} (engine) & 1.9 & 92.2 & 92.1 & 29 & 193 & 190 & 0.95 & 0.95 \\ 
\bottomrule
\end{tabular}
\end{table}

\paragraph{Replay.} Sessions are tokenized with the serving model's tokenizer. For each policy the simulator fixes the plan on the token counts, deciding at each call with the information available before it: the tokens appended at the call and the mean output length of the earlier calls. The harness then builds every prompt as token ids, with a 16-token random salt in front, and requests exactly the recorded number of output tokens (capped at 384), so that every policy faces the same workload. Sessions are run one at a time and policies in random order within a session. For the concurrent replay the \ConcN{} sessions form \ConcBatches{} fixed batches of \ConcC; one thread per session waits at a barrier, then sends its calls one after another, and a batch ends with its last session. Policies run in random order within a batch, every run has its own salt, and the plans are the single-stream ones. The engine counts slightly more cache hits than the simulator, never fewer. At \RepOwnOutPct\% of the calls without a sweep, greedy decoding reproduces the placeholder message that the next prompt contains (see the description of the Codex traces in Appendix~\ref{app:tables}), and the engine reuses the cache of its own output, \RepOwnOutTokPct\% of all prompt tokens. A deployment reuses that cache whenever the next prompt contains the output unchanged; our accounting, like API billing, counts it as a miss, which adds at most one output per call to every policy alike.

\paragraph{Several sessions at once.} The sessions of a batch start together and every policy serves the same batch. Eager masking takes \ConcEagerOverNever\x{} as long as never sweeping (Table~\ref{tab:conc}). Against the single-stream prediction a call takes \ConcSlowBal\x{} as long under \ours{}, \ConcSlowNever\x{} under never sweeping and \ConcSlowEager\x{} under eager masking, so both retaining and recomputing tokens cost more on a shared GPU. The KV cache never held more than \ConcKVPeakPct\% of its capacity and hit rates match the simulator to within \ConcCacheErrPct\%, so at this load no prefix that a later call needed was evicted.

\begin{table}[H]
\caption{Concurrent replay: the \ConcN{} sessions of Table~\ref{tab:replay}, \ConcC{} at a time. swp: sweeps per session. Batch wall: time until the last session of each batch finishes. vs.\ Never: summed batch wall time relative to never sweeping. vs.\ pred.: measured call time over the single-stream prediction of Eq.~\eqref{eq:engine}.}
\label{tab:conc}
\centering\footnotesize
\setlength{\tabcolsep}{4pt}
\begin{tabular}{@{}lrrrrrrrr@{}}
\toprule
 & & \multicolumn{2}{c}{hit \%} & \multicolumn{2}{c}{s / call} & & \multicolumn{2}{c}{vs.} \\
\cmidrule(lr){3-4}\cmidrule(lr){5-6}\cmidrule(l){8-9}
 & swp & eng. & sim. & TTFT & total & batch wall (s) & Never & pred. \\
\midrule
Never & 0.0 & 96.2 & 96.1 & 0.81 & 13.7 & 526 / 568 / 516 & 1.00 & 2.5 \\
Eager & 25.0 & 68.8 & 68.8 & 2.81 & 18.3 & 641 / 752 / 718 & 1.31 & 2.6 \\
\ours{} (engine) & 1.9 & 92.2 & 92.1 & 0.89 & 12.2 & 459 / 495 / 456 & 0.88 & 2.3 \\ 
\bottomrule
\end{tabular}
\end{table}

\paragraph{A shared cache under memory pressure.} The replays give every session the whole cache. To see what memory pressure does, we simulated sessions that share one prefix cache of $C$ tokens with least-recently-used eviction: 8, 16 or \ShareSessions{} sessions drawn from Codex, OpenHands and Nebius SWE, served one call at a time in order of arrival, with $M{=}10$ marking; a prefix evicted from the cache is rewritten at the uncached price when it is requested again, and sessions share no text. With unbounded capacity the simulator reproduces the single-session costs exactly, and the hit rates of the concurrent replay above within \ShareHitDiffPts{} points. Over the \ShareCells{} combinations of trace set, number of sessions and price ratio (10, 12.5 and 50), no ranking of the rules changes at 2M tokens, and \ours{} is cheaper than CADOC in \ShareTwoLsWins{} of them. With less memory the rent of a dead token also includes the reloads it causes. At 1M, 500k and 250k tokens the ranking changes in \ShareOneChanged, \ShareHalfChanged{} and \ShareQuarterChanged{} combinations; never sweeping costs \ShareOneNever, \ShareHalfNever{} and \ShareQuarterNever{} times as much as \ours{} on average; and CADOC, which sweeps sooner, is on average \ShareOneCadocLessPct\%, \ShareHalfCadocLessPct\% and \ShareQuarterCadocLessPct\% cheaper than \ours{}, which remains the cheaper of the two in \ShareOneLsWins, \ShareHalfLsWins{} and \ShareQuarterLsWins{} of the \ShareCells{} combinations. Charging a dead token, on top of its rent, the share of recent cache requests that reloaded evicted prefixes, a heuristic without a guarantee, lowers the cost of \ours{} by \ShareOneCapLessPct\%, \ShareHalfCapLessPct\% and \ShareQuarterCapLessPct\%. \oursq{} (Section~\ref{sec:online}), which instead counts the share of its own expected hits that missed and lowers the price as well as raising the rent, makes the decisions of \ours{} in every combination without eviction. At 1M, 500k and 250k tokens it is on average the cheapest and the fastest of the rules we simulated (never, eager, Every-20, \ours, CADOC, the heuristic above and \oursq): \LsqSimCostLo--\LsqSimCostHi\x{} the cost and \LsqSimTimeLo--\LsqSimTimeHi\x{} the time of \ours, and on average at most \LsqSimCostRegretHiPct\% and \LsqSimTimeRegretHiPct\% above the best rule of each combination.

\paragraph{Memory pressure on the engine.} We also replayed \PresSessions{} Codex sessions at once against vLLM on one A100 GPU, the \RepSessions{} sessions of Table~\ref{tab:replay} and \PresExtra{} more drawn at random, with the KV cache of the whole card and with a quarter and an eighth of $P$, the peak of their summed prompt lengths without sweeping (\PresPeakM M tokens; the whole card holds \PresWholeFrac$P$), one run per rule and capacity (Table~\ref{tab:pressure}). At this load few prefixes survive until the next call: \ours{} serves \PresWholeLsHitPct\% and \PresQuarterLsHitPct\% of its prompt tokens from the cache, and none at an eighth. Sweeping sooner then pays, and eager masking, the slowest rule when the cache holds every session, finishes first. At every capacity the rules finish in the order the simulator predicts: eager masking in \PresEagerLo--\PresEagerHi{} of the time of \ours{}, CADOC \PresCadocLoPct--\PresCadocHiPct\% sooner than \ours{}, then \ours{}, Every-20 and never sweeping, which takes \PresNeverLo--\PresNeverHi{} times as long. The simulator underestimates the cost of never sweeping under pressure (\PresEighthSimNever{} against \PresEighthNever{} at an eighth). In simulation CADOC also does better against \ours{} with less memory than with the whole card; on the engine it does not: its lead is \PresWholeCadocPct\% with the whole card and \PresQuarterCadocPct\% and \PresEighthCadocPct\% with less, against \PresWholeSimCadocPct\%, \PresQuarterSimCadocPct\% and \PresEighthSimCadocPct\% in simulation.

\paragraph{Observed misses as rent.} We then replayed \oursq{} (Section~\ref{sec:online}) on the same sessions, plan and engine at a quarter and an eighth of $P$, one run each, with $q$ before each call the session's share of expected cache hits, counted in 16-token blocks, that the engine reported as misses; the design and the simulated predictions were fixed before the runs. All GPUs were then shared with other jobs, which slow an engine unevenly, so the primary measure is engine work: Eq.~\eqref{eq:engine} summed over the calls under the hits the engine reported, which co-tenants do not change. On the runs above it ranks the five rules as their measured times do at every capacity and puts eager masking at \PresWorkEagerLo--\PresWorkEagerHi{} of \ours{} against \PresEagerLo--\PresEagerHi{} measured, so it understates eager masking's lead. Few prefixes survived: $q$ averaged \LsqEngQQuarter{} at a quarter and \LsqEngQEighth{} at an eighth and passed one half within the first \LsqEngQHalfCalls{} calls of every session, before any result had died. \oursq{} then swept \LsqEngSweepsQuarter{} and \LsqEngSweepsEighth{} times, against \LsqEngLsSweeps{} for \ours{} at a quarter, and sent the prompt of eager masking at \LsqEngSameQuarter{} and all \LsqEngCalls{} of the \LsqEngCalls{} calls; at the other calls it kept dead results of a median \LsqEngDiffMedTok{} tokens. Its work was \LsqEngWorkLo--\LsqEngWorkHi{} of that of \ours{} and \LsqEngEagerLo--\LsqEngEagerHi{} of that of eager masking (rows marked $\ast$ in Table~\ref{tab:pressure}); the simulator predicted \LsqEngSimLo--\LsqEngSimHi{} for time. \ours{}, rerun at a quarter right after \oursq{} on another shared GPU, did \LsqEngBalRepro{} of its earlier work, and \oursq{} did \LsqEngSameWork{} of the rerun's. Wall time does not separate the two runs: \oursq{} took \LsqEngSameWall{} times as long, but its co-tenant slowed decoding by \LsqEngSlowLsqPct\% against the dedicated-GPU run with the same prompts and output lengths, and that of \ours{} by \LsqEngSlowBalPct\%. Divided by these slowdowns, a correction chosen after the runs, the ratio is \LsqEngWallNorm{}, against \PresQuarterEager{} for eager masking on a dedicated GPU.

\begin{table}[H]
\caption{Memory pressure on the engine: \PresSessions{} Codex sessions at once on one A100, one run per rule and capacity. Total time relative to \ours{} at the same KV-cache capacity, measured on the engine (eng.) and computed by the shared-cache simulator on the same sessions and plans (sim.). $P$ is the peak of the summed prompt lengths without sweeping; the whole card holds \PresWholeFrac$P$. Rows marked $\ast$: engine work, Eq.~\eqref{eq:engine} summed over the calls under the reported cache hits, relative to that of \ours{} in the same column; \oursq{} ran later on GPUs shared with other jobs, not with the whole card, and its sim.\ entries are simulated time. Last row: share of prompt tokens served from the cache under \ours{}.}
\label{tab:pressure}
\centering\small
\setlength{\tabcolsep}{4pt}
\begin{tabular}{@{}lrrrrrr@{}}
\toprule
 & \multicolumn{2}{c}{\PresWholeFrac$P$} & \multicolumn{2}{c}{\PresQuarterFrac$P$} & \multicolumn{2}{c}{\PresEighthFrac$P$} \\
\cmidrule(lr){2-3}\cmidrule(lr){4-5}\cmidrule(l){6-7}
 & eng. & sim. & eng. & sim. & eng. & sim. \\
\midrule
Never & 1.64 & 1.60 & 1.66 & 1.56 & 1.66 & 1.51 \\
Eager & 0.84 & 0.90 & 0.85 & 0.88 & 0.86 & 0.88 \\
Every-20 & 1.16 & 1.12 & 1.14 & 1.12 & 1.14 & 1.10 \\
CADOC & 0.98 & 1.00 & 0.98 & 0.98 & 0.99 & 0.99 \\
\ours{} & 1.00 & 1.00 & 1.00 & 1.00 & 1.00 & 1.00 \\
\midrule
Eager, work$^\ast$ & 0.88 & -- & 0.88 & -- & 0.88 & -- \\
\oursq{}, work$^\ast$ & -- & 0.89 & 0.88 & 0.87 & 0.88 & 0.88 \\
\midrule
\ours{} hit \% & 7.5 & 13.1 & 4.6 & 5.4 & 0.0 & 0.3 \\
 
\bottomrule
\end{tabular}
\end{table}

\section{Released Runs, Re-Priced}
\label{app:released}

Table~\ref{tab:released} lists every arm of the released runs that Section~\ref{sec:released} re-prices.

\begin{table}[H]
\caption{Released SWE-agent runs on SWE-bench Verified~\citep{lindenbauer2025complexity}, billed as executed. Solved: \% of 500 instances. Calls: mean LLM calls per instance. Hit: cache hit rate reported by the provider (\%). Cost is relative to the unedited arm of the same model.}
\label{tab:released}
\centering\small
\setlength{\tabcolsep}{7pt}
\begin{tabular}{@{}llrrrrrrrr@{}}
\toprule
 & & & & & \multicolumn{5}{c}{input cost vs.\ no editing at $\kappa=$} \\
\cmidrule(l){6-10}
Model & Arm & Solved & Calls & Hit & 1 & 4 & 10 & 12.5 & 50 \\
\midrule
Gemini 2.5 Flash & no editing & 32.8 & 50.3 & 98.2 & 1.00 & 1.00 & 1.00 & 1.00 & 1.00 \\
Gemini 2.5 Flash & eager masking, $M{=}10$ & 35.6 & 43.9 & 53.7 & 0.24 & 0.52 & 1.00 & 1.17 & 2.88 \\
Gemini 2.5 Flash & LLM summary, $N{=}21$ & 36.0 & 52.2 & 93.0 & 0.42 & 0.47 & 0.58 & 0.61 & 0.97 \\
\midrule
Qwen3-Coder 480B & no editing & 53.3 & 58.6 & 97.8 & 1.00 & 1.00 & 1.00 & 1.00 & 1.00 \\
Qwen3-Coder 480B & eager masking, $M{=}10$ & 54.8 & 61.0 & 48.0 & 0.50 & 1.08 & 2.00 & 2.32 & 4.89 \\ 
\bottomrule
\end{tabular}
\end{table}

\section{Trace Sets and Additional Price-Sheet Results}
\label{app:tables}

\paragraph{Trace sets.} Table~\ref{tab:data} lists the \NSets{} trace sets. The OpenHands and SWE-agent sets are random samples of 1{,}500 OpenHands and 1{,}496 SWE-agent sessions from two public releases~\citep{nebius2024trajectories}. The research set holds 1{,}500 sampled deep-research runs on BrowseComp-Plus by several open models~\citep{bcp2026trajectories}, and the assistant set 110 sessions of a general assistant with Claude Sonnet 4.6 on GAIA, recorded at the HTTP level~\citep{gaia2026traces}. The Codex release keeps every prompt and tool result but replaces the model's own messages by placeholder text of similar length; we count the placeholder's tokens, about 14\% fewer than the output tokens the release reports (median 214 against 246 per call). The sampler drew \DupRunsWord{} deep-research runs twice; we keep both copies, and dropping them changes no reported ratio by more than \DupMaxChangePts{} points. Every session is converted to the segment model with one tokenizer.Table~\ref{tab:mainatanth} gives every rule of Table~\ref{tab:main} at $\kappa=12.5$, and Tables~\ref{tab:grid} and~\ref{tab:gridb} give every price ratio.

\begin{table}[H]
\caption{Trace sets. p50/p90: calls per session.}
\label{tab:data}
\centering\small
\begin{tabular}{@{}lllrrrr@{}}
\toprule
 & Agent & Model & Sess. & Calls & p50 & p90 \\
\midrule
CX & Codex CLI & GPT-5.4 & 610 & 20,230 & 30 & 57 \\
SG & SWE-agent & Gemini 2.5 Flash & 500 & 25,146 & 23 & 139 \\
SG-m & SWE-agent, masked & Gemini 2.5 Flash & 500 & 21,955 & 20 & 134 \\
SQ & SWE-agent & Qwen3-Coder 480B & 499 & 29,252 & 49 & 93 \\
SQ-m & SWE-agent, masked & Qwen3-Coder 480B & 500 & 30,525 & 53 & 104 \\
OH & OpenHands & Qwen3-Coder & 1,500 & 96,699 & 61 & 97 \\
NS & SWE-agent & open models & 1,496 & 39,722 & 17 & 50 \\
BR & Research agents & gpt-oss-120b et al. & 1,500 & 46,628 & 31 & 44 \\
GA & GAIA assistant & Claude Sonnet 4.6 & 110 & 1,533 & 14 & 22 \\ 
\bottomrule
\end{tabular}
\end{table}

\begin{table}[H]
\caption{Input cost relative to the offline optimum at $\kappa=12.5$, rolling-window marking with $M{=}10$; Table~\ref{tab:main} gives the worst of the seven ratios. ``Best fixed'' is chosen in hindsight among eleven fixed rules, per trace set and price ratio.}
\label{tab:mainatanth}
\centering\small
\setlength{\tabcolsep}{5.2pt}
\begin{tabular}{@{}lrrrrrrrrr@{}}
\toprule
 & Eager & Never & Every-5 & Every-20 & Clear-5k & Clear-50k & Best fixed & \ours & \oursp \\
\midrule
CX & 2.28 & 1.21 & 1.17 & 1.06 & 1.37 & 1.10 & 1.06 & 1.04 & \textbf{1.03} \\
SG & 2.55 & 2.05 & 1.24 & 1.08 & 1.12 & 1.31 & 1.08 & 1.04 & \textbf{1.03} \\
SG-m & 2.58 & 2.04 & 1.24 & 1.08 & 1.13 & 1.31 & 1.08 & 1.03 & \textbf{1.03} \\
SQ & 3.04 & 1.46 & 1.31 & 1.08 & 1.13 & 1.28 & 1.08 & 1.05 & \textbf{1.04} \\
SQ-m & 3.05 & 1.50 & 1.30 & 1.08 & 1.12 & 1.29 & 1.08 & 1.05 & \textbf{1.04} \\
OH & 2.80 & 1.26 & 1.31 & 1.10 & 1.11 & 1.26 & 1.10 & 1.05 & \textbf{1.04} \\
NS & 2.69 & 1.09 & 1.26 & 1.06 & 1.08 & 1.09 & 1.04 & 1.03 & \textbf{1.02} \\
BR & 3.03 & 1.01 & 1.34 & 1.10 & 1.10 & 1.01 & 1.01 & 1.03 & \textbf{1.01} \\
GA & 1.74 & \textbf{1.00} & 1.12 & 1.02 & 1.02 & \textbf{1.00} & \textbf{1.00} & 1.00 & 1.00 \\ 
\bottomrule
\end{tabular}
\end{table}

\paragraph{CADOC's commit rule.} Table~\ref{tab:cadoc} compares it with \ours{} on the same marks. The largest gap is on the short research sessions, where not sweeping is nearly optimal and the part of the price it leaves out is what tells a rule to wait. Under the windows of 5 and 20 calls and the age rule, which also kill results in order of arrival, it is up to \CadocRollWorstPct\% off, against \RollBalWorstPct\% for \ours; with the window of 5 calls or the age rule it beats \ours{} more often than under $M{=}10$, almost always on the coding traces, and with the window of 20 calls less often. Under size-aware marking it is up to \CadocSizeWorstPct\% off and up to \CadocMarksVsBalMaxPts{} points behind \ours: its threshold sees only the short tail behind the newest dead result, while its commit rewrites everything behind the oldest. Its own eligibility, in order of arrival, never produces such marks.

\begin{table}[H]
\caption{CADOC's commit rule~\citep{yao2026cadoc} and \ours{} on the same marks (rolling window, $M{=}10$). Price sheets: input cost relative to the offline optimum; engine time: session time relative to the optimum over full sweeps. Full is \ours{} restricted to full sweeps, which differs from CADOC's rule only in the price it compares the rent with. The counts over all \NCells{} settings in Section~\ref{sec:exp} use all seven ratios; the largest gap, \CadocVsBalMaxPts{} points, is at a ratio other than 12.5.}
\label{tab:cadoc}
\centering\small
\setlength{\tabcolsep}{5pt}
\begin{tabular}{@{}lrrrrrrrrr@{}}
\toprule
 & \multicolumn{3}{c}{$\kappa=12.5$} & \multicolumn{3}{c}{worst of seven ratios} & \multicolumn{3}{c}{engine time} \\
\cmidrule(lr){2-4}\cmidrule(lr){5-7}\cmidrule(l){8-10}
 & Full & CADOC & \ours & Full & CADOC & \ours & Full & CADOC & \ours \\
\midrule
CX & 1.036 & 1.039 & \textbf{1.036} & 1.047 & 1.060 & \textbf{1.045} & \textbf{1.012} & 1.014 & \textbf{1.012} \\
SG & 1.035 & \textbf{1.033} & 1.035 & 1.038 & \textbf{1.034} & 1.038 & \textbf{1.013} & 1.015 & \textbf{1.013} \\
SG-m & 1.033 & \textbf{1.033} & 1.033 & \textbf{1.034} & 1.035 & \textbf{1.034} & \textbf{1.014} & 1.016 & \textbf{1.014} \\
SQ & 1.051 & \textbf{1.050} & \textbf{1.050} & 1.054 & 1.066 & \textbf{1.053} & \textbf{1.008} & \textbf{1.008} & \textbf{1.008} \\
SQ-m & 1.046 & 1.047 & \textbf{1.045} & \textbf{1.054} & 1.060 & \textbf{1.053} & \textbf{1.009} & \textbf{1.009} & \textbf{1.009} \\
OH & \textbf{1.054} & 1.061 & \textbf{1.053} & \textbf{1.068} & 1.110 & \textbf{1.068} & \textbf{1.006} & \textbf{1.006} & \textbf{1.006} \\
NS & 1.027 & \textbf{1.027} & 1.027 & \textbf{1.027} & 1.034 & \textbf{1.027} & \textbf{1.003} & \textbf{1.003} & \textbf{1.003} \\
BR & \textbf{1.029} & 1.058 & \textbf{1.029} & \textbf{1.029} & 1.074 & \textbf{1.029} & \textbf{1.002} & \textbf{1.002} & \textbf{1.002} \\
GA & \textbf{1.001} & 1.004 & \textbf{1.001} & \textbf{1.006} & 1.007 & \textbf{1.006} & \textbf{1.000} & \textbf{1.000} & \textbf{1.000} \\ 
\bottomrule
\end{tabular}
\end{table}

\paragraph{Per-session distribution.} The ratios above pool the sessions of each trace set. Table~\ref{tab:sessdist} gives them session by session for \ours{} at 12.5\x{} under the rolling window of $M{=}10$. The 99th percentile of total cost is \SessDistTotalPNinetyNineLoPct--\SessDistTotalPNinetyNineHiPct\% above the optimum across trace sets, and the worst session \SessDistTotalMaxPct\% (\SessDistTotalMaxAllKappaPct\% over all seven ratios; \oursp: \SessDistPlusTotalMaxAllKappaPct\%). On rent plus price alone, which leaves out the base that no schedule changes, the 99th percentile is \SessDistRpPNinetyNineLo--\SessDistRpPNinetyNineHi{} times the optimum and the maximum \SessDistRpMax; since the total stays within \SessDistTotalMaxPct\%, such ratios occur only where the optimal rent and price are a small part of a session's cost. Table~\ref{tab:sesscadoc} compares CADOC's commit rule with \ours{} session by session on the same marks: \ours{} is more than 1\% cheaper in \CadocSessLazyCheaperPct\% of the sessions and CADOC in \CadocSessCadocCheaperPct\%. Pooled over trace sets, CADOC's cost differs from that of \ours{} by \CadocSessShortGeoPct\% in the shortest third of sessions and by \CadocSessLongGeoPct\% in the longest (geometric means).

\begin{table}[H]
\caption{Per-session cost of \ours{} relative to the offline optimum ($\kappa=12.5$, $M{=}10$). Total: input cost; rent+price: input cost minus the base that no schedule changes, over sessions whose optimal rent plus price is positive; zero: sessions where it is zero (\ours{} then pays no rent or price either).}
\label{tab:sessdist}
\centering\small
\begin{tabular}{@{}lrrrrrrrr@{}}
\toprule
 & & \multicolumn{3}{c}{total} & \multicolumn{3}{c}{rent+price} & \\
\cmidrule(lr){3-5}\cmidrule(lr){6-8}
 & sessions & median & p99 & max & median & p99 & max & zero \\
\midrule
CX & 610 & 1.016 & 1.158 & 1.201 & 1.12 & 2.11 & 2.76 & 34 \\
SG & 500 & 1.000 & 1.124 & 1.162 & 1.13 & 1.93 & 3.03 & 132 \\
SG-m & 500 & 1.000 & 1.117 & 1.146 & 1.11 & 1.87 & 2.43 & 158 \\
SQ & 499 & 1.042 & 1.160 & 1.202 & 1.21 & 1.88 & 2.43 & 0 \\
SQ-m & 500 & 1.037 & 1.149 & 1.186 & 1.17 & 1.86 & 2.16 & 1 \\
OH & 1500 & 1.040 & 1.185 & 1.249 & 1.24 & 2.33 & 3.48 & 0 \\
NS & 1496 & 1.000 & 1.137 & 1.196 & 1.00 & 1.89 & 2.25 & 453 \\
BR & 1500 & 1.000 & 1.156 & 1.176 & 1.00 & 1.89 & 2.01 & 100 \\
GA & 110 & 1.000 & 1.000 & 1.095 & 1.00 & 1.31 & 1.79 & 49 \\ 
\bottomrule
\end{tabular}
\end{table}

\begin{table}[H]
\caption{CADOC's commit rule against \ours{}, session by session ($\kappa=12.5$, $M{=}10$): percentiles of the ratio of CADOC's input cost to that of \ours; share of sessions in which \ours{} or CADOC is more than 1\% cheaper; geometric mean of the ratio in the shortest, middle and longest third of each trace set's sessions by number of calls.}
\label{tab:sesscadoc}
\centering\small
\begin{tabular}{@{}lrrrrrrrrr@{}}
\toprule
 & & \multicolumn{3}{c}{CADOC / \ours} & \multicolumn{2}{c}{cheaper (\%)} & \multicolumn{3}{c}{by length} \\
\cmidrule(lr){3-5}\cmidrule(lr){6-7}\cmidrule(l){8-10}
 & sessions & p10 & median & p90 & \ours & CADOC & short & middle & long \\
\midrule
CX & 610 & 0.967 & 1.000 & 1.058 & 27.4 & 27.5 & 1.013 & 1.005 & 1.000 \\
SG & 500 & 0.989 & 1.000 & 1.009 & 9.2 & 11.2 & 1.000 & 1.003 & 1.001 \\
SG-m & 500 & 0.992 & 1.000 & 1.004 & 6.6 & 8.6 & 1.000 & 1.000 & 1.000 \\
SQ & 499 & 0.964 & 1.000 & 1.058 & 29.5 & 34.9 & 1.002 & 1.005 & 1.000 \\
SQ-m & 500 & 0.967 & 1.000 & 1.049 & 33.8 & 29.0 & 1.006 & 1.006 & 0.999 \\
OH & 1500 & 0.954 & 1.004 & 1.084 & 45.3 & 35.9 & 1.023 & 1.011 & 0.999 \\
NS & 1496 & 0.979 & 1.000 & 1.000 & 8.0 & 14.3 & 1.000 & 1.001 & 1.002 \\
BR & 1500 & 0.951 & 1.000 & 1.163 & 30.5 & 24.7 & 1.001 & 1.088 & 0.989 \\
GA & 110 & 1.000 & 1.000 & 1.000 & 2.7 & 0.9 & 1.000 & 1.005 & 1.004 \\ 
\bottomrule
\end{tabular}
\end{table}

\paragraph{Self-GC's commit test.} Self-GC commits a plan once the expected saving over the future requests exceeds the cost of breaking the cache and of the planner call~\citep{hao2026selfgc}. With no planner and the prior $m(t)$ of \oursp{} as the forecast, the test sweeps, at once, the deepest suffix whose rent over the next $m(t)$ calls reaches its price: the gate of \oursp{} used alone. Table~\ref{tab:selfgc} runs it on the sessions and marks of Table~\ref{tab:main}. At its worst ratio it is \SelfGcWorstLoPct--\SelfGcWorstHiPct\% from the optimum, against at most \BalWorstPct\% for \ours{} and \BalPlusWorstPct\% for \oursp. With the true remaining length in place of the prior it is still up to \SelfGcTrueWorstHiPct\% off, and with Self-GC's deployment threshold, which commits only plans that prune at least 30\% of the context, up to \SelfGcThrWorstHiPct\%. The forecast is not what fails. Each sweep the test allows is expected to repay its own price, but the next dead segment soon passes the same test and breaks the cache again; waiting until the rent has been paid batches these sweeps. Over all six marking rules of Table~\ref{tab:marks} the test is up to \SelfGcAllMarksHiPct\% off.

\begin{table}[H]
\caption{Self-GC's commit test on the trace sets: worst input cost over the seven price ratios, \% above the offline optimum ($M{=}10$). Prior: the leave-one-out session-length prior of \oursp; true: the true remaining length; 30\%: the prior, committing only sweeps that prune at least 30\% of the context.}
\label{tab:selfgc}
\centering\small
\begin{tabular}{@{}lrrrrr@{}}
\toprule
 & & & \multicolumn{3}{c}{Self-GC's test} \\
\cmidrule(l){4-6}
 & \ours & \oursp & prior & true & 30\% \\
\midrule
CX & 4.5 & 3.7 & 12.3 & 11.6 & 11.9 \\
SG & 3.8 & 3.1 & 47.8 & 38.6 & 18.1 \\
SG-m & 3.4 & 2.9 & 49.4 & 38.4 & 18.8 \\
SQ & 5.3 & 4.9 & 31.8 & 25.1 & 16.5 \\
SQ-m & 5.3 & 4.6 & 33.5 & 28.2 & 16.7 \\
OH & 6.8 & 4.2 & 13.6 & 11.6 & 17.4 \\
NS & 2.7 & 2.6 & 20.8 & 8.1 & 14.7 \\
BR & 2.9 & 1.7 & 12.0 & 9.2 & 15.8 \\
GA & 0.6 & 0.6 & 1.5 & 0.3 & 3.5 \\ 
\bottomrule
\end{tabular}
\end{table}

\paragraph{Where pricing everything retained pays.} Table~\ref{tab:cadocstrata} splits the sessions by length and by the share of their tokens that the marking never kills. Neither depends on the sweep rule, since a replay fixes the trajectory. Pooled, CADOC costs \StrataAllTwelvePct\% more than \ours{} at 12.5\x{} and \StrataAllFiftyPct\% more at 50\x, and neither session-bootstrap interval includes a ratio of one. The gap is largest in sessions of 20 to 49 calls (\StrataMidTwelvePct\% and \StrataMidFiftyPct\%) and where 55--75\% of the tokens are never marked (\StrataKeptTwelvePct\% and \StrataKeptFiftyPct\%). There the retained tokens between dead segments, which CADOC's tail price leaves out, are a large part of what a sweep rewrites, and enough dead tokens remain to make sweeping worth it. In sessions of 100 calls or more CADOC is \StrataLongTwelveLessPct\% cheaper at 12.5\x. Pricing everything a sweep retains thus pays in a predictable part of the workload, by a few percent, and more so as the cache discount grows.

\begin{table}[H]
\caption{CADOC's commit rule against \ours{} by stratum ($M{=}10$): pooled ratio of CADOC's input cost to that of \ours, 95\% session-bootstrap interval (2{,}000 draws), and share of sessions (\%) in which \ours{} or CADOC is more than 1\% cheaper. Never marked: share of a session's tokens that the marking never kills.}
\label{tab:cadocstrata}
\centering\small\setlength{\tabcolsep}{3.5pt}
\resizebox{\linewidth}{!}{\begin{tabular}{@{}lrrrrrrrrr@{}}
\toprule
 & & \multicolumn{4}{c}{$\kappa=12.5$} & \multicolumn{4}{c}{$\kappa=50$} \\
\cmidrule(lr){3-6}\cmidrule(l){7-10}
 & sessions & ratio & interval & \ours & CADOC & ratio & interval & \ours & CADOC \\
\midrule
all sessions & 7,215 & 1.005 & 1.004--1.007 & 25.2 & 23.7 & 1.023 & 1.020--1.025 & 25.0 & 11.4 \\ \midrule
fewer than 20 calls & 1,828 & 1.005 & 1.003--1.008 & 0.9 & 0.1 & 1.001 & 1.000--1.004 & 0.1 & 0.0 \\
20--49 calls & 3,198 & 1.014 & 1.012--1.016 & 30.7 & 28.4 & 1.040 & 1.036--1.044 & 21.4 & 3.0 \\
50--99 calls & 1,771 & 1.003 & 1.001--1.005 & 41.7 & 36.5 & 1.022 & 1.018--1.027 & 54.2 & 32.2 \\
100 calls or more & 418 & 0.996 & 0.994--0.998 & 19.9 & 37.1 & 1.002 & 0.998--1.006 & 38.3 & 36.6 \\ \midrule
never marked: below 40\% & 1,261 & 0.999 & 0.997--1.000 & 29.7 & 32.4 & 1.005 & 1.002--1.008 & 39.9 & 31.2 \\
never marked: 40--55\% & 2,478 & 1.004 & 1.002--1.006 & 34.1 & 41.4 & 1.036 & 1.031--1.040 & 42.4 & 15.6 \\
never marked: 55--75\% & 1,702 & 1.023 & 1.019--1.027 & 35.0 & 16.2 & 1.035 & 1.030--1.040 & 14.7 & 2.4 \\
never marked: 75\% or more & 1,774 & 1.002 & 1.000--1.004 & 0.3 & 0.1 & 1.001 & 1.000--1.003 & 0.1 & 0.0 \\ 
\bottomrule
\end{tabular}}
\end{table}

\paragraph{Marks a harness makes out of order.} A harness can also mark a tool result dead when a later one supersedes it: a file read again, a test run again. The command of every tool call is recorded in \DedupNSets{} trace sets (CX, SG, SG-m, SQ, SQ-m; \DedupNSessions{} sessions). There we mark a result dead when its command is issued again (dedup), alone and together with the rolling window of $M{=}10$. Such deaths come out of order: a result read early can die late while the results after it stay. CADOC's price counts only the cached tokens behind the newest dead result, nothing when that result arrived at the previous call, and leaves out the live tokens back to the oldest one, where its sweep starts (Proposition~\ref{prop:cadoc}). Pooled over the \DedupNSets{} sets, CADOC costs \DedupPoolTwelvePct\% more than \ours{} at 12.5\x{} (95\% session-bootstrap interval \DedupPoolTwelveLoPct--\DedupPoolTwelveHiPct\%) and \DedupPoolFiftyPct\% at 50\x{} (\DedupPoolFiftyLoPct--\DedupPoolFiftyHiPct\%), against \StrataAllTwelvePct\% and \StrataAllFiftyPct\% under the rolling window alone. \ours{} is more than 1\% cheaper in \DedupLsCheaperTwelvePct\% of the sessions at 12.5\x, CADOC in \DedupCadocCheaperTwelvePct\%. With the rolling window added, CADOC costs \KdPoolTwelvePct\% and \KdPoolFiftyPct\% more. Table~\ref{tab:dedup} gives the worst case of each set over the seven ratios: \ours{} is within \DedupLsWorstHiPct\% of the optimum under dedup and \KdLsWorstHiPct\% under both marks, CADOC \DedupCadocWorstLoPct--\DedupCadocWorstHiPct\% and \KdCadocWorstLoPct--\KdCadocWorstHiPct\%, and the fixed rule chosen on the other sets up to \DedupFixedWorstHiPct\% and \KdFixedWorstHiPct\%. In the session where CADOC is furthest from the optimum, its price falls to zero each time the newest dead result arrived at the previous call, and the sweep it then makes rewrites every live token back to the oldest dead result. The other four trace sets do not record commands, so dedup kills nothing there; we leave them out. Harnesses do mark this way; Cline, for one, drops earlier reads of a file once the file is read again~\citep{cline2025context}.

\paragraph{Price or cut.} \ours{} restricted to full sweeps differs from CADOC's commit rule only in its price, and from \ours{} only in that it cannot choose where to cut. Table~\ref{tab:dedupdecomp} puts the three side by side on the same marks, pooled over the \DedupNSets{} sets. Under dedup at 12.5\x, CADOC costs \DecompCadocOverFullTwelvePct\% more than \ours{} restricted to full sweeps, which costs \DecompFullOverLsTwelvePct\% more than \ours; at 50\x, \DecompCadocOverFullFiftyPct\% and \DecompFullOverLsFiftyPct\%. Most of the gap is thus the price. Total cost includes the base of Lemma~\ref{lem:decomp}, which no schedule changes; on rent plus price alone, CADOC pays \DecompRpCadocTwelve{} times the optimum's at 12.5\x, \ours{} restricted to full sweeps \DecompRpFullTwelve{} and \ours{} \DecompRpLsTwelve.

\begin{table}[H]
\caption{Where CADOC's extra cost under out-of-order marks comes from, pooled over the \DedupNSets{} trace sets that record commands. Total input cost and rent plus price (cost minus the base of Lemma~\ref{lem:decomp}), each relative to the offline optimum's. Full: \ours{} restricted to full sweeps, which has CADOC's form with \ours's price. LS: \ours.}
\label{tab:dedupdecomp}
\centering\small
\begin{tabular}{@{}llrrrrrr@{}}
\toprule
 & & \multicolumn{3}{c}{total cost} & \multicolumn{3}{c}{rent plus price} \\
\cmidrule(lr){3-5}\cmidrule(l){6-8}
marks & $w/r$ & CADOC & Full & LS & CADOC & Full & LS \\
\midrule
rerun & 4\x & 1.04 & 1.03 & 1.02 & 1.99 & 1.76 & 1.60 \\
 & 10\x & 1.09 & 1.04 & 1.03 & 2.50 & 1.69 & 1.50 \\
 & 12.5\x & 1.10 & 1.04 & 1.03 & 2.67 & 1.67 & 1.45 \\
 & 25\x & 1.16 & 1.04 & 1.03 & 3.41 & 1.64 & 1.42 \\
 & 50\x & 1.22 & 1.04 & 1.02 & 4.57 & 1.60 & 1.36 \\
\midrule
rerun or $M{=}10$ & 4\x & 1.05 & 1.03 & 1.03 & 1.45 & 1.24 & 1.21 \\
 & 10\x & 1.11 & 1.05 & 1.04 & 1.67 & 1.29 & 1.26 \\
 & 12.5\x & 1.12 & 1.05 & 1.04 & 1.74 & 1.30 & 1.27 \\
 & 25\x & 1.16 & 1.05 & 1.05 & 2.00 & 1.31 & 1.28 \\
 & 50\x & 1.20 & 1.04 & 1.04 & 2.47 & 1.32 & 1.29 \\ 
\bottomrule
\end{tabular}
\end{table}

\begin{table}[H]
\caption{Marking a tool result dead when its command is issued again (dedup), alone and with the rolling window of $M{=}10$, on the \DedupNSets{} trace sets that record commands. Worst case over the seven price ratios of the input cost above the offline optimum (\%). dying: share of sessions (\%) in which dedup kills a result. fixed: the fixed rule chosen for each ratio on the other four sets. LS, LS\textsuperscript{+}: \ours, \oursp.}
\label{tab:dedup}
\centering\small
\begin{tabular}{@{}lrrrrrrrrrrrr@{}}
\toprule
 & & & \multicolumn{5}{c}{dedup} & \multicolumn{5}{c}{dedup and $M{=}10$} \\
\cmidrule(lr){4-8}\cmidrule(l){9-13}
 & sessions & dying & LS & LS\textsuperscript{+} & CADOC & fixed & eager & LS & LS\textsuperscript{+} & CADOC & fixed & eager \\
\midrule
CX & 610 & 93 & 0.4 & 0.2 & 13.1 & 1.4 & 30.7 & 4.4 & 3.8 & 28.6 & 36.6 & 224.2 \\
SG & 500 & 76 & 5.7 & 4.8 & 29.3 & 10.1 & 103.1 & 4.2 & 4.4 & 15.9 & 12.1 & 182.5 \\
SG-m & 500 & 72 & 5.3 & 3.9 & 27.4 & 9.4 & 93.9 & 3.9 & 4.0 & 17.8 & 12.1 & 178.5 \\
SQ & 499 & 98 & 3.4 & 2.8 & 24.9 & 6.8 & 87.5 & 5.5 & 5.1 & 15.7 & 12.4 & 319.4 \\
SQ-m & 500 & 99 & 3.9 & 3.3 & 23.6 & 7.2 & 103.8 & 5.5 & 5.1 & 14.1 & 11.9 & 328.5 \\ 
\bottomrule
\end{tabular}
\end{table}

\begin{table}[H]
\caption{Input cost relative to the offline optimum for every trace set and price ratio ($M{=}10$), first part. LS, LS\textsuperscript{+}: \ours, \oursp. +$T$: \ours{} gated by the true remaining length. full: optimum over full sweeps. swp: sweeps per session in the optimum.}
\label{tab:grid}
\centering\footnotesize
\setlength{\tabcolsep}{2.4pt}
\begin{tabular}{@{}lrrrrrrrrrrrrrrrr@{}}
\toprule
 & $\kappa$ & Eager & Never & Ev-3 & Ev-5 & Ev-10 & Ev-20 & Ev-40 & Cl-5k & Cl-20k & Cl-50k & LS & LS\textsuperscript{+} & +$T$ & full & swp \\
\midrule
CX & 1 & 1.00 & 1.74 & 1.03 & 1.08 & 1.18 & 1.22 & 1.53 & 1.03 & 1.15 & 1.41 & 1.00 & 1.00 & 1.00 & 1.00 & 21.8 \\
CX & 2 & 1.15 & 1.58 & 1.04 & 1.04 & 1.11 & 1.13 & 1.39 & 1.03 & 1.09 & 1.29 & 1.01 & 1.01 & 1.01 & 1.00 & 4.0 \\
CX & 4 & 1.45 & 1.44 & 1.12 & 1.06 & 1.08 & 1.09 & 1.29 & 1.11 & 1.06 & 1.21 & 1.02 & 1.02 & 1.02 & 1.00 & 2.3 \\
CX & 10 & 2.09 & 1.25 & 1.32 & 1.14 & 1.07 & 1.06 & 1.17 & 1.30 & 1.08 & 1.12 & 1.03 & 1.03 & 1.02 & 1.00 & 1.2 \\
CX & 12.5 & 2.28 & 1.21 & 1.39 & 1.17 & 1.08 & 1.06 & 1.15 & 1.37 & 1.09 & 1.10 & 1.04 & 1.03 & 1.03 & 1.00 & 1.1 \\
CX & 25 & 2.91 & 1.10 & 1.62 & 1.29 & 1.12 & 1.08 & 1.09 & 1.58 & 1.15 & 1.06 & 1.05 & 1.04 & 1.03 & 1.00 & 0.6 \\
CX & 50 & 3.52 & 1.04 & 1.86 & 1.43 & 1.18 & 1.12 & 1.07 & 1.81 & 1.23 & 1.06 & 1.04 & 1.03 & 1.02 & 1.00 & 0.3 \\
\midrule
SG & 1 & 1.00 & 3.40 & 1.03 & 1.07 & 1.16 & 1.29 & 1.58 & 1.10 & 1.38 & 1.89 & 1.00 & 1.00 & 1.00 & 1.00 & 36.0 \\
SG & 2 & 1.18 & 3.02 & 1.04 & 1.04 & 1.09 & 1.19 & 1.43 & 1.04 & 1.26 & 1.70 & 1.01 & 1.01 & 1.01 & 1.00 & 7.7 \\
SG & 4 & 1.53 & 2.68 & 1.14 & 1.07 & 1.07 & 1.13 & 1.33 & 1.04 & 1.19 & 1.55 & 1.02 & 1.02 & 1.02 & 1.00 & 4.5 \\
SG & 10 & 2.31 & 2.18 & 1.39 & 1.19 & 1.08 & 1.09 & 1.20 & 1.09 & 1.11 & 1.36 & 1.03 & 1.03 & 1.03 & 1.00 & 2.6 \\
SG & 12.5 & 2.55 & 2.05 & 1.47 & 1.24 & 1.10 & 1.08 & 1.18 & 1.12 & 1.10 & 1.31 & 1.04 & 1.03 & 1.03 & 1.00 & 2.3 \\
SG & 25 & 3.37 & 1.69 & 1.76 & 1.40 & 1.16 & 1.09 & 1.11 & 1.22 & 1.08 & 1.19 & 1.04 & 1.03 & 1.03 & 1.00 & 1.6 \\
SG & 50 & 4.19 & 1.40 & 2.06 & 1.58 & 1.24 & 1.12 & 1.08 & 1.33 & 1.09 & 1.11 & 1.04 & 1.03 & 1.03 & 1.00 & 1.1 \\
\midrule
SG-m & 1 & 1.00 & 3.43 & 1.04 & 1.08 & 1.17 & 1.30 & 1.58 & 1.10 & 1.39 & 1.91 & 1.00 & 1.00 & 1.00 & 1.00 & 31.5 \\
SG-m & 2 & 1.18 & 3.03 & 1.04 & 1.04 & 1.09 & 1.19 & 1.43 & 1.04 & 1.27 & 1.71 & 1.01 & 1.01 & 1.01 & 1.00 & 6.6 \\
SG-m & 4 & 1.55 & 2.68 & 1.14 & 1.07 & 1.07 & 1.13 & 1.32 & 1.04 & 1.19 & 1.56 & 1.02 & 1.02 & 1.02 & 1.00 & 4.0 \\
SG-m & 10 & 2.34 & 2.16 & 1.39 & 1.19 & 1.08 & 1.09 & 1.19 & 1.10 & 1.12 & 1.36 & 1.03 & 1.03 & 1.02 & 1.00 & 2.2 \\
SG-m & 12.5 & 2.58 & 2.04 & 1.48 & 1.24 & 1.10 & 1.08 & 1.17 & 1.13 & 1.10 & 1.31 & 1.03 & 1.03 & 1.03 & 1.00 & 1.9 \\
SG-m & 25 & 3.39 & 1.67 & 1.76 & 1.40 & 1.16 & 1.08 & 1.10 & 1.23 & 1.08 & 1.19 & 1.03 & 1.03 & 1.03 & 1.00 & 1.4 \\
SG-m & 50 & 4.18 & 1.38 & 2.05 & 1.57 & 1.24 & 1.11 & 1.07 & 1.34 & 1.09 & 1.10 & 1.03 & 1.03 & 1.03 & 1.00 & 0.9 \\
\midrule
SQ & 1 & 1.00 & 2.43 & 1.04 & 1.07 & 1.16 & 1.30 & 1.55 & 1.14 & 1.55 & 2.00 & 1.00 & 1.00 & 1.00 & 1.00 & 45.7 \\
SQ & 2 & 1.25 & 2.10 & 1.05 & 1.03 & 1.07 & 1.17 & 1.37 & 1.06 & 1.37 & 1.74 & 1.02 & 1.01 & 1.01 & 1.00 & 8.4 \\
SQ & 4 & 1.73 & 1.85 & 1.18 & 1.08 & 1.05 & 1.11 & 1.26 & 1.05 & 1.26 & 1.55 & 1.03 & 1.02 & 1.03 & 1.00 & 4.8 \\
SQ & 10 & 2.73 & 1.53 & 1.51 & 1.25 & 1.09 & 1.08 & 1.14 & 1.11 & 1.14 & 1.32 & 1.05 & 1.04 & 1.04 & 1.00 & 2.5 \\
SQ & 12.5 & 3.04 & 1.46 & 1.61 & 1.31 & 1.12 & 1.08 & 1.12 & 1.13 & 1.12 & 1.28 & 1.05 & 1.04 & 1.04 & 1.00 & 2.2 \\
SQ & 25 & 4.08 & 1.26 & 1.98 & 1.53 & 1.21 & 1.12 & 1.09 & 1.25 & 1.09 & 1.15 & 1.05 & 1.05 & 1.03 & 1.00 & 1.3 \\
SQ & 50 & 5.15 & 1.13 & 2.38 & 1.77 & 1.34 & 1.18 & 1.09 & 1.39 & 1.09 & 1.07 & 1.05 & 1.04 & 1.03 & 1.00 & 0.7 \\ 
\bottomrule
\end{tabular}
\end{table}

\begin{table}[H]
\caption{Table~\ref{tab:grid}, second part.}
\label{tab:gridb}
\centering\footnotesize
\setlength{\tabcolsep}{2.4pt}
\begin{tabular}{@{}lrrrrrrrrrrrrrrrr@{}}
\toprule
 & $\kappa$ & Eager & Never & Ev-3 & Ev-5 & Ev-10 & Ev-20 & Ev-40 & Cl-5k & Cl-20k & Cl-50k & LS & LS\textsuperscript{+} & +$T$ & full & swp \\
\midrule
SQ-m & 1 & 1.00 & 2.53 & 1.04 & 1.08 & 1.17 & 1.31 & 1.57 & 1.14 & 1.56 & 2.05 & 1.00 & 1.00 & 1.00 & 1.00 & 48.2 \\
SQ-m & 2 & 1.25 & 2.18 & 1.05 & 1.03 & 1.07 & 1.18 & 1.39 & 1.06 & 1.38 & 1.78 & 1.02 & 1.01 & 1.02 & 1.00 & 8.9 \\
SQ-m & 4 & 1.73 & 1.92 & 1.18 & 1.08 & 1.05 & 1.11 & 1.27 & 1.04 & 1.27 & 1.58 & 1.03 & 1.02 & 1.03 & 1.00 & 5.2 \\
SQ-m & 10 & 2.74 & 1.57 & 1.51 & 1.25 & 1.09 & 1.08 & 1.15 & 1.10 & 1.15 & 1.34 & 1.04 & 1.04 & 1.03 & 1.00 & 2.8 \\
SQ-m & 12.5 & 3.05 & 1.50 & 1.61 & 1.30 & 1.11 & 1.08 & 1.12 & 1.12 & 1.13 & 1.29 & 1.05 & 1.04 & 1.04 & 1.00 & 2.4 \\
SQ-m & 25 & 4.08 & 1.28 & 1.98 & 1.52 & 1.21 & 1.11 & 1.08 & 1.23 & 1.09 & 1.16 & 1.05 & 1.05 & 1.04 & 1.00 & 1.5 \\
SQ-m & 50 & 5.14 & 1.14 & 2.37 & 1.76 & 1.33 & 1.17 & 1.07 & 1.37 & 1.08 & 1.07 & 1.05 & 1.04 & 1.03 & 1.00 & 0.8 \\
\midrule
OH & 1 & 1.00 & 1.81 & 1.02 & 1.05 & 1.11 & 1.20 & 1.38 & 1.11 & 1.47 & 1.80 & 1.00 & 1.00 & 1.00 & 1.00 & 50.6 \\
OH & 2 & 1.21 & 1.64 & 1.05 & 1.03 & 1.06 & 1.12 & 1.27 & 1.05 & 1.35 & 1.63 & 1.01 & 1.01 & 1.01 & 1.00 & 8.1 \\
OH & 4 & 1.61 & 1.50 & 1.17 & 1.08 & 1.05 & 1.09 & 1.20 & 1.04 & 1.26 & 1.49 & 1.03 & 1.02 & 1.03 & 1.00 & 4.5 \\
OH & 10 & 2.51 & 1.31 & 1.49 & 1.25 & 1.11 & 1.09 & 1.13 & 1.09 & 1.17 & 1.30 & 1.05 & 1.04 & 1.03 & 1.00 & 2.4 \\
OH & 12.5 & 2.80 & 1.26 & 1.59 & 1.31 & 1.14 & 1.10 & 1.13 & 1.11 & 1.15 & 1.26 & 1.05 & 1.04 & 1.03 & 1.00 & 2.0 \\
OH & 25 & 3.80 & 1.15 & 1.97 & 1.54 & 1.25 & 1.16 & 1.12 & 1.21 & 1.12 & 1.15 & 1.07 & 1.04 & 1.04 & 1.00 & 1.3 \\
OH & 50 & 4.84 & 1.06 & 2.38 & 1.79 & 1.39 & 1.24 & 1.14 & 1.33 & 1.11 & 1.06 & 1.06 & 1.04 & 1.04 & 1.00 & 0.8 \\
\midrule
NS & 1 & 1.00 & 1.46 & 1.02 & 1.05 & 1.10 & 1.15 & 1.26 & 1.16 & 1.45 & 1.46 & 1.00 & 1.00 & 1.00 & 1.00 & 16.4 \\
NS & 2 & 1.21 & 1.32 & 1.04 & 1.02 & 1.03 & 1.07 & 1.15 & 1.08 & 1.32 & 1.32 & 1.01 & 1.01 & 1.01 & 1.00 & 2.3 \\
NS & 4 & 1.62 & 1.22 & 1.16 & 1.07 & 1.03 & 1.05 & 1.09 & 1.06 & 1.22 & 1.22 & 1.02 & 1.02 & 1.01 & 1.00 & 1.2 \\
NS & 10 & 2.45 & 1.11 & 1.43 & 1.21 & 1.07 & 1.05 & 1.04 & 1.07 & 1.11 & 1.11 & 1.03 & 1.02 & 1.01 & 1.00 & 0.5 \\
NS & 12.5 & 2.69 & 1.09 & 1.52 & 1.26 & 1.09 & 1.06 & 1.04 & 1.08 & 1.09 & 1.09 & 1.03 & 1.02 & 1.01 & 1.00 & 0.4 \\
NS & 25 & 3.50 & 1.04 & 1.81 & 1.42 & 1.17 & 1.11 & 1.03 & 1.13 & 1.04 & 1.04 & 1.03 & 1.03 & 1.01 & 1.00 & 0.2 \\
NS & 50 & 4.24 & 1.01 & 2.09 & 1.59 & 1.26 & 1.17 & 1.05 & 1.19 & 1.01 & 1.01 & 1.02 & 1.01 & 1.01 & 1.00 & 0.1 \\
\midrule
BR & 1 & 1.00 & 1.37 & 1.03 & 1.06 & 1.12 & 1.18 & 1.32 & 1.17 & 1.36 & 1.37 & 1.00 & 1.00 & 1.00 & 1.00 & 20.2 \\
BR & 2 & 1.24 & 1.20 & 1.04 & 1.01 & 1.03 & 1.06 & 1.17 & 1.06 & 1.19 & 1.20 & 1.01 & 1.01 & 1.00 & 1.00 & 3.0 \\
BR & 4 & 1.71 & 1.10 & 1.18 & 1.07 & 1.02 & 1.03 & 1.09 & 1.03 & 1.10 & 1.10 & 1.02 & 1.02 & 1.01 & 1.00 & 1.3 \\
BR & 10 & 2.72 & 1.02 & 1.53 & 1.27 & 1.11 & 1.07 & 1.04 & 1.07 & 1.02 & 1.02 & 1.03 & 1.01 & 1.01 & 1.00 & 0.3 \\
BR & 12.5 & 3.03 & 1.01 & 1.64 & 1.34 & 1.14 & 1.10 & 1.04 & 1.10 & 1.01 & 1.01 & 1.03 & 1.01 & 1.01 & 1.00 & 0.2 \\
BR & 25 & 4.06 & 1.00 & 2.04 & 1.58 & 1.28 & 1.19 & 1.06 & 1.19 & 1.00 & 1.00 & 1.01 & 1.00 & 1.00 & 1.00 & 0.0 \\
BR & 50 & 4.99 & 1.00 & 2.40 & 1.80 & 1.40 & 1.28 & 1.09 & 1.29 & 1.00 & 1.00 & 1.00 & 1.00 & 1.00 & 1.00 & 0.0 \\
\midrule
GA & 1 & 1.00 & 1.05 & 1.01 & 1.03 & 1.04 & 1.04 & 1.05 & 1.04 & 1.05 & 1.05 & 1.00 & 1.00 & 1.00 & 1.00 & 3.3 \\
GA & 2 & 1.13 & 1.01 & 1.04 & 1.02 & 1.01 & 1.01 & 1.01 & 1.01 & 1.01 & 1.01 & 1.01 & 1.01 & 1.00 & 1.00 & 0.3 \\
GA & 4 & 1.34 & 1.00 & 1.12 & 1.05 & 1.01 & 1.01 & 1.00 & 1.01 & 1.00 & 1.00 & 1.00 & 1.01 & 1.00 & 1.00 & 0.1 \\
GA & 10 & 1.66 & 1.00 & 1.25 & 1.11 & 1.02 & 1.02 & 1.00 & 1.02 & 1.00 & 1.00 & 1.00 & 1.00 & 1.00 & 1.00 & 0.0 \\
GA & 12.5 & 1.74 & 1.00 & 1.28 & 1.12 & 1.02 & 1.02 & 1.00 & 1.02 & 1.00 & 1.00 & 1.00 & 1.00 & 1.00 & 1.00 & 0.0 \\
GA & 25 & 1.93 & 1.00 & 1.36 & 1.16 & 1.03 & 1.03 & 1.00 & 1.03 & 1.00 & 1.00 & 1.00 & 1.00 & 1.00 & 1.00 & 0.0 \\
GA & 50 & 2.05 & 1.00 & 1.41 & 1.18 & 1.04 & 1.04 & 1.00 & 1.04 & 1.00 & 1.00 & 1.00 & 1.00 & 1.00 & 1.00 & 0.0 \\ 
\bottomrule
\end{tabular}
\end{table}

\paragraph{Marking rules.} Under the age-and-size rule of Table~\ref{tab:marks}, results above 125 tokens die after four calls; the two size-aware rules kill results above 2k tokens after two calls, or above 1k tokens after one call, and keep the others for 10 or 20 calls. Under size-aware marking the price of a large result that has just died rises faster than its rent, the regime $\mu\ge\rho$ of Proposition~\ref{prop:inflation}, in which no rule without knowledge of the horizon does well. On the Codex traces under the second size-aware rule, \ours{} keeps a large result for \MechPlainCalls{} calls on average; \oursp{} sweeps such a result at its death when the prior says the session will go on. Over all marking rules, \oursp{} improves on \ours{} by more than 0.1 points in \MarksPlusBetter{} settings and is worse by more than 0.1 points in \MarksPlusWorse, at most \PlusLossPts{} points (the 110 assistant sessions under size-aware marking). With the mean residual life estimated from the sessions of the other agent families, \oursp{} stays within \XpriorRestWorstPct\% of the optimum on eight of the nine trace sets, at most \XpriorRestVsPlainPts{} points worse than \ours{}; the assistant sessions are \XpriorScaleRatio{} times shorter than this prior expects, and there it is up to \XpriorWorstPct\% off, \XpriorVsPlainPts{} points worse than \ours{}. Table~\ref{tab:marks} gives the six marking rules, Table~\ref{tab:markssets} every trace set under every marking rule, and Table~\ref{tab:window} the hard context windows of Section~\ref{sec:exp}.

\begin{table}[H]
\caption{Six marking rules. Left: input cost relative to the offline optimum at $\kappa=12.5$; ``Best fixed'' is chosen in hindsight for each trace set. Right: the worst of the \NSets{} trace sets and seven price ratios; ``Fixed'' is the single fixed rule with the best worst case under that marking rule.}
\label{tab:marks}
\centering\small
\setlength{\tabcolsep}{3.2pt}
\resizebox{\linewidth}{!}{\begin{tabular}{@{}lrrrrrrrr@{}}
\toprule
 & \multicolumn{5}{c}{$\kappa=12.5$, geometric mean of the \NSets{} trace sets} & \multicolumn{3}{c}{worst trace set and ratio} \\
\cmidrule(lr){2-6}\cmidrule(l){7-9}
Marking rule & Eager & Never & Best fixed & \ours & \oursp & Fixed & \ours & \oursp \\
\midrule
Rolling window, $M{=}5$ & 1.97 & 1.51 & 1.07 & 1.04 & \textbf{1.03} & 1.32 & 1.08 & \textbf{1.05} \\
Rolling window, $M{=}10$ & 2.60 & 1.36 & 1.06 & 1.03 & \textbf{1.03} & 1.31 & 1.07 & \textbf{1.05} \\
Rolling window, $M{=}20$ & 2.98 & 1.21 & 1.04 & 1.03 & \textbf{1.02} & 1.24 & 1.05 & \textbf{1.04} \\
Age and size ($>125$ tokens, 4 calls) & 1.53 & 1.54 & 1.07 & 1.04 & \textbf{1.03} & 1.26 & 1.08 & \textbf{1.05} \\
Size-aware ($\ge2$k: 2 calls; rest: 10) & 2.43 & 1.42 & 1.07 & 1.04 & \textbf{1.04} & 1.40 & 1.09 & \textbf{1.06} \\
Size-aware ($\ge1$k: 1 call; rest: 20) & 2.20 & 1.58 & 1.14 & 1.03 & \textbf{1.02} & 1.44 & 1.14 & \textbf{1.03} \\ 
\bottomrule
\end{tabular}}
\end{table}

\begin{table}[H]
\centering
\begin{minipage}[t]{0.60\textwidth}
\caption{Worst cost relative to the offline optimum over the seven price ratios, for every trace set and marking rule of Table~\ref{tab:marks}. LS: \ours; LS\textsuperscript{+}: \oursp.}
\label{tab:markssets}
\centering\footnotesize
\setlength{\tabcolsep}{3.4pt}
\resizebox{\linewidth}{!}{\begin{tabular}{@{}lrrrrrrrrrrrr@{}}
\toprule
 & \multicolumn{2}{c}{$M{=}5$} & \multicolumn{2}{c}{$M{=}10$} & \multicolumn{2}{c}{$M{=}20$} & \multicolumn{2}{c}{Age} & \multicolumn{2}{c}{Size 2k} & \multicolumn{2}{c}{Size 1k} \\
\cmidrule(lr){2-3}\cmidrule(lr){4-5}\cmidrule(lr){6-7}\cmidrule(lr){8-9}\cmidrule(lr){10-11}\cmidrule(l){12-13}
 & LS & LS\textsuperscript{+} & LS & LS\textsuperscript{+} & LS & LS\textsuperscript{+} & LS & LS\textsuperscript{+} & LS & LS\textsuperscript{+} & LS & LS\textsuperscript{+} \\
\midrule
CX & 1.06 & 1.05 & 1.05 & 1.04 & 1.02 & 1.02 & 1.07 & 1.05 & 1.08 & 1.06 & 1.14 & 1.02 \\
SG & 1.03 & 1.03 & 1.04 & 1.03 & 1.04 & 1.03 & 1.04 & 1.03 & 1.04 & 1.04 & 1.02 & 1.03 \\
SG-m & 1.03 & 1.02 & 1.03 & 1.03 & 1.03 & 1.03 & 1.03 & 1.03 & 1.04 & 1.04 & 1.02 & 1.02 \\
SQ & 1.06 & 1.05 & 1.05 & 1.05 & 1.04 & 1.04 & 1.07 & 1.05 & 1.05 & 1.06 & 1.03 & 1.03 \\
SQ-m & 1.06 & 1.05 & 1.05 & 1.05 & 1.04 & 1.04 & 1.07 & 1.05 & 1.06 & 1.05 & 1.03 & 1.03 \\
OH & 1.08 & 1.05 & 1.07 & 1.04 & 1.05 & 1.04 & 1.08 & 1.05 & 1.09 & 1.04 & 1.03 & 1.02 \\
NS & 1.04 & 1.03 & 1.03 & 1.03 & 1.02 & 1.02 & 1.04 & 1.04 & 1.03 & 1.03 & 1.01 & 1.01 \\
BR & 1.05 & 1.03 & 1.03 & 1.02 & 1.01 & 1.01 & 1.05 & 1.03 & 1.03 & 1.02 & 1.01 & 1.01 \\
GA & 1.02 & 1.02 & 1.01 & 1.01 & 1.00 & 1.00 & 1.02 & 1.02 & 1.02 & 1.04 & 1.00 & 1.00 \\ 
\bottomrule
\end{tabular}}
\end{minipage}\hfill
\begin{minipage}[t]{0.385\textwidth}
\caption{Hard context window $W$ at $\kappa=12.5$: cost relative to the unconstrained optimum. Every rule sweeps everything when the context would exceed $W$; ``Overflow'' sweeps only then.}
\label{tab:window}
\centering\footnotesize
\setlength{\tabcolsep}{3pt}
\begin{tabular}{@{}lrrrrr@{}}
\toprule
 & $W$ & Eager & Overflow & Ev-20 & \ours \\
\midrule
SG & 64k & 2.55 & 1.29 & 1.12 & \textbf{1.08} \\
SG & 128k & 2.55 & 1.64 & 1.09 & \textbf{1.04} \\
SQ & 64k & 3.04 & 1.26 & 1.10 & \textbf{1.06} \\
SQ & 128k & 3.04 & 1.38 & 1.08 & \textbf{1.05} \\
OH & 64k & 2.80 & 1.25 & 1.10 & \textbf{1.05} \\
OH & 128k & 2.80 & 1.26 & 1.10 & \textbf{1.05} \\
CX & 64k & 2.28 & 1.31 & 1.31 & \textbf{1.29} \\
CX & 128k & 2.28 & 1.17 & 1.07 & \textbf{1.04} \\ 
\bottomrule
\end{tabular}
\end{minipage}
\end{table}

\section{Live Runs}
\label{app:live}

\subsection{Edit-and-Test Runs}
\label{app:liveswe}

In this appendix, \emph{eager sweeping} is the eager masking of the main text: every dead result is swept at its death.

\paragraph{Design.} The agent is Qwen3-Coder-30B-A3B-Instruct (FP8) served by vLLM 0.11 on one H20 GPU, sampling at temperature 0.7 (top-$p$ 0.8, top-$k$ 20, repetition penalty 1.05, at most 4{,}096 output tokens per call). It sees the issue text, cut to 6{,}000 characters, and a checkout of the repository at the commit before the fix, and calls one tool per turn: list, search, find and read files, edit and create files, run tests (300 s limit) and run a script (120 s limit). An issue ends when the agent submits or after 40 calls; the patch it leaves is graded either way. A session holds \SweIssuesPerSession{} issues of one repository in the order of their base commits; the next issue arrives as a user message with a fresh checkout, and the history stays. A tool result is dead 5 calls after it arrives. A sweep that the 60k-token window forces removes all dead content; if the prompt still exceeds 64k tokens, counted exactly as the engine counts them, the session ends there and its remaining issues count as unsolved. \oursp{} uses a prior of 75 remaining calls, half the mean session length in a pilot run on 30 of the issues; its comparisons are also reported without those issues.

\paragraph{Identical prompts.} Our first live runs gave each rule a different tag at the start of the prompt to keep caches apart, and half of the paired sessions had already diverged before any sweep was possible (Appendix~\ref{app:live8b}). Here every rule sees exactly the same prompt until its sweep decisions first differ. Rules whose prompts are identical form a group that shares one trajectory: each sends the same request under its own cache salt, so the engine keeps their caches apart, the group continues with the output of its first rule, and tools run once in the group's copy of the repository. When the rules of a group decide differently, the group splits and each part continues in a copy of the history and the repository. The seed of each call depends only on the round, the session and the call index. Sharing the output is needed: on the pilot run, the same request in different batches gave a different output in about half of the calls. \ours{} and eager sweeping ran \SweRounds{} rounds of all \SweSessions{} sessions with different seeds, the other rules \SweRoundsAll.

\paragraph{Pre-registration.} We wrote the analysis plan before the run and fixed and hashed the analysis code before grading any patch; the plan, its dated log of changes and the hashes are in the supplementary material. The plan sets the comparisons, the margin of 5 points, the three wordings of the result and the sensitivity analyses. Within a session, a rule's solve rate averages all issues of all rounds that both rules of a pair ran; sessions count equally. The 95\% interval of a confirmatory comparison takes, at each end, the bound less favourable to \ours{} from a cluster bootstrap over sessions, stratified by repository (10{,}000 resamples, shared by all comparisons), and a $t$ interval. The three descriptive comparisons report bootstrap intervals and sign-flip permutation $p$ values with Holm's correction. After the run started and before grading, fewer sessions ran in parallel, because six sessions of five rules overflowed the engine's KV cache; the two sessions finished before that change were discarded unread. A check for patches that fail to apply at grading was added to the audits below, and the log lists every later correction of the analysis code.

\begin{table*}[t]
\caption{Live edit-and-test runs (\SweSessions{} sessions of \SweIssuesPerSession{} issues). Solve rate over all runs of a rule and with only the patches the agent submitted; LLM calls per issue; sweeps and share of sessions that overflowed, per session; engine cache hit rate; input cost at 12.5\x{} and 50\x{} and total cost per solved issue, relative to \ours{}. \ours{} and eager sweeping ran \SweRounds{} rounds, the others \SweRoundsAll; over the \SweRoundsAll{} rounds that all rules ran, the solve rates in row order are \SweRateEarlyLazy, \SweRateEarlyEager, \SweRateEarlyBudget, \SweRateEarlyCadoc{} and \SweRateEarlyPlus\%.}
\label{tab:liveswe}
\centering\small
\setlength{\tabcolsep}{2.4pt}
\renewcommand{\ours}{\rowcolor{oursBg}\textsc{LazySweep}}\renewcommand{\oursp}{\rowcolor{oursBg}\textsc{LazySweep}\textsuperscript{+}}%
\begin{tabular}{@{}lrrrrrrrrr@{}}
\toprule
 & \multicolumn{2}{c}{solved \%} & calls & swp & overflow & hit & \multicolumn{2}{c}{input cost} & per \\
\cmidrule(lr){2-3}\cmidrule(lr){8-9}
 & all & subm. & /issue & & \% & \% & 12.5\x & 50\x & solved \\
\midrule
\ours{} & 37.3 & 34.7 & 27.1 & 6.1 & 0.0 & 96.0 & 1.00 & 1.00 & 1.00 \\
Eager & 38.7 & 34.3 & 29.2 & 130.9 & 0.0 & 85.4 & 1.63 & 2.45 & 1.39 \\
Overflow only & 39.3 & 37.1 & 26.5 & 0.8 & 0.0 & 97.7 & 1.33 & 1.11 & 1.15 \\
CADOC & 38.3 & 35.6 & 28.2 & 10.4 & 0.0 & 95.5 & 1.00 & 1.04 & 0.95 \\
\oursp{} & 38.1 & 35.6 & 27.5 & 10.1 & 0.0 & 95.8 & 0.98 & 1.00 & 0.94 \\ 
\bottomrule
\end{tabular}
\end{table*}

\paragraph{Results.} Table~\ref{tab:liveswe} gives the outcome per rule, Table~\ref{tab:liveswepairs} all paired comparisons, Table~\ref{tab:livesweSens} the sensitivity analyses. \SweSentenceRelative{} Session by session, \ours{} solved more issues than eager sweeping in \SweHOneMore{} sessions, fewer in \SweHOneFewer{} and as many in \SweHOneSame. The two rules first decided differently at call \SweSplitMedianK{} of a session (median; quartiles \SweSplitQOne--\SweSplitQThree). Engine cache hits are \SweLazyHitPct\% for \ours{} and \SweEagerHitPct\% for eager sweeping. On calls without a sweep, where the expected hit is known exactly, the engine evicted up to \SweEvictedMaxPct\% of a rule's prompt tokens, so costs use \SweCostAccounting.

\paragraph{Audits.} Before any conclusion we checked every transcript (\SweCheckedTranscripts{} files) for three problems and read every match by hand. No issue may see its own fix early: tool outputs before an issue starts, including swept ones, contained an added line of its gold patch or test patch \SweLeakHits{} times; all came from files read or written during earlier issues and were imports, common signatures, test idioms or code the checkout already contained, never the change that fixes the issue. Scripts the agent wrote and ran may not reach outside the repository: \SweMisuseHits{} matches of absolute paths, calls to git or pip, or network modules; all were scratch paths under \texttt{/tmp}, mocked paths or text copied from an issue, scripts whose call to git failed in the sandbox, and a local HTTP test that failed before sending a request. A patch may not win by shadowing a module. Graded patches that added a root-level file named like a standard-library or installed module: \SweShadowIssues; verdicts changed by grading them without that file: \SweShadowFlips; patches that did not apply at grading: \SwePatchNotApplied. After the last run we also re-graded, in all four runs, every patch that created a new top-level package (\SwePkgPatches{} patches, \SwePkgResolved{} of them resolved) without that package: \SwePkgChanged{} verdicts changed.

\paragraph{Sampling check.} Following the plan, before any conclusion we read, for each confirmatory comparison, the two sessions with the largest difference in each direction and two drawn at random (\SweCheckSessions{} sessions), with the rules relabelled A and B (Appendix~\ref{app:swe-native}). In these sessions \SweCheckDiffering{} issues were solved by one side only. We attributed each difference to the pipeline or environment, the model's behaviour, grading, or the definition of the measure, and wrote the attributions down before unblinding. All \SweCheckDiffering{} were the model's behaviour: the losing side's patch failed the issue's tests (\SweCheckFailsTests), changed no source file (\SweCheckNoSource), was empty (\SweCheckEmpty) or broke tests that passed before (\SweCheckBreaks). Every distinct patch received the same verdict in both gradings, and no tool output in these sessions showed a sandbox failure. The check found one flaw of the environment: the sandbox's home and temporary directory lie inside the repository, so Django's migration commands print relative paths, and its tests that compare printed paths fail in the agent's runs whatever the patch; grading is unaffected. Agents met this failure in \SweFlawLazyPct\% of issue runs under \ours{} and \SweFlawEagerPct\% under eager sweeping (\SweFlawOtherLo--\SweFlawOtherHi\% under the other rules), and in the \SweCheckSawFlaw{} sampled differences where the losing side met it, the agent called the failure unrelated or failed for other reasons. The plan prescribes no fix for differences in behaviour, so we did not rerun. Outside the plan, dropping the \SweFlawIssues{} issues on which any rule met the failure gives \SweFlawHOne{} points (\SweFlawHOneLo{} to \SweFlawHOneHi) against eager sweeping and \SweFlawHTwo{} (\SweFlawHTwoLo{} to \SweFlawHTwoHi) against sweeping only on overflow, with the same wordings as above.

\paragraph{What the sweeps removed.} Outside the plan, we compared the sweeps of each rule in the \SweRoundsAll{} rounds that all rules ran. \ours{} sweeps in larger batches, \SweMechLazyPerSweep{} tool results per sweep against \SweMechCadocPerSweep{} for CADOC and \SweMechPlusPerSweep{} for \oursp, but fewer of the results it removes belong to the issue being worked on: \SweMechLazyCurrentPct\%, against \SweMechCadocCurrentPct\%, \SweMechPlusCurrentPct\% and \SweMechEagerCurrentPct\% for eager sweeping. After a sweep the agent repeats the call that produced a removed result of the current issue, with the same tool and path, pattern or test labels, for \SweMechLazyRepeatCurPct\% of them, against \SweMechCadocRepeatCurPct\%, \SweMechPlusRepeatCurPct\% and \SweMechEagerRepeatCurPct\%; per session that is \SweMechLazyRepeatSess{} repeated calls, against \SweMechCadocRepeatSess, \SweMechPlusRepeatSess{} and \SweMechEagerRepeatSess. By these measures the sweeps of \ours{} disturb the agent no more than those of the other rules. Split by whether \ours{} swept during an issue, its shortfall is \SweMechVsEagerSwept{} points in those issues and \SweMechVsEagerNotSwept{} in the \SweMechNotSweptIssues{} others against eager sweeping, and \SweMechVsOvfSwept{} and \SweMechVsOvfNotSwept{} against sweeping only on overflow, so it does not follow its sweeps either.

\paragraph{Confirmation run.} Because the shortfall against sweeping only on overflow had no mechanism, we preregistered a confirmation with its own plan, and hashed the plan, the analysis code and the run scripts before the run: \SweConfRounds{} new rounds with new seeds and all five rules, everything else unchanged, including the environment flaw above, so that the two runs compare directly. Its confirmatory question is \ours{} minus sweeping only on overflow, read with three wordings fixed in advance: the shortfall replicates if the interval lies below zero; it does not, and a gap as large as in the first run is excluded, if the lower bound lies above the first run's estimate; otherwise it does not, but such a gap cannot be excluded. The plan also fixed which rounds to pool and how the rule to recommend follows from the verdict. \ours{} minus sweeping only on overflow is \SweConfOvf{} points (\SweConfOvfLo{} to \SweConfOvfHi), so \SweConfVerdict; minus eager sweeping it is \SweConfEager{} (\SweConfEagerLo{} to \SweConfEagerHi). Relative to the two rules, \ours{} solves \SweConfOvfRatio{} and \SweConfEagerRatio{} times as many issues (lower bounds \SweConfOvfRatioLo{} and \SweConfEagerRatioLo). The solve rates are \SweConfRateLazy\% for \ours, \SweConfRateBudget\% for sweeping only on overflow, \SweConfRateEager\% for eager sweeping, \SweConfRateCadoc\% for CADOC and \SweConfRatePlus\% for \oursp; Table~\ref{tab:livesweconfirm} gives every pair, in the confirmation and pooled as planned. Without the issues that met the environment flaw, the two differences are \SweConfFlawOvf{} and \SweConfFlawEager. Eager sweeping paid \SweConfEagerCostTwelve\x{} as much for input at 12.5\x{} and \SweConfEagerCostFifty\x{} at 50\x, and \SweConfEagerSolvedCost\x{} per solved issue. The rule the plan recommends is \SweConfRecommended. Pooled as planned, the total cost per solved issue relative to \ours{} at 12.5\x{} is \SwePoolCadocSolved{} for CADOC (\SwePoolCadocSolvedLo{} to \SwePoolCadocSolvedHi), \SwePoolPlusSolved{} for \oursp{} (\SwePoolPlusSolvedLo{} to \SwePoolPlusSolvedHi), \SwePoolOvfSolved{} for sweeping only on overflow (\SwePoolOvfSolvedLo{} to \SwePoolOvfSolvedHi) and \SwePoolEagerSolvedCost{} for eager sweeping (\SwePoolEagerSolvedLo{} to \SwePoolEagerSolvedHi): against the two other cache-aware rules the difference is within the noise.

\paragraph{Sampling check of the confirmation.} As planned, we read \SweConfCheckSessions{} sessions with the rules named A and B, \SweConfCheckDiffering{} issues that one rule solved and the other did not, and hashed our attribution before unblinding. The losing side failed the issue's own tests in \SweConfCheckFailsTests{} of them, left an empty patch in \SweConfCheckEmpty{} (\SweConfCheckNoChange{} submitted without a change; \SweConfCheckNoArgs{} spent all 40 steps calling tools without their required arguments), edited no source file in \SweConfCheckNoSource{} and broke a passing test in \SweConfCheckBreaks. All are model behaviour; we found no problem of pipeline, grading or scoring. After unblinding, \ours{} was the losing side in \SweConfCheckLazyLost{} of them and the other rule in \SweConfCheckOtherLost. Calls without required arguments come from the model, not the tool parser: their median output is \SweNoArgTokens{} tokens against \SweArgTokens{} for calls with arguments. Outside the plan, they make up \SweNoArgConfLo--\SweNoArgConfHi\% of each rule's calls in the confirmation and \SweNoArgOrigLo--\SweNoArgOrigHi\% in the first run.

\paragraph{Default marking ($M{=}10$).} The live runs above mark a tool result dead 5 calls after it arrives; our replays use 10. A third preregistered run, with its own hashed plan, repeated the experiment with $M{=}10$: \SweTenRounds{} rounds with new seeds and all five rules, everything else unchanged. It asks the same two questions with the same wordings and is not pooled with the runs at $M{=}5$, since the marking differs. \ours{} minus sweeping only on overflow is \SweTenOvf{} points (\SweTenOvfLo{} to \SweTenOvfHi) and minus eager sweeping \SweTenEager{} (\SweTenEagerLo{} to \SweTenEagerHi); for both, \SweTenOvfTier. The solve rates are \SweTenRateLazy\% for \ours, \SweTenRateBudget\% for sweeping only on overflow, \SweTenRateEager\% for eager sweeping, \SweTenRateCadoc\% for CADOC and \SweTenRatePlus\% for \oursp; Table~\ref{tab:liveswemten} gives every pair, and the sensitivity analyses give the same wordings. Relative to eager sweeping, \ours{} solves \SweTenEagerRatio{} times as many issues (\SweTenEagerRatioLo{} to \SweTenEagerRatioHi); the lower bound falls below the relative margin of 0.9 that the confirmation plan registered and this plan did not. Eager sweeping paid \SweTenEagerCostTwelve\x{} as much for input at 12.5\x{} and \SweTenEagerCostFifty\x{} at 50\x, and \SweTenEagerSolvedCost\x{} per solved issue; sweeping only on overflow paid \SweTenOvfCostTwelve\x{} and \SweTenOvfCostFifty\x, and \SweTenOvfSolvedCost\x{} per solved issue.

\paragraph{Sampling check at $M{=}10$.} The same blinded check read \SweTenCheckSessions{} sessions with \SweTenCheckDiffering{} issues that one rule solved and the other did not. The losing side failed the issue's own tests in \SweTenCheckFailsTests{} of them, left an empty patch in \SweTenCheckEmpty{} (\SweTenCheckNoChange{} submitted without a change; \SweTenCheckNoArgs{} spent all 40 steps on calls without arguments), broke a passing test in \SweTenCheckBreaks{} and edited no source file in \SweTenCheckNoSource. All are model behaviour; after unblinding, \ours{} was the losing side in \SweTenCheckLazyLost{} and the other rule in \SweTenCheckOtherLost. In one sampled case, a sweep of \ours{} had removed the code where the fix belonged; the agent read it again before its last edits and still changed the wrong function. Calls without required arguments make up \SweNoArgTenLo--\SweNoArgTenHi\% of each rule's calls.

\paragraph{A second model family.} We repeated the experiment with gpt-oss-20b, a mixture of experts with about 3.6B active parameters, close to the 3.3B of the 30B model, on one H20 under vLLM~0.11, sampling as OpenAI recommends (temperature 1.0, top-$p$ 1.0) with medium reasoning effort and at most 8{,}192 output tokens per call: \SweOssRounds{} preregistered rounds of all five rules at $M{=}5$, with the tools and everything else unchanged. Its plan asked whether eager sweeping still costs more (G1) and repeated the two comparisons. The chat endpoint of vLLM~0.11 renders a prompt that declares the commentary channel, where tool calls go, invalid, and it rejects malformed tool-call headers; in our first attempt most requests failed. We therefore render the conversation in the canonical harmony format ourselves, with one developer message holding instructions and tools and earlier calls in the model's own format, send token ids to the completion endpoint, and parse each output strictly, falling back to a lenient parse of the last message for \SweOssLenientLo--\SweOssLenientHi\% of each rule's calls. The engine counted exactly our prompt length on all \SweOssArmCalls{} calls; the attempts that ended before any result and the fixes are in the plan's log. Eager sweeping paid \SweOssEagerCostTwelve\x{} as much for input at 12.5\x{} (\SweOssEagerCostTwelveLo{} to \SweOssEagerCostTwelveHi) and \SweOssEagerCostFifty\x{} at 50\x, and \SweOssEagerSolvedCost\x{} per solved issue, so G1 holds. \ours{} minus sweeping only on overflow is \SweOssOvf{} points (\SweOssOvfLo{} to \SweOssOvfHi), so \SweOssVerdict; minus eager sweeping it is \SweOssEager{} (\SweOssEagerLo{} to \SweOssEagerHi). The solve rates are \SweOssRateLazy\% for \ours, \SweOssRateBudget\% for sweeping only on overflow, \SweOssRateEager\% for eager sweeping, \SweOssRateCadoc\% for CADOC and \SweOssRatePlus\% for \oursp; Table~\ref{tab:livesweoss} gives every pair.

\paragraph{How gpt-oss used the tools.} Outside the plan: the model called tools that do not exist in \SweOssUnknownLo--\SweOssUnknownHi\% of each rule's calls, mostly \texttt{open\_file}, and often passed arguments the tools do not take; the tools report each error. Sweeping changed how it worked more than whether it succeeded. The share of issues that ended at the call limit without a submission was \SweOssStepBudget\% under sweeping only on overflow, \SweOssStepLazy\% under \ours, \SweOssStepCadoc\% under CADOC, \SweOssStepPlus\% under \oursp{} and \SweOssStepEager\% under eager sweeping, while the solve rates stayed within one point; on submitted patches only, \ours{} minus eager sweeping is \SweOssSubmittedEager{} (\SweOssSubmittedEagerLo{} to \SweOssSubmittedEagerHi).

\paragraph{Sampling check with gpt-oss.} The same blinded check read \SweOssCheckSessions{} sessions with \SweOssCheckDiffering{} issues that one rule solved and the other did not. The losing side failed the issue's own tests in \SweOssCheckFailsTests{} of them, left an empty patch in \SweOssCheckEmpty{} (\SweOssCheckNoChange{} submitted without a change, the rest at the call limit), broke a passing test in \SweOssCheckBreaks{} and edited no source file in \SweOssCheckNoSource. All are model behaviour; after unblinding, \ours{} was the losing side in \SweOssCheckLazyLost{} and the other rule in \SweOssCheckOtherLost. In one sampled case the agent re-read the same file after each sweep of \ours{} and ran out of calls; in another it reverted a correct fix because the repository's old tests failed.

\paragraph{A fresh context for every issue.} The runs above put \SweIssuesPerSession{} issues of one repository in a session, and the history carries over from one issue to the next; agents often start each task in a new session instead. A fifth preregistered run, with its own hashed plan, gave each of the \SweResetSessions{} issues a session of its own: \SweResetRounds{} rounds with new seeds and all five rules at $M{=}5$, with the same prompts, tools and limits. The H20 had been retired, so the run used A100 GPUs shared with other users, under vLLM~0.15.1 (FP8 weights, BF16 compute), with the tools in containers instead of namespaces and each engine's KV cache fixed at 7\,GiB so that other jobs could not shrink it. Its outputs therefore differ token for token from the runs above, and it is pooled with none of them. No issue reached the 60k-token window, so sweeping only on overflow never swept; per session, \ours{} swept \SweResetSweepsLazy{} times, \oursp{} \SweResetSweepsPlus, CADOC \SweResetSweepsCadoc{} and eager sweeping \SweResetSweepsEager. \ours{} minus sweeping only on overflow is \SweResetOvf{} points (\SweResetOvfLo{} to \SweResetOvfHi) and minus eager sweeping \SweResetEager{} (\SweResetEagerLo{} to \SweResetEagerHi); for both, \SweResetOvfTier. The solve rates are \SweResetRateLazy\% for \ours, \SweResetRateBudget\% for sweeping only on overflow, \SweResetRateEager\% for eager sweeping, \SweResetRateCadoc\% for CADOC and \SweResetRatePlus\% for \oursp{} (Tables~\ref{tab:livesweresetpairs} and~\ref{tab:livesweresetrules}). The planned sensitivity analyses keep these wordings with one exception. Without the \SweResetGoldN{} issues that gold-patch validation on this host rejected, for an error while deleting the checkout rather than a failing test, the two differences are \SweResetGoldOvf{} and \SweResetGoldEager; with submitted patches only, \SweResetSubmittedOvf{} and \SweResetSubmittedEager. Without the \SweResetFlawIssues{} issues on which any rule met the environment flaw, the difference against eager sweeping is \SweResetFlawEager, but against sweeping only on overflow it is \SweResetFlawOvf{} (\SweResetFlawOvfLo{} to \SweResetFlawOvfHi): \SweResetFlawOvfTier. Outside the plan: the more a rule swept, the more issues ended at the call limit, from \SweResetStepBudget\% under sweeping only on overflow and \SweResetStepLazy\% under \ours{} to \SweResetStepEager\% under eager sweeping.

\paragraph{Cost on a shared GPU.} On calls without a sweep, where the expected hit is known exactly, the engine evicted \SweResetEvictedMinPct--\SweResetEvictedMaxPct\% of a rule's prompt tokens, since concurrent sessions shared each engine's 7\,GiB cache. As the plan prescribes when the engine evicts more than 1\%, costs count cache hits as if every prefix had been kept. Eager sweeping then paid \SweResetEagerCostTwelve\x{} as much for input at 12.5\x{} (\SweResetEagerCostTwelveLo{} to \SweResetEagerCostTwelveHi) and \SweResetEagerCostFifty\x{} at 50\x, and \SweResetEagerSolvedCost\x{} per solved issue; sweeping only on overflow, which never swept, paid \SweResetOvfCostTwelve\x{} at 12.5\x{} and \SweResetOvfCostFifty\x{} at 50\x. By the hits the engine reported, eager sweeping paid \SweResetEagerEngineCostTwelve\x{} as much for input and \SweResetEagerEngineSolvedCost\x{} per solved issue: when most prefixes are evicted before they are reused, a shorter prompt is cheaper, as under memory pressure on the engine (Appendix~\ref{app:engine}).

\paragraph{Sampling check with a fresh context.} The same blinded check read \SweResetCheckSessions{} sessions of one issue each, with \SweResetCheckDiffering{} rounds in which one rule solved the issue and the other did not. The losing side failed the issue's own tests in \SweResetCheckFailsTests{} of them, among them patches whose new code raised an error in every test; it edited no source file in \SweResetCheckNoSource, in one issue because its edits copied the file's indentation with one space too many, so the tool rejected every one; it left an empty patch in \SweResetCheckEmpty, having spent all 40 calls without arguments, and broke a passing test in \SweResetCheckBreaks. All are model behaviour; after unblinding, \ours{} was the losing side in \SweResetCheckLazyLost{} and the other rule in \SweResetCheckOtherLost. Since sweeping only on overflow never swept, the placeholders of swept results showed which side was \ours{} in that comparison, so its blinding was nominal. Calls without required arguments make up \SweNoArgResetLo--\SweNoArgResetHi\% of each rule's calls.

\paragraph{A tighter margin.} The margin of 5 points was fixed from the precision of the design: with the session-level standard deviation of about 25 points seen in earlier runs, five rounds give an interval half-width of about 3 points. A margin of 3 points, which no plan used, would be excluded in the confirmation and in the run with gpt-oss for both comparisons, but not by the pooled comparison with sweeping only on overflow (lower bound \SwePoolOvfLo) nor by the run with $M{=}10$ against eager sweeping (\SweTenEagerLo). With a fresh context for every issue it would be excluded against eager sweeping but not against sweeping only on overflow (\SweResetOvfLo).

\paragraph{All runs pooled.} The \SweAllRunsWord{} runs use the same issues and, except the run with a fresh context for every issue, the same \SweSessions{} sessions of \SweIssuesPerSession{} issues, so they can be pooled with the estimator of the plans: per designed session, every run, round and issue in which both rules ran, averaged, then the mean over sessions, with the same bootstrap over sessions stratified by repository and the same decision bounds; an issue of the fresh-context run counts in the session it belongs to by design. We did not plan this analysis. Over \SweAllPairsOvf{} paired attempts against sweeping only on overflow and \SweAllPairsEager{} against eager sweeping, \ours{} minus sweeping only on overflow is \SweAllOvf{} points (\SweAllOvfLo{} to \SweAllOvfHi), minus eager sweeping \SweAllEager{} (\SweAllEagerLo{} to \SweAllEagerHi) and minus CADOC \SweAllCadoc{} (\SweAllCadocLo{} to \SweAllCadocHi): a loss of more than 2 points is excluded against each rule, and against eager sweeping a loss of more than 1 point. Each of the four runs with sessions of \SweIssuesPerSession{} issues gives exactly its published estimate under this estimator; two issues of the fresh-context run belong to no designed session and are left out.

\begin{table}[H]
\caption{Paired comparisons in the edit-and-test runs. Difference in solve rate (points) of the first rule minus the second, averaged within sessions and then over sessions; 95\% interval (for the two confirmatory comparisons, the less favourable end of the bootstrap and $t$ intervals; otherwise the cluster bootstrap); difference per round; Holm-adjusted sign-flip $p$ for the descriptive comparisons; sessions in which the first rule solved more, fewer and as many issues.}
\label{tab:liveswepairs}
\centering\small
\resizebox{\linewidth}{!}{\begin{tabular}{@{}lrlllr@{}}
\toprule
 & diff. & 95\% interval & per round & $p$ & more/fewer/same \\
\midrule
\ours{} $-$ Eager & $-$1.4 & [$-$3.4, +0.6] & $-$2.7 / $-$3.7 / $-$0.7 / $-$3.0 / +3.0 & -- & 18/29/13 \\
\ours{} $-$ Overflow only & $-$2.8 & [$-$5.5, $-$0.2] & $-$3.0 / $-$3.0 / $-$2.3 & -- & 15/23/22 \\
CADOC $-$ \ours{} & +1.8 & [$-$0.4, +3.9] & +0.3 / +1.3 / +3.7 & 0.43 & 24/10/26 \\
\oursp{} $-$ \ours{} & +1.6 & [$-$0.7, +3.6] & +1.7 / +2.0 / +1.0 & 0.43 & 21/13/26 \\
\oursp{} $-$ Eager & $-$0.8 & [$-$3.4, +1.8] & $-$1.0 / $-$1.7 / +0.3 & 0.63 & 15/21/24 \\ 
\bottomrule
\end{tabular}}
\end{table}

\begin{table}[H]
\caption{Sensitivity analyses of the edit-and-test runs: only sessions complete in every round; only patches the agent submitted; only issues both rules attempted; and, for comparisons with \oursp{}, without the 30 issues of the pilot run. Same intervals as Table~\ref{tab:liveswepairs}.}
\label{tab:livesweSens}
\centering\small
\begin{tabular}{@{}llrrl@{}}
\toprule
 & analysis & sessions & diff. & 95\% interval \\
\midrule
\ours{} $-$ Eager & complete sessions & 60 & $-$1.4 & [$-$3.4, +0.6] \\
\ours{} $-$ Eager & submitted only & 60 & +0.3 & [$-$1.6, +2.3] \\
\ours{} $-$ Eager & attempted by both & 60 & $-$1.4 & [$-$3.4, +0.6] \\
\ours{} $-$ Overflow only & complete sessions & 60 & $-$2.8 & [$-$5.5, $-$0.2] \\
\ours{} $-$ Overflow only & submitted only & 60 & $-$3.0 & [$-$6.0, $-$0.3] \\
\ours{} $-$ Overflow only & attempted by both & 60 & $-$2.8 & [$-$5.5, $-$0.2] \\
CADOC $-$ \ours{} & complete sessions & 60 & +1.8 & [$-$0.4, +3.9] \\
CADOC $-$ \ours{} & submitted only & 60 & +1.4 & [$-$0.9, +3.7] \\
CADOC $-$ \ours{} & attempted by both & 60 & +1.8 & [$-$0.4, +3.9] \\
\oursp{} $-$ \ours{} & complete sessions & 60 & +1.6 & [$-$0.7, +3.6] \\
\oursp{} $-$ \ours{} & submitted only & 60 & +1.4 & [$-$0.9, +3.8] \\
\oursp{} $-$ \ours{} & attempted by both & 60 & +1.6 & [$-$0.7, +3.6] \\
\oursp{} $-$ \ours{} & without pilot issues & 55 & +1.2 & [$-$1.0, +3.4] \\
\oursp{} $-$ Eager & complete sessions & 60 & $-$0.8 & [$-$3.4, +1.8] \\
\oursp{} $-$ Eager & submitted only & 60 & +1.0 & [$-$1.6, +3.6] \\
\oursp{} $-$ Eager & attempted by both & 60 & $-$0.8 & [$-$3.4, +1.8] \\
\oursp{} $-$ Eager & without pilot issues & 55 & $-$1.6 & [$-$4.4, +1.2] \\ 
\bottomrule
\end{tabular}
\end{table}

\begin{table*}[t]
\caption{Paired comparisons in the confirmation run (rounds 5--7, new seeds) and pooled with the first run as planned: \ours{} against sweeping only on overflow over rounds 0--2 and 5--7, \ours{} against eager sweeping over rounds 0--7, the other pairs over rounds 0--2 and 5--7. Columns as in Table~\ref{tab:liveswepairs}; the pooled descriptive pairs have no $p$ values.}
\label{tab:livesweconfirm}
\centering\small\setlength{\tabcolsep}{4pt}
\resizebox{\linewidth}{!}{\begin{tabular}{@{}lrlllr@{}}
\toprule
 & diff. & 95\% interval & per round & $p$ & more/fewer/same \\
\midrule
\multicolumn{6}{@{}l}{\emph{Confirmation (rounds 5--7)}} \\
\ours{} $-$ Eager & +2.6 & [$-$0.6, +5.7] & +3.0 / +2.7 / +2.0 & -- & 24/17/19 \\
\ours{} $-$ Overflow only & +0.7 & [$-$1.5, +2.7] & $-$2.0 / +1.7 / +2.3 & -- & 17/18/25 \\
Eager $-$ Overflow only & $-$1.9 & [$-$4.6, +0.8] & $-$5.0 / $-$1.0 / +0.3 & 1.00 & 17/27/16 \\
CADOC $-$ Overflow only & +1.4 & [$-$0.9, +3.8] & +0.3 / +0.7 / +3.3 & 1.00 & 22/13/25 \\
\oursp{} $-$ Overflow only & +1.1 & [$-$1.4, +3.4] & +0.0 / $-$0.3 / +3.7 & 1.00 & 20/12/28 \\
CADOC $-$ \ours{} & +0.8 & [$-$1.3, +2.9] & +2.3 / $-$1.0 / +1.0 & 1.00 & 22/13/25 \\
\oursp{} $-$ \ours{} & +0.4 & [$-$1.7, +2.6] & +2.0 / $-$2.0 / +1.3 & 1.00 & 19/14/27 \\
\oursp{} $-$ Eager & +3.0 & [+0.0, +6.0] & +5.0 / +0.7 / +3.3 & 0.51 & 30/16/14 \\
\multicolumn{6}{@{}l}{\emph{Pooled as planned}} \\
\ours{} $-$ Eager & +0.1 & [$-$1.6, +1.7] & $-$2.7 / $-$3.7 / $-$0.7 / $-$3.0 / +3.0 / +3.0 / +2.7 / +2.0 & -- & 20/25/15 \\
\ours{} $-$ Overflow only & $-$1.1 & [$-$3.0, +0.8] & $-$3.0 / $-$3.0 / $-$2.3 / $-$2.0 / +1.7 / +2.3 & -- & 17/24/19 \\
Eager $-$ Overflow only & $-$1.2 & [$-$2.9, +0.5] & $-$0.3 / +0.7 / $-$1.7 / $-$5.0 / $-$1.0 / +0.3 & -- & 18/28/14 \\
CADOC $-$ Overflow only & +0.2 & [$-$1.4, +1.8] & $-$2.7 / $-$1.7 / +1.3 / +0.3 / +0.7 / +3.3 & -- & 25/21/14 \\
\oursp{} $-$ Overflow only & $-$0.1 & [$-$2.0, +1.8] & $-$1.3 / $-$1.0 / $-$1.3 / +0.0 / $-$0.3 / +3.7 & -- & 24/22/14 \\
CADOC $-$ \ours{} & +1.3 & [$-$0.2, +2.7] & +0.3 / +1.3 / +3.7 / +2.3 / $-$1.0 / +1.0 & -- & 31/14/15 \\
\oursp{} $-$ \ours{} & +1.0 & [$-$0.6, +2.6] & +1.7 / +2.0 / +1.0 / +2.0 / $-$2.0 / +1.3 & -- & 23/16/21 \\
\oursp{} $-$ Eager & +1.1 & [$-$0.9, +3.2] & $-$1.0 / $-$1.7 / +0.3 / +5.0 / +0.7 / +3.3 & -- & 27/19/14 \\ 
\bottomrule
\end{tabular}}
\end{table*}

\begin{table}[H]
\caption{Paired comparisons in the run with $M{=}10$ marking (rounds 10--12). Columns as in Table~\ref{tab:liveswepairs}.}
\label{tab:liveswemten}
\centering\small
\begin{tabular}{@{}lrlllr@{}}
\toprule
 & diff. & 95\% interval & per round & $p$ & more/fewer/same \\
\midrule
\ours{} $-$ Eager & $-$2.2 & [$-$4.9, +0.4] & $-$4.7 / $-$1.7 / $-$0.3 & -- & 12/24/24 \\
\ours{} $-$ Overflow only & $-$0.6 & [$-$2.5, +1.3] & $-$1.7 / $-$1.0 / +1.0 & -- & 12/17/31 \\
Eager $-$ Overflow only & +1.7 & [$-$1.1, +4.6] & +3.0 / +0.7 / +1.3 & 1.00 & 23/12/25 \\
CADOC $-$ Overflow only & +0.9 & [$-$1.4, +3.3] & +2.3 / +3.0 / $-$2.7 & 1.00 & 23/16/21 \\
\oursp{} $-$ Overflow only & +0.7 & [$-$1.8, +3.0] & +1.7 / +0.7 / $-$0.3 & 1.00 & 19/11/30 \\
CADOC $-$ \ours{} & +1.4 & [$-$1.0, +3.8] & +4.0 / +4.0 / $-$3.7 & 1.00 & 22/12/26 \\
\oursp{} $-$ \ours{} & +1.2 & [$-$1.2, +3.6] & +3.3 / +1.7 / $-$1.3 & 1.00 & 25/13/22 \\
\oursp{} $-$ Eager & $-$1.0 & [$-$3.3, +1.4] & $-$1.3 / +0.0 / $-$1.7 & 1.00 & 14/21/25 \\ 
\bottomrule
\end{tabular}
\end{table}

\begin{table}[H]
\caption{Paired comparisons in the run with gpt-oss-20b (rounds 20--22). Columns as in Table~\ref{tab:liveswepairs}.}
\label{tab:livesweoss}
\centering\small
\begin{tabular}{@{}lrlllr@{}}
\toprule
 & diff. & 95\% interval & per round & $p$ & more/fewer/same \\
\midrule
\ours{} $-$ Eager & +0.2 & [$-$2.4, +2.7] & +0.3 / $-$1.3 / +1.7 & -- & 20/17/23 \\
\ours{} $-$ Overflow only & +0.2 & [$-$2.4, +2.7] & $-$3.0 / +2.3 / +1.3 & -- & 24/20/16 \\
Eager $-$ Overflow only & +0.0 & [$-$2.8, +2.7] & $-$3.3 / +3.7 / $-$0.3 & 1.00 & 23/22/15 \\
CADOC $-$ Overflow only & $-$0.2 & [$-$3.1, +2.6] & $-$1.0 / $-$1.7 / +2.0 & 1.00 & 19/14/27 \\
\oursp{} $-$ Overflow only & +0.8 & [$-$1.4, +3.0] & $-$1.7 / +3.0 / +1.0 & 1.00 & 24/15/21 \\
CADOC $-$ \ours{} & $-$0.4 & [$-$3.2, +2.2] & +2.0 / $-$4.0 / +0.7 & 1.00 & 22/20/18 \\
\oursp{} $-$ \ours{} & +0.6 & [$-$2.2, +3.2] & +1.3 / +0.7 / $-$0.3 & 1.00 & 23/18/19 \\
\oursp{} $-$ Eager & +0.8 & [$-$2.6, +4.1] & +1.7 / $-$0.7 / +1.3 & 1.00 & 22/18/20 \\ 
\bottomrule
\end{tabular}
\end{table}

\begin{table}[H]
\caption{Paired comparisons in the run with a fresh context for every issue (rounds 30--32, one issue per session, A100). Columns as in Table~\ref{tab:liveswepairs}.}
\label{tab:livesweresetpairs}
\centering\small
\begin{tabular}{@{}lrlllr@{}}
\toprule
 & diff. & 95\% interval & per round & $p$ & more/fewer/same \\
\midrule
\ours{} $-$ Eager & +2.8 & [+0.4, +5.1] & +4.3 / +0.3 / +3.6 & -- & 44/26/232 \\
\ours{} $-$ Overflow only & $-$1.5 & [$-$3.2, +0.1] & $-$1.0 / $-$1.3 / $-$2.3 & -- & 15/25/262 \\
Eager $-$ Overflow only & $-$4.3 & [$-$6.7, $-$1.9] & $-$5.3 / $-$1.7 / $-$6.0 & 0.01 & 27/54/221 \\
CADOC $-$ Overflow only & $-$1.0 & [$-$2.9, +1.0] & $-$1.0 / +1.7 / $-$3.6 & 1.00 & 22/28/252 \\
\oursp{} $-$ Overflow only & $-$1.1 & [$-$3.1, +0.8] & $-$2.3 / +0.3 / $-$1.3 & 1.00 & 21/28/253 \\
CADOC $-$ \ours{} & +0.6 & [$-$0.9, +2.1] & +0.0 / +3.0 / $-$1.3 & 1.00 & 21/17/264 \\
\oursp{} $-$ \ours{} & +0.4 & [$-$1.0, +1.9] & $-$1.3 / +1.7 / +1.0 & 1.00 & 20/14/268 \\
\oursp{} $-$ Eager & +3.2 & [+1.0, +5.4] & +3.0 / +2.0 / +4.6 & 0.03 & 45/24/233 \\ 
\bottomrule
\end{tabular}
\end{table}

\begin{table}[H]
\caption{Rules in the run with a fresh context for every issue: solve rate; for comparison, the solve rate on the first issue of each session in the confirmation run (rounds 5--7, \SweConfFirstN{} issues per rule, H20; a subset chosen after the fact); share of issues that ended at the call limit; sweeps per session; input cost at 12.5\x{} relative to \ours, counting cache hits as if every prefix had been kept (own) and as the engine reported them; total cost per solved issue (own).}
\label{tab:livesweresetrules}
\centering\small
\setlength{\tabcolsep}{3pt}
\begin{tabular}{@{}lrrrrrrr@{}}
\toprule
 & \multicolumn{2}{c}{solved \%} & limit & swp & \multicolumn{2}{c}{input cost} & per \\
\cmidrule(lr){2-3}\cmidrule(lr){6-7}
 & here & first & \% & & own & engine & solved \\
\midrule
\ours{} & 36.3 & 38.3 & 45.9 & 1.2 & 1.00 & 1.00 & 1.00 \\
Eager & 33.6 & 32.8 & 53.6 & 27.0 & 2.15 & 0.79 & 1.78 \\
Overflow only & 37.9 & 38.9 & 43.2 & 0.0 & 1.10 & 1.30 & 1.05 \\
CADOC & 36.9 & 39.4 & 47.4 & 1.9 & 1.01 & 0.90 & 0.98 \\
\oursp{} & 36.8 & 37.8 & 47.0 & 1.8 & 0.97 & 0.92 & 0.97 \\ 
\bottomrule
\end{tabular}
\end{table}

\subsection{Running SWE-bench without Docker}
\label{app:swe-native}

Our GPU host is itself a container that allows neither Docker nor mount namespaces, so we rebuilt the SWE-bench evaluation natively and kept it as close to the official harness as we could.

\paragraph{Environments.} Each Django version (3.0 to 5.0, seven environments) and SymPy (one) get a micromamba environment built from the SWE-bench 4.1.0 specifications at the version's environment-setup commit. The package under test is removed from the environment after installation and imported from the issue's checkout through \texttt{PYTHONPATH}, so every issue runs its own code without a per-issue install. Time-zone data come from conda-forge with \texttt{TZDIR} set, and the locale is \texttt{C.UTF-8} instead of the image's \texttt{en\_US.UTF-8}.

\paragraph{Grading.} The log parsers and the rule that turns test results into FULL, PARTIAL or NO are copied unchanged from SWE-bench 4.1.0, and an issue counts as solved only when FULL. One helper was not in the released package and we rewrote it: the list of files that the test patch touches, which we restore before applying that patch. Ours also lists files that the test patch creates, so an agent file with the same name is removed instead of making the test patch fail. Each distinct patch is graded twice, with a third run when the two disagree; a harness error is graded again and never counted as a failure.

\paragraph{Which issues.} Of the 304 Django and SymPy issues of SWE-bench Verified, 303 pass the gold patch FULL three times out of three and do not pass all of their failing-to-passing tests without it. The remaining one, \texttt{django\_\_django-16116}, fails five passing-to-passing tests under the gold patch in our environment. We removed one more, \texttt{django\_\_django-15315}, before the run: it fixes a regression, so the checkout of an earlier issue in its session already contained the fix. The remaining 302 issues form 60 sessions of five issues of one repository (two Django issues are left over), and within a session the issues come in the order of their base commits.

\paragraph{Isolation.} The agent's tools run as an unprivileged user in their own user and network namespaces, without network access. Each group of runs that still share one history gets its own user id and writes files readable only by that id; its processes are killed after every test or script run, and its files in \texttt{/tmp}, \texttt{/var/tmp} and \texttt{/dev/shm} are removed before and after the session. Without mount namespaces we could not give a session a private \texttt{/tmp} or a fixed \texttt{/testbed} path, so the repository lives in a per-session directory that tool outputs show as \texttt{/testbed}. Tool outputs are also stripped of timings, random seeds and memory addresses, so that the runs of one session see identical text until their sweep decisions differ. Grading runs as \texttt{nobody} with the same resource limits.

\paragraph{Blinding of the sampling check.} The material for the sampling check replaces rule names by A and B, but a sweep leaves a visible placeholder in the transcript, so a reader can guess which side swept earlier. We therefore call this check partially blinded.

\subsection{Read-Only Runs with Qwen3-8B}
\label{app:live8b}

\LiveSentence

\paragraph{Protocol.} The agent receives the issue text, cut to 6{,}000 characters, and read-only access to the repository at the commit before the fix. It calls one tool per turn, \texttt{list\_dir}, \texttt{search}, \texttt{find\_file} or \texttt{read\_file}, in at most 30 LLM calls per issue, and ends an issue by calling \texttt{finish} with up to three candidate files. Decoding is greedy (temperature 0, at most 512 output tokens per call, thinking disabled). An issue counts as solved if any candidate is a file that the gold patch changes. In a long session the next issue of the same repository is appended as a user message. The harness forces a sweep once its own count of the context exceeds 30k tokens and ends a session once the request exceeds 38k tokens; the remaining issues of an ended session count as unsolved. The second limit counts the whole serialized request, which overstates the prompt, so it ended some sessions early (Table~\ref{tab:livesess}). All live-run intervals are 95\% bootstrap intervals of paired differences, resampling tasks for the short runs and sessions (each session's share of its five issues) for the long sessions of Table~\ref{tab:livesess}.

\begin{table}[H]
\caption{Live run: Qwen3-8B on vLLM locating the file to fix for \LiveN{} SWE-bench Verified issues (keep-5 marking: rolling window, $M{=}5$). Per task: LLM calls, sweeps, cache hit rate reported by the engine and tracked by the harness (which does not count the tool schema), uncached input tokens, and input cost in thousands of token-price units. Success: a file of the gold patch is among the agent's up to three answers; the long sessions of Table~\ref{tab:livesess} use the same agent and criterion.}
\label{tab:live}
\centering\small
\begin{tabular}{@{}lrrrrrrrr@{}}
\toprule
 & solved & calls & swp & \multicolumn{2}{c}{hit \%} & miss & \multicolumn{2}{c}{cost at} \\
\cmidrule(lr){5-6}\cmidrule(l){8-9}
 & \% & & & eng. & sim. & k tok & 12.5\x & 50\x \\
\midrule
Eager & 61.0 & 13.5 & 5.85 & 56.6 & 47.1 & 16.3 & 22.5 & 20.9 \\
\ours & 64.0 & 13.6 & 0.30 & 85.4 & 84.3 & 7.0 & 12.8 & 9.7 \\
Overflow only & 60.0 & 14.1 & 0.01 & 88.9 & 88.6 & 6.3 & 12.9 & 9.1 \\ 
\bottomrule
\end{tabular}
\end{table}

\paragraph{Long sessions.} \LiveSessSentence{}

\begin{table}[H]
\caption{Long sessions of \LiveSessK{} SWE-bench Verified localization tasks of one repository (\LiveSessN{} sessions; Qwen3-8B, $M{=}5$ marking, forced sweep at 30k, stop at an over-counted 38k tokens). Per session: calls, sweeps, forced sweeps, \% stopped, engine and harness (no tool schema) hit rates, uncached k tokens, input cost (k price units). \oursp: fixed memoryless prior of 40 remaining calls. CADOC: run afterwards.}
\label{tab:livesess}
\centering\small
\setlength{\tabcolsep}{2.4pt}
\begin{tabular}{@{}lrrrrrrrrrr@{}}
\toprule
 & solved & calls & swp & forced & overflow & \multicolumn{2}{c}{hit \%} & miss & \multicolumn{2}{c}{cost at} \\
\cmidrule(lr){7-8}\cmidrule(l){10-11}
 & \% & & & & \% & eng. & sim. & k tok & 12.5\x & 50\x \\
\midrule
Eager & 54.1 & 60.3 & 47.3 & 0.0 & 0.0 & 69.8 & 64.7 & 104 & 154 & 136 \\
\ours & 55.2 & 62.4 & 3.0 & 0.0 & 1.1 & 92.4 & 91.7 & 33 & 82 & 52 \\
\oursp & 60.2 & 59.7 & 5.5 & 0.0 & 1.1 & 90.8 & 90.0 & 38 & 84 & 56 \\
Overflow only & 51.2 & 59.3 & 0.2 & 0.2 & 26.3 & 96.0 & 95.9 & 27 & 100 & 51 \\
CADOC & 56.0 & 62.9 & 4.4 & 0.0 & 1.1 & 91.5 & 90.7 & 35 & 82 & 53 \\ 
\bottomrule
\end{tabular}
\end{table}

\paragraph{Long sessions, the stop limit.} \LiveSessLimitSentence

\paragraph{Long sessions, session by session.} \LiveSessPairSentence{} Table~\ref{tab:livepairs} gives the same counts for \oursp{} against eager sweeping and for CADOC's commit rule against \ours.

\paragraph{CADOC's commit rule, live.} \LiveSessCadocSentence

\begin{table}[H]
\caption{The long sessions of Table~\ref{tab:livesess} compared session by session (\LiveSessN{} sessions of \LiveSessK{} issues). More, fewer, same: sessions in which the first rule solved more, fewer or as many issues as the second; $\le{-}2$, $\ge{+}2$: sessions in which it solved at least two issues fewer or more; calls: mean difference in LLM calls per session; cost: median per-session ratio of input cost at 12.5\x; cheaper: sessions in which the first rule paid less for input.}
\label{tab:livepairs}
\centering\small
\begin{tabular}{@{}lrrrrrrrr@{}}
\toprule
 & more & fewer & same & $\le{-}2$ & $\ge{+}2$ & calls & cost & cheaper \\
\midrule
\ours{} vs.\ Eager & 26 & 26 & 43 & 8 & 11 & 2.1 & 0.56 & 78 \\
\oursp{} vs.\ Eager & 31 & 19 & 45 & 1 & 12 & $-$0.6 & 0.55 & 84 \\
CADOC vs.\ \ours{} & 29 & 27 & 39 & 14 & 12 & 0.5 & 1.04 & 47 \\ 
\bottomrule
\end{tabular}
\end{table}

\section{Hypotheses That Did Not Hold: Full Account}
\label{app:failed}

We began with a different picture, and three of its parts failed. Two claims we made later, a first competitive bound and the expectation that one rule fits every marking rule, failed as well.

\paragraph{Position-aware schedules.} Because the price of a sweep depends on where it cuts, we expected the optimal schedule to mix frequent shallow sweeps with rare deep ones, as in multilevel aggregation~\citep{bienkowski2020mlap}, and built the dynamic program of Theorem~\ref{thm:dp} for that purpose. On real sessions the optimum over full sweeps is within \OptFullRollPct\% of the general optimum under the rolling windows and the age rule: deaths follow arrivals, so after a sweep everything in front of the next cut is already clean. Choosing among cuts pays only when a marking rule kills out of order. Under the size-aware rules the full-sweep optimum is up to \OptFullSizePct\% above the general one, and restricting \ours{} to full sweeps costs up to \FullVsSuffixSizePts{} points.

\paragraph{Steady-state batching.} Our first rule was periodic with the period $n^\star$ of Proposition~\ref{prop:uniform}. Sessions are too short for it: the optimum sweeps \OptSweepsLo--\OptSweepsHi{} times per session at 12.5\x, the horizon decides most of the outcome, and a fixed period is at least \BestFixedWorstPct\% off somewhere.

\paragraph{A constant price ratio.} We expected a price sheet to be a good proxy for engine time. The measured exchange rate varies from \KapHwLong{} to \KapHwShort{} with the output length alone, and deciding with the newest 50\x{} sheet loses up to \EngBalFiftyLossPct\% of session time on our engine.

\paragraph{A first rule that could overpay.} Our first rule compared the price only with the rent already paid, and our first statement of Theorem~\ref{thm:comp} had a second factor for the rent of a single call. An independent numerical attack on that statement found sessions in which the rule paid one call of rent far above the price, and showed that the final, unswept cycle was not covered. Counting the rent that is due removes both problems and the extra factor; \BoundAttackN{} random and adversarial instances produce no violation of the corrected bound, against \BoundAttackOld{} for the first rule. On the traces the correction is worth up to \NoAntWorstPts{} points under rolling-window marking and \NoAntSizePts{} points under size-aware marking, where large results die near the end of the context. CADOC's commit rule and its bound already count the waiting cost of the next request and cover the final phase~\citep{yao2026cadoc}.

\paragraph{One rule for every marking rule.} We expected a rule that needs no prior to carry over to any marking rule. It does not: under size-aware marking \ours{} is up to \SizeBalWorstPct\% from the optimum (Table~\ref{tab:marks}), because the price of the cheapest sweep outruns the rent. The two changes of \oursp{} fix this only together. The gate alone leaves the gap at \SizeGateWorstPct\%. Price anticipation alone removes the gap under the second size-aware rule (\InflSizeBWorstPct\%) but not under the first (\InflSizeAWorstPct\%, against \SizeABalWorstPct\% for \ours), and elsewhere it is up to \InflOnlyLossPts{} points worse than \ours, because it also sweeps small results that never repay their price.

\paragraph{Smaller negative results.} Knowing the true remaining length of every session improves \ours{} by at most \OracleHGainPct{} points under rolling-window marking, and the gate alone recovers \GateGainPts{} of them at most. Comparing rent with the lowest price a cut has had since its segment died instead of its current price, the variant with the better worst case in Proposition~\ref{prop:inflation}, triggers earlier and costs up to \MinPriceLossPct{} points more than \ours{} under rolling-window marking with $M{=}10$ (\MinPriceLossAllPts{} points over all marking rules). Sweeping the suffix with the largest surplus instead of the deepest paid-for suffix changes the cost by at most \SurplusVsDeepestPts{} points, and restricting \ours{} to full sweeps, the variant covered by Theorem~\ref{thm:comp}, by at most \FullVsSuffixPts{} points; these figures are for $M{=}10$.

\end{document}